\documentclass[10pt,twocolumn,letterpaper]{article}

\usepackage[pagenumbers]{cvpr}

\usepackage{placeins} 
\usepackage{cuted}
\usepackage{caption}
\usepackage{float}

\usepackage{booktabs,graphicx,colortbl}

\definecolor{cvprblue}{rgb}{0.21,0.49,0.74}
\usepackage[
    pagebackref,
    breaklinks,
    colorlinks,
    allcolors=cvprblue
]{hyperref}

\title{
FlexICS: A Flexible Visual Prompting Framework for Training-Free\\
In-Context Segmentation with DINOv3
}

\author{
Duc T. Nguyen\textsuperscript{*}
\qquad
Tien-Dat Tran\textsuperscript{*}
\qquad
Huy-Hieu Pham
\qquad
Kok-Seng Wong\textsuperscript{$\dagger$}
\\
VinUniversity, Vietnam
\\
{\tt\small
\{25duc.nt3,dat.tt6,hieu.ph,wong.ks\}@vinuni.edu.vn
}
\\
{\small
\textsuperscript{*}Equal contribution.
\qquad
\textsuperscript{$\dagger$}Corresponding author.
}
}

\begin{document}

\maketitle

\begin{strip}
\centering
\includegraphics[width=\linewidth]{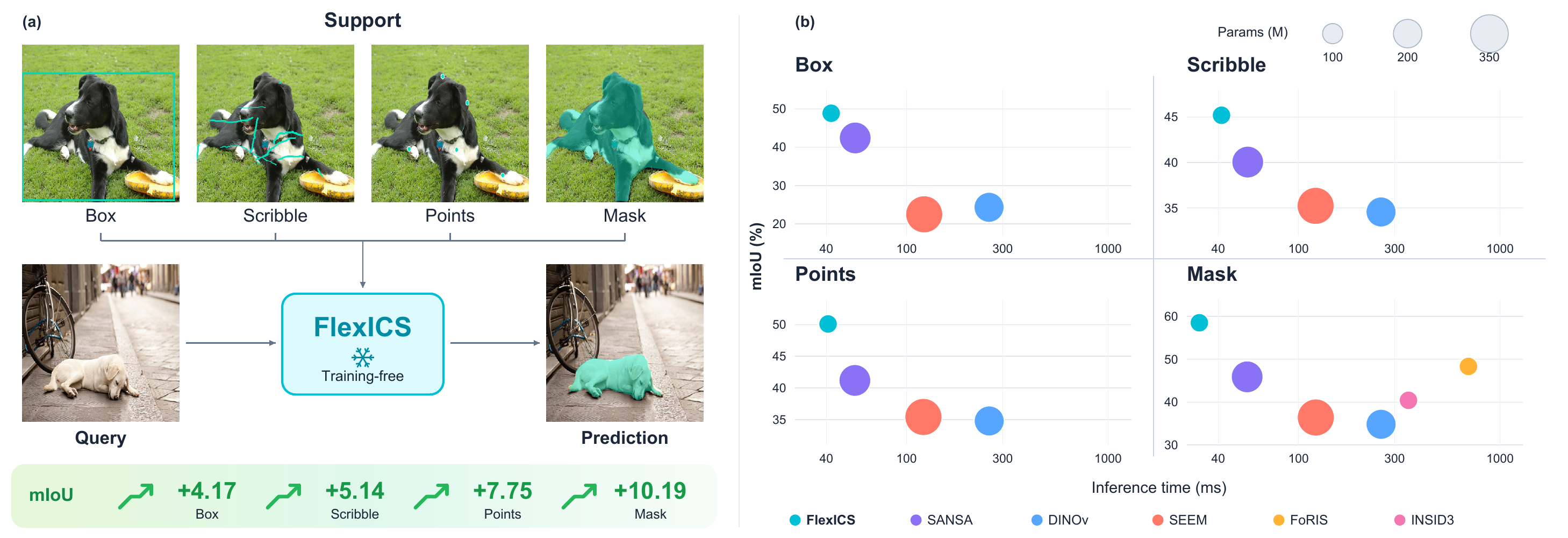}
\captionsetup{hypcap=false}
\captionof{figure}{
\textbf{Flexible visual prompting with training-free in-context segmentation.}
\textit{(a)} FlexICS transfers a concept from a single support image to a query in a different scene using box, scribble, point, or mask prompts. Green arrows indicate absolute mIoU improvements over the strongest baseline for each prompt type, in percentage points.
\textit{(b)} Accuracy--efficiency comparisons across the four prompt types. The vertical axis reports mIoU averaged over nine datasets; bubble area represents model parameters. Runtime is measured with both support and query inputs at $1024\times1024$ resolution.
}
\label{fig:teaser}
\captionsetup{hypcap=true}
\end{strip}
\begin{abstract}

In-context segmentation uses annotated reference examples to specify target concepts in new images. Existing approaches either support flexible visual prompts through segmentation-trained models but rely on learned segmentation priors, or use frozen visual representations for training-free inference but often handle only specific prompts or require auxiliary segmentation models. We introduce FlexICS, a training-free method that supports diverse prompts with a single frozen DINOv3 backbone. FlexICS converts reference annotations into foreground–background evidence and transfers target concepts through direct discriminative inference, without segmentation-specific training or auxiliary models. One-shot experiments across semantic, part, and personalized segmentation establish new state-of-the-art results on diverse datasets and prompts, while achieving approximately 9-22$\times$ faster inference than INSID3 and FoRIS in the DINOv3-B.
\end{abstract}
\section{Introduction}
\label{sec:intro}


Image segmentation plays an important role in understanding visual scenes and supports many applications, including autonomous driving \cite{Cordts_2016_CVPR, yu2020bdd100k, Neuhold_2017_ICCV}, robotics \cite{chiaroni2025promi, mccormac2017semanticfusion, rosinol2020kimera}, medical imaging \cite{candemir2014lung, ma2024segment, isensee2021nnu}, remote sensing \cite{zamir2019isaid, wang2021loveda, maggiori2017inria}, and augmented reality \cite{ko2020novel, sizintsev2021long, watson2023virtual}. In practice, segmentation needs are not limited to fixed semantic categories but vary across contexts, ranging from whole objects to fine-grained parts or specific instances. In-context segmentation (ICS) offers a more flexible approach by using annotated reference examples to directly specify the target concept at inference time. This allows the same model to segment different concepts at various levels of detail and across diverse domains without retraining for each target \cite{wang2023seggpt,meng2024segic,liu2024simple,cuttano2026insid3}.

Beyond adapting to diverse visual concepts, the practical use of ICS also depends on its ability to support different forms of reference annotations, including points, bounding boxes, scribbles, and segmentation masks \cite{kirillov2023segment}. Many existing methods achieve this flexibility through architectures specifically trained for segmentation or pretrained segmentation models, and therefore still rely on segmentation knowledge learned during training \cite{li2024visual,zou2023seem,marinis2025label,cuttano2026sansa}. Meanwhile, training-free ICS methods use existing visual representations without additional training, but often rely on auxiliary segmentation models such as SAM \cite{zhang2024personalize,liu2023matcher,zhang2024bridge}. 
More recently, INSID3 showed that the dense self-supervised features of DINOv3 exhibit strong spatial coherence and semantic correspondence, enabling effective ICS with a single frozen backbone \cite{oni2026dinov,cuttano2026insid3}, while ProMi explored training-free segmentation from bounding-box annotations \cite{chiaroni2025promi}. However, these methods still mainly focus on specific annotation types, while extending support to multiple forms of visual prompts through auxiliary models can increase architectural complexity and computational cost \cite{espinosa2025no,cuttano2026insid3}. This raises the question of whether a single frozen self-supervised backbone can support flexible visual prompting for ICS without segmentation-specific training or auxiliary segmentation models.

To answer this question, we propose FlexICS, an efficient method that operates entirely without training using a frozen DINOv3 backbone. FlexICS uses semantic correspondence across images to identify the target concept and the spatial consistency of features to distinguish regions within the query image. The core contribution of FlexICS lies in constructing and transferring foreground--background discriminative evidence for direct episode-specific inference, rather than introducing a new form of linear discriminant analysis. Specifically, FlexICS unifies heterogeneous visual prompts into foreground--background evidence on the support image and transfers local boundary contrasts to identify discriminative evidence on the unlabeled query. Instead of relying on direct prototype matching or explicit region construction and refinement, the method combines statistics from both images to estimate a query-adaptive linear discriminator. The entire process operates on a single frozen DINOv3 backbone without segmentation-specific training.

The main contributions of this work are as follows.
\begin{itemize}
    \item We introduce FlexICS, a training-free framework supporting flexible visual prompts, including points, boxes, scribbles, and masks, using a single frozen DINOv3 backbone without segmentation-trained decoders or auxiliary segmentation models.

    \item We propose a unified discriminative evidence-construction mechanism that converts support prompts into foreground--background evidence and transfers support boundary contrasts to obtain query-specific evidence. These statistics enable direct estimation of a query-adaptive linear discriminator without explicit region construction or iterative mask refinement.
    
    \item We evaluate FlexICS across semantic, part, and personalized segmentation benchmarks with diverse visual prompts. Extensive experiments demonstrate strong segmentation performance and efficient inference, while matched-backbone comparisons and component ablations assess the contribution of the proposed inference mechanism beyond the DINOv3 representations.

\end{itemize}

\section{Related Work}
\label{sec:related_work}

\paragraph{In-Context Segmentation.}

Early ICS methods learned to transfer reference annotations through image-to-image prediction \cite{wang2023images,wang2023seggpt} or specialized segmentation decoders \cite{meng2024segic,liu2024simple}. Later approaches supported diverse visual prompts through learned prompt interpretation, conditional prototypes, and adapters \cite{li2024visual,zou2023seem,marinis2025label,cuttano2026sansa}. Training-free methods instead leverage frozen visual features, often alongside pretrained segmentation models such as SAM \cite{zhang2024personalize,liu2023matcher,zhang2024bridge}. Other approaches directly exploit self-supervised representations through region-based inference \cite{cuttano2026insid3} or prototype-based matching for sparse annotations \cite{chiaroni2025promi,paramonov2024swiss}. However, flexible prompting often relies on segmentation-trained components, while self-supervised-only approaches have mainly focused on specific prompt types. FlexICS addresses this gap by unifying flexible prompt interpretation and query-adaptive discriminative inference using a single frozen self-supervised backbone.


\paragraph{Self-Supervised Visual Representations.}

Self-supervised vision models have shown the ability to learn representations rich in semantic information and spatial structure without annotated labels. DINO revealed the natural emergence of object-level information \cite{caron2021emerging}, while iBOT and VICRegL further improved local feature learning \cite{zhou2022ibot,bardes2022vicregl}. These representations also enable semantic correspondence across objects and parts, while organizing features into semantically consistent regions \cite{amir2022deep,hamilton2022stego,ziegler2022leopart}. DINOv2 and DINOv3 further improved the quality of dense features, with DINOv3 introducing Gram anchoring to preserve spatial structure during training \cite{oquab2024dinov,oni2026dinov}. In addition, recent studies have shown that visual concepts can be decoded from frozen representations using simple linear decision rules \cite{kaltampanidis2026direction,darcet2025capi}. While these studies mainly explore the properties of self-supervised representations, FlexICS focuses on how to use them for in-context segmentation, where reference information defines the target concept and the feature structure of the query image determines how to separate regions.
\begin{figure*}[t]
    \centering
    \includegraphics[width=\textwidth]{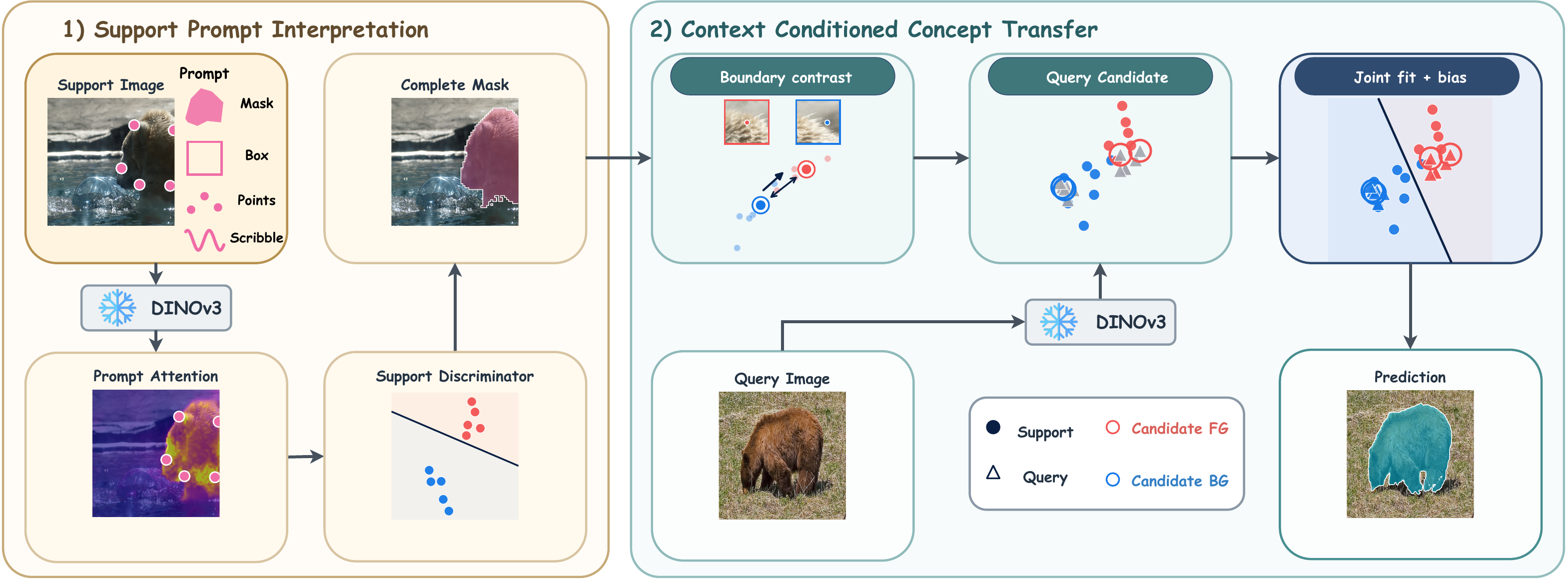}
    \caption{
    \textbf{Overview of FlexICS.}
    Given a support image with a visual prompt and an unlabeled query image, FlexICS performs two stages using a single frozen DINOv3 backbone.
    \textbf{(1) Support Prompt Interpretation:}
    Self-attention selects foreground-background representatives, followed by a linear discriminator to complete support labels. Mask prompts provide labels directly.
    \textbf{(2) Context-Conditioned Concept Transfer:}
    Support boundary contrasts guide query candidate selection. Support and query evidence are then combined to estimate the discriminative direction and calibrate the decision bias, producing the final segmentation mask.
    }
    \label{fig:flexics_overview}
\end{figure*}

\section{Method}
\label{sec:method}


Given a support image $I_s$ with a visual prompt $P_s$ and a query image $I_q$, in-context segmentation aims to predict a mask $\widehat M_q$ corresponding to the concept specified by $P_s$. As shown in Fig.~\ref{fig:flexics_overview}, FlexICS performs the process at inference time using a single frozen DINOv3 backbone \cite{oni2026dinov}.

We extract normalized final-layer patch features $X_s,X_q\in\mathbb{R}^{N\times d}$ for foreground-background discrimination. We also retain the pre-final-LayerNorm residual features $Z_s,Z_q\in\mathbb{R}^{N\times d}$ to capture local foreground-background contrasts. Both representations are obtained from the same backbone forward pass. For sparse prompt interpretation, we additionally use the final-block self-attention matrix $A_s$ of the support image.

\paragraph{Discriminative Inference Formulation.}
DINOv3 provides a foundation for concept transfer through spatially coherent representations and semantic correspondence across images \cite{oni2026dinov}. Building on these properties, FlexICS performs concept transfer through direct discriminative inference in the frozen feature space.

Specifically, DINOv3 patch embeddings encode segmentation information that can be decoded linearly \cite{oni2026dinov}. Motivated by this property, we formulate foreground-background discrimination using a linear decision function
\begin{equation}
    f(x)=w^\top x+b,
\end{equation}

where $x\in\mathbb{R}^d$ denotes a patch embedding, $w\in\mathbb{R}^d$ the discriminative direction, and $b\in\mathbb{R}$ the bias. A patch is classified as foreground when $f(x)>0$. For each episode, we estimate $w$ and $b$ from support evidence and unlabeled query statistics, without segmentation-specific training or gradient-based parameter updates. Hyperparameters are selected on labeled development data and fixed during evaluation.


However, linear decodability alone does not identify the discriminator for a prompted concept. Sparse prompts leave support labels incomplete, while foreground-background statistics may differ between support and query. FlexICS addresses these challenges in two stages. \textit{Support Prompt Interpretation} constructs foreground--background evidence and completes support labels. \textit{Context-Conditioned Concept Transfer} uses the completed labels to guide query-specific evidence selection and estimates a discriminator from both images.

\subsection{Support Prompt Interpretation}
\label{sec:prompt_interpretation}


Different visual prompts provide different foreground-background constraints. We unify sparse prompts into a set of observed support patches $O$, whose labels depend on the prompt type. Positive points and foreground scribbles identify foreground locations, while bounding boxes identify background patches entirely outside the box, assuming that the box encloses the target object. The remaining labels must be inferred, whereas mask prompts provide complete labels and bypass this completion process.

\paragraph{Attention-Guided Evidence Selection.}
Sparse prompts provide observed labels for only one class, while estimating a foreground-background discriminator requires evidence from both classes. We leverage DINOv3 self-attention to identify patches associated with the observed locations. Its context-dependent patch interactions provide an intra-image relational cue for selecting candidates belonging to the observed class.

For each unobserved patch $i$, we compute its affinity to $O$ using the $k$-th largest symmetrized attention score $(A_{s,ij}+A_{s,ji})/2$, where $j\in O$ and $k$ depends on the prompt type. High affinity suggests candidates for the observed class, while low affinity provides relative evidence for the opposite class. Visually related patches tend to interact more strongly within an image, making low affinity a provisional indication of the opposite class rather than a verified negative label.

Since affinity provides relational evidence rather than direct labels, we retain patches with stronger evidence for the initial discriminator estimation. Specifically, we partition the affinity scores of eligible unobserved patches into two groups by minimizing weighted within-group variance. Let $\bar a_H$ and $\bar a_L$ denote the high- and low-affinity group means. Patches with $a_i\geq\bar a_H$ are selected as representatives of the observed class, while those with $a_i\leq\bar a_L$ represent the opposite class. Observed patches retain their assigned labels, and intermediate-affinity patches are excluded from the initial estimation.

Thus, self-attention provides initial foreground-background representatives without directly assigning labels to the entire support image.

\paragraph{Support Discriminator and Label Completion.}
The selected representatives cover only part of the support image. However, the semantic structure and spatial coherence of DINOv3 embeddings motivate treating them as statistical anchors for both classes. From these anchors, we estimate a discriminative direction that favors foreground-background separation relative to within-class variation, extending the initial evidence to unlabeled patches.

Let $\mathcal R_F$ and $\mathcal R_B$ denote the foreground and background representative sets. We compute area-weighted class prototypes and a class-balanced within-class covariance:
\begin{equation}
\begin{aligned}
\omega_i^c
&=\frac{u_i^c}{\sum_{j\in\mathcal R_c}u_j^c},
\qquad
\mu_c=\sum_{i\in\mathcal R_c}\omega_i^c x_{s,i},\\
C_s
&=\frac12\sum_{c\in\{F,B\}}
\sum_{i\in\mathcal R_c}\omega_i^c
(x_{s,i}-\mu_c)(x_{s,i}-\mu_c)^\top.
\end{aligned}
\label{eq:support_representative_statistics}
\end{equation}
Here, $c\in\{F,B\}$, $u_i^c$ denotes the number of pixels in patch $i$ counted for class $c$, and $\omega_i^c$ is the corresponding class-normalized weight. For box prompts, foreground weights count only pixels inside the box, while background weights use the full patch area.

From these statistics, we estimate the discriminative direction and bias:
\begin{equation}
\begin{aligned}
(C_s+R_s)w_s &= \mu_F-\mu_B,\\
b_s &=-w_s^\top
\bigl((1-\beta)\mu_B+\beta\mu_F\bigr),
\end{aligned}
\label{eq:support_discriminant}
\end{equation}
where $R_s$ is a diagonal regularizer and $\beta$ controls the position of the decision boundary between the class prototypes.

Patches satisfying $f_s(x_{s,i})>0$, where $f_s(x)=w_s^\top x+b_s$, are assigned to foreground, and the remaining patches to background. We enforce the original prompt constraints to obtain the completed binary support mask $y_s\in\{0,1\}^N$. For mask prompts, $y_s$ is obtained from the annotation.

Unlike approaches that convert sparse prompts into masks using pretrained segmentation models such as SAM \cite{kirillov2023segment}, this process relies only on the frozen DINOv3 backbone \cite{oni2026dinov}, without auxiliary segmentation models or segmentation-specific training.

\subsection{Context-Conditioned Concept Transfer}
\label{sec:concept_transfer}

From the completed support mask $y_s$, we compute foreground and background prototypes $p_s,n_s$ and a class-balanced within-class covariance $W_s$, using uniform patch weights within each class. Each query is processed independently using only the support evidence and the current unlabeled query, without accessing query ground-truth labels or sharing statistics across queries.



Support prototypes summarize the prompted concept, but direct query matching relies on absolute feature correspondence without explicitly capturing the foreground-background distinction in the query. We instead use completed support labels to identify oriented foreground-background feature differences and find compatible local query differences. Transferring relative contrast provides query-specific evidence before fitting the discriminator.

\paragraph{Boundary-Contrast Query Candidates.}
We begin with neighboring support patch pairs crossing the foreground-background boundary. Let $\mathcal E_s^\partial$ denote these pairs, oriented from foreground $f$ to background $b$. Using the residual features $Z_s$, we aggregate their local differences into a contrast direction:
\begin{equation}
h=\frac{1}{|\mathcal E_s^\partial|}
\sum_{(f,b)\in\mathcal E_s^\partial}
\frac{z_{s,f}-z_{s,b}}
{\|z_{s,f}-z_{s,b}\|_2}.
\label{eq:boundary_contrast}
\end{equation}


The direction $h$ summarizes the oriented foreground-background contrast associated with the prompted concept on the support. We use it to score whether local feature differences in the query exhibit a compatible contrast:

\begin{equation}
c_{uv}=h^\top(z_{q,u}-z_{q,v}),
\label{eq:query_contrast}
\end{equation}


where $(u,v)$ is a query patch pair at a predefined local offset. Subtraction cancels shared feature components, reducing reliance on absolute correspondence. As the query difference is unnormalized, $c_{uv}$ reflects both contrast alignment and magnitude. Transfer assumes DINOv3 sufficiently preserves the target's oriented foreground--background contrast across images, which may fail under strong context shifts or distractors with similar contrasts.





We select a small fraction of query edges with the largest $|c_{uv}|$. For each selected pair, the endpoint with the higher projection onto $h$ provides foreground evidence, while the other provides background evidence. These provisional candidates reflect support-conditioned local contrasts rather than confirmed query labels, and require neither query annotations nor intermediate region construction.

Using the corresponding normalized features $X_q$, we aggregate foreground candidates by the coordinate-wise median to obtain $p_q$, and background candidates by the mean to obtain $n_q$.

\paragraph{Joint Discriminator Estimation.}
The support and query prototypes provide foreground-background evidence under different image contexts. However, combining prototype differences alone may yield unstable discriminative directions when features vary substantially within each class or across images. We therefore combine the prototype differences from both images while accounting for within-class variation and discrepancies between corresponding prototypes:
\begin{equation}
\begin{aligned}
\delta &=\frac12\bigl[(p_s-n_s)+(p_q-n_q)\bigr],\\
H &=W_s
+\frac18(p_s-p_q)(p_s-p_q)^\top\\
&\quad+\frac18(n_s-n_q)(n_s-n_q)^\top+R.
\end{aligned}
\label{eq:joint_geometry}
\end{equation}


Here, $\delta$ combines discriminative evidence from both images. The matrix $W_s$ reduces the influence of directions with high within-class variation on the support, while the two outer-product terms penalize directions along which corresponding support and query prototypes disagree. The matrix $R$ is a diagonal regularizer. The factor $1/8$ is motivated by equal class weighting $(1/2)$ and the between-context covariance term $(1/4)$ for equally weighted support and query statistics. We use support-only within-class covariance because query candidate labels are uncertain, yielding a regularized pooled-covariance approximation rather than an empirical pooled covariance.

The query-adaptive discriminative direction is then obtained by directly solving
\begin{equation}
Hw=\delta,
\label{eq:joint_discriminant}
\end{equation}
without gradient-based updates.

\paragraph{Bias Calibration and Prediction.}

Once the query-adaptive direction $w$ is estimated, segmentation requires a decision threshold. To account for differences between support and query projection scores, we determine the bias using completed support labels and unlabeled query scores.

Let $s_i=w^\top x_{s,i}$ and $q_i=w^\top x_{q,i}$ denote the support and query projection scores. We define two calibration anchors:
\begin{equation}
\begin{aligned}
m &=w^\top\frac{p_s+n_s+p_q+n_q}{4},\\
\tau &=\arg\max_t
\operatorname{IoU}\left(\mathbb{1}[s_i>t],y_s\right).
\end{aligned}
\label{eq:calibration_anchors}
\end{equation}

The prototype midpoint $m$ and support-optimal threshold $\tau$ provide complementary threshold references. The latter is recomputed for each query-dependent $w$.

We combine these anchors as $c=(1-\alpha)m+\alpha\tau$, where $\alpha$ follows fixed prompt-backbone configurations, allowing context-dependent weighting for selected box or mask settings. We further define a contrast level $g=\max(\frac12w^\top\delta,\varepsilon)$ and estimate the bias by
\begin{equation}
b=\arg\min_{\tilde b}
\left[
\frac1N\sum_{i=1}^N
\bigl(|q_i+\tilde b|-g\bigr)^2
+(\tilde b+c)^2
\right].
\label{eq:bias_calibration}
\end{equation}




The first term is a two-margin surrogate for estimated contrast, without assuming a two-point query-score distribution. The second anchors the threshold to support--query evidence. We solve this one-dimensional objective without iterative mask refinement.


The query scores are given by $f(x_{q,i})=q_i+b$. We apply a global presence check to reject predictions whose foreground features show insufficient semantic compatibility with the support foreground. Otherwise, the continuous score map is bilinearly upsampled to the original image resolution and thresholded at zero to obtain the mask $\widehat M_q$.

\section{Experiments}
\label{sec:experiments}

\begin{table*}[!t]
\centering
\caption{\textbf{One-shot multi-prompt segmentation} with box, point, and mask prompts (mIoU in \%, $\uparrow$).
Points use five fixed-spread positive points. Gray scores indicate training-dataset overlap and are excluded from per-dataset ranking.
The best eligible score is \textbf{bold with light-gray highlighting} and the second-best is \underline{underlined}.
Mean averages all nine datasets, including gray scores.
FoRIS and INSID3 use SAM2 to convert box and point prompts into support masks.
\#Params counts all loaded models and M denotes millions.}
\label{tab:multiprompt-full9}

\begingroup
\footnotesize
\setlength{\tabcolsep}{2.1pt}
\renewcommand{\arraystretch}{1.08}

\resizebox{\textwidth}{!}{%
\begin{tabular}{@{}l l@{\hspace{2pt}}r *{10}{r}@{}}
\toprule
\multicolumn{3}{c}{}
& \multicolumn{5}{c}{\textbf{Semantic}}
& \multicolumn{2}{c}{\textbf{Part}}
& \multicolumn{2}{c}{\textbf{Personalized}}
& \\
\cmidrule(lr){4-8}
\cmidrule(lr){9-10}
\cmidrule(lr){11-12}

\textbf{Method}
& \textbf{Encoder}
& \textbf{\#Params}
& \textbf{CAMO}
& \textbf{COCO-$20^{i}$}
& \textbf{ColonDB}
& \textbf{X-Ray}
& \textbf{LVIS-$92^{i}$}
& \textbf{PACO}
& \textbf{PASCAL}
& \textbf{DAVIS}
& \textbf{PerMIS}
& \textbf{Mean} \\
\midrule

\multicolumn{13}{@{}l}{\textbf{Box}} \\
\midrule
\multicolumn{13}{@{}l}{\textbf{Trained baselines}} \\

SANSA & SAM2 & 251M
& \cellcolor[gray]{0.90}\textbf{71.43}
& \textcolor[gray]{0.55}{67.44}
& 12.74
& 53.53
& \cellcolor[gray]{0.90}\textbf{26.46}
& 20.18
& 34.82
& 52.14
& 42.95
& 42.41 \\

LabelAnything & ViT-B & 117M
& 53.48
& \textcolor[gray]{0.55}{37.87}
& 11.79
& 31.75
& 14.79
& 15.65
& 31.31
& 29.68
& 14.38
& 26.74 \\

DINOv & Swin-L & 225M
& 29.02
& \textcolor[gray]{0.55}{37.40}
& 9.49
& 31.61
& 14.18
& 16.76
& 33.15
& 34.10
& 13.15
& 24.32 \\

SEEM & Focal-L & 341M
& 20.89
& \textcolor[gray]{0.55}{15.95}
& 10.39
& 37.88
& \textcolor[gray]{0.55}{8.34}
& 17.25
& 31.47
& 34.86
& 25.37
& 22.49 \\

\midrule
\multicolumn{13}{@{}l}{\textbf{Training-free methods}} \\

FoRIS & DINOv3-B + SAM2 & 310M
& 68.02
& \cellcolor[gray]{0.90}\textbf{47.28}
& \underline{21.94}
& \underline{65.47}
& 25.19
& \underline{28.94}
& \underline{43.74}
& \underline{53.86}
& \underline{47.64}
& \underline{44.68} \\

INSID3 & DINOv3-B + SAM2 & 310M
& 65.32
& \underline{45.59}
& 16.44
& 32.99
& 24.62
& 26.54
& 40.71
& 49.41
& 47.52
& 38.79 \\

\textbf{FlexICS (Ours)} & DINOv3-B & 86M
& \underline{69.14}
& 44.43
& \cellcolor[gray]{0.90}\textbf{40.85}
& \cellcolor[gray]{0.90}\textbf{72.38}
& \underline{26.02}
& \cellcolor[gray]{0.90}\textbf{29.02}
& \cellcolor[gray]{0.90}\textbf{45.06}
& \cellcolor[gray]{0.90}\textbf{55.01}
& \cellcolor[gray]{0.90}\textbf{57.73}
& \cellcolor[gray]{0.90}\textbf{48.85} \\

\specialrule{0.6pt}{1.4ex}{2pt}
\specialrule{0.6pt}{0pt}{0.8ex}

\multicolumn{13}{@{}l}{\textbf{Points}} \\
\midrule
\multicolumn{13}{@{}l}{\textbf{Trained baselines}} \\

SANSA & SAM2 & 251M
& \cellcolor[gray]{0.90}\textbf{71.42}
& \textcolor[gray]{0.55}{69.11}
& 10.93
& \underline{46.28}
& 26.44
& 20.05
& 35.43
& 50.36
& 40.64
& 41.19 \\

LabelAnything & ViT-B & 117M
& 53.64
& \textcolor[gray]{0.55}{36.14}
& 11.56
& 32.66
& 14.59
& 15.76
& 31.78
& 29.98
& 14.97
& 26.79 \\

DINOv & Swin-L & 225M
& 47.55
& \textcolor[gray]{0.55}{70.75}
& 9.57
& 37.15
& 23.26
& 17.90
& 35.72
& 47.27
& 23.90
& 34.79 \\

SEEM & Focal-L & 341M
& 50.96
& \textcolor[gray]{0.55}{34.99}
& 10.68
& 41.58
& \textcolor[gray]{0.55}{13.22}
& 18.97
& 34.92
& \cellcolor[gray]{0.90}\textbf{54.06}
& \cellcolor[gray]{0.90}\textbf{59.40}
& 35.42 \\

\midrule
\multicolumn{13}{@{}l}{\textbf{Training-free methods}} \\

FoRIS & DINOv3-B + SAM2 & 310M
& \underline{70.30}
& \underline{50.65}
& \underline{21.91}
& 44.82
& \underline{27.63}
& \underline{26.50}
& \underline{37.93}
& \underline{53.35}
& 48.08
& \underline{42.35} \\

INSID3 & DINOv3-B + SAM2 & 310M
& 64.36
& 46.71
& 16.03
& 32.14
& 25.10
& 24.35
& 35.27
& 48.74
& 47.57
& 37.81 \\

\textbf{FlexICS (Ours)} & DINOv3-B & 86M
& 68.44
& \cellcolor[gray]{0.90}\textbf{53.73}
& \cellcolor[gray]{0.90}\textbf{39.50}
& \cellcolor[gray]{0.90}\textbf{82.99}
& \cellcolor[gray]{0.90}\textbf{30.30}
& \cellcolor[gray]{0.90}\textbf{32.21}
& \cellcolor[gray]{0.90}\textbf{43.06}
& 50.47
& \underline{50.23}
& \cellcolor[gray]{0.90}\textbf{50.10} \\

\specialrule{0.6pt}{1.4ex}{2pt}
\specialrule{0.6pt}{0pt}{0.8ex}

\multicolumn{13}{@{}l}{\textbf{Mask}} \\
\midrule
\multicolumn{13}{@{}l}{\textbf{Trained baselines}} \\

SANSA & SAM2 & 251M
& \cellcolor[gray]{0.90}\textbf{72.06}
& \textcolor[gray]{0.55}{70.14}
& 13.61
& 63.94
& 29.75
& 21.95
& 36.20
& \underline{57.02}
& 48.45
& 45.90 \\

LabelAnything & ViT-B & 117M
& 53.38
& \textcolor[gray]{0.55}{45.95}
& 12.04
& 30.69
& 18.80
& 16.41
& 31.05
& 35.97
& 24.37
& 29.85 \\

DINOv & Swin-L & 225M
& 48.12
& \textcolor[gray]{0.55}{71.13}
& 9.63
& 36.77
& 23.32
& 18.47
& 36.37
& 47.24
& 22.35
& 34.82 \\

SEEM & Focal-L & 341M
& 53.06
& \textcolor[gray]{0.55}{37.53}
& 10.44
& 43.11
& \textcolor[gray]{0.55}{14.23}
& 19.38
& 35.62
& 55.17
& \underline{59.16}
& 36.41 \\

\midrule
\multicolumn{13}{@{}l}{\textbf{Training-free methods}} \\

FoRIS & DINOv3-B & 86M
& \underline{71.45}
& \underline{57.31}
& \underline{19.03}
& \underline{64.12}
& \underline{33.86}
& \underline{33.69}
& \underline{51.67}
& 54.70
& 49.11
& \underline{48.33} \\

INSID3 & DINOv3-B & 86M
& 65.79
& 51.76
& 15.94
& 32.98
& 29.93
& 28.48
& 42.89
& 49.36
& 46.67
& 40.42 \\

\textbf{FlexICS (Ours)} & DINOv3-B & 86M
& 70.41
& \cellcolor[gray]{0.90}\textbf{58.17}
& \cellcolor[gray]{0.90}\textbf{43.28}
& \cellcolor[gray]{0.90}\textbf{89.07}
& \cellcolor[gray]{0.90}\textbf{38.89}
& \cellcolor[gray]{0.90}\textbf{38.60}
& \cellcolor[gray]{0.90}\textbf{56.62}
& \cellcolor[gray]{0.90}\textbf{63.46}
& \cellcolor[gray]{0.90}\textbf{68.20}
& \cellcolor[gray]{0.90}\textbf{58.52} \\

\bottomrule
\end{tabular}%
}
\endgroup
\end{table*}

\begin{table*}[!t]
\centering
\begingroup
\caption{\textbf{One-shot mask-prompt segmentation} (mIoU in \%, $\uparrow$).
Gray scores indicate training-split overlap and are excluded from per-dataset ranking.
The best eligible score is \textbf{bold with light-gray highlighting} and the second-best is \underline{underlined}.
Mean averages all 20 datasets, including gray scores.
GF-SAM uses our DINOv3-L and SAM reproduction.
\#Params counts all loaded models and M denotes millions.}
\label{tab:main_oneshot20}
\small
\setlength{\tabcolsep}{1.6pt}
\renewcommand{\arraystretch}{1.08}

\resizebox{\textwidth}{!}{%
\begin{tabular}{@{}l*{5}{r}!{\hspace{1.0pt}\color[gray]{0.70}\vrule width 0.35pt\hspace{1.0pt}}*{3}{r}!{\hspace{1.0pt}\color[gray]{0.70}\vrule width 0.35pt\hspace{1.0pt}}*{3}{r}@{}}
\toprule
 & \multicolumn{5}{c!{\hspace{1.0pt}\color[gray]{0.70}\vrule width 0.35pt\hspace{1.0pt}}}{\textit{Task-specific fine-tuning}}
 & \multicolumn{3}{c!{\hspace{1.0pt}\color[gray]{0.70}\vrule width 0.35pt\hspace{1.0pt}}}{\textit{Mask-supervised}}
 & \multicolumn{3}{c}{\textit{Unsupervised}} \\
\cmidrule(lr){2-6}
\cmidrule(lr){7-9}
\cmidrule(l){10-12}

\textbf{Dataset}
 & Painter~\cite{wang2023images}
 & SegGPT~\cite{wang2023seggpt}
 & SINE~\cite{liu2024simple}
 & DiffewS~\cite{zhu2024unleashing}
 & SegIC~\cite{meng2024segic}
 & PerSAM~\cite{zhang2024personalize}
 & Matcher~\cite{liu2023matcher}

 & GF-SAM~\cite{zhang2024bridge}
 & INSID3~\cite{cuttano2026insid3}
 & FoRIS~\cite{hu2026foris}
 & \begin{tabular}[t]{@{}c@{}}\textbf{FlexICS}\\[-1.4pt]\textbf{(Ours)}\end{tabular} \\

\textit{Encoder}
 & \footnotesize ViT & \footnotesize ViT
 & \footnotesize DINOv2 & \footnotesize Diffusion
 & \footnotesize DINOv2 & \footnotesize SAM
 & \footnotesize DINOv2+SAM
 & \footnotesize DINOv3+SAM & \footnotesize DINOv3
 & \footnotesize DINOv3 & \footnotesize DINOv3 \\

\textit{\#Params}
 & \footnotesize 371M & \footnotesize 371M
 & \footnotesize 323M & \footnotesize 1290M
 & \footnotesize 433M & \footnotesize 641M
 & \footnotesize 945M
 & \footnotesize 944M & \footnotesize 303M
 & \footnotesize 303M & \footnotesize 303M \\

\midrule
\multicolumn{12}{@{}l}{\textit{\textbf{Semantic}}} \\

COCO-$20^{i}$
 & \textcolor[gray]{0.55}{32.67}
 & \textcolor[gray]{0.55}{53.14}
 & \textcolor[gray]{0.55}{64.49}
 & \textcolor[gray]{0.55}{71.66}
 & \textcolor[gray]{0.55}{70.80}
 & 22.02 & 51.81 & 53.19 & 57.60
 & \underline{60.90}
 & \cellcolor[gray]{0.90}\textbf{61.14} \\

LVIS-$92^{i}$
 & 10.57 & 19.25 & 31.29 & 30.51
 & \textcolor[gray]{0.55}{39.95}
 & 11.50 & 33.00 & 34.73 & 41.80
 & \underline{42.80}
 & \cellcolor[gray]{0.90}\textbf{45.16} \\

SUIM
 & 29.09 & 34.90 & 50.70 & 48.90 & 52.50
 & 28.70 & 44.10 & 49.37 & 54.90
 & \underline{59.10}
 & \cellcolor[gray]{0.90}\textbf{59.39} \\

iSAID
 & 23.22
 & \textcolor[gray]{0.55}{31.36}
 & 38.33 & 43.90 & 46.80
 & 19.20 & 35.44 & 44.39 & 52.10
 & \underline{53.60}
 & \cellcolor[gray]{0.90}\textbf{54.07} \\

X-Ray
 & 34.34
 & \cellcolor[gray]{0.90}\textbf{90.29}
 & 41.31 & 39.89 & 30.79
 & 32.76 & 74.62 & 62.78 & 78.80
 & 87.60
 & \underline{89.37} \\

CAMO
 & 62.10 & 66.62 & 74.30 & 65.70
 & \cellcolor[gray]{0.90}\textbf{80.49}
 & 41.35 & 62.39 & 77.00 & 73.49
 & 73.74
 & \underline{78.03} \\

MVTec
 & 13.72 & 51.37 & 35.67 & 23.46 & 11.96
 & 14.82 & 24.84 & 38.06 & 42.55
 & \underline{58.73}
 & \cellcolor[gray]{0.90}\textbf{62.29} \\

Surface
 & 32.11 & 53.20 & 29.54 & 38.21 & 27.73
 & 20.52 & 35.91 & 52.36 & 56.73
 & \underline{61.66}
 & \cellcolor[gray]{0.90}\textbf{64.94} \\

Trans10K-v2
 & 23.62 & 43.82 & 49.51
 & \cellcolor[gray]{0.90}\textbf{58.69}
 & \underline{58.34}
 & 41.08 & 53.40 & 56.70 & 45.58
 & 52.87 & 57.98 \\

PolypGen
 & 10.99 & 31.03 & 13.26 & 15.34 & 11.28
 & 11.59 & 22.22 & 29.87 & 35.55
 & \underline{39.21}
 & \cellcolor[gray]{0.90}\textbf{49.46} \\

ClinicDB
 & 11.78 & 42.54 & 15.87 & 18.02 & 12.87
 & 11.43 & 28.09 & 32.53 & 37.94
 & \underline{43.60}
 & \cellcolor[gray]{0.90}\textbf{60.23} \\

ColonDB
 & 9.71
 & \underline{43.85}
 & 10.56 & 12.84 & 9.74
 & 9.41 & 25.02 & 28.72 & 39.01
 & 41.73
 & \cellcolor[gray]{0.90}\textbf{51.25} \\

ETIS
 & 4.90 & 26.71 & 5.55 & 5.84 & 5.05
 & 4.81 & 15.41 & 18.22 & 26.71
 & \underline{32.51}
 & \cellcolor[gray]{0.90}\textbf{50.23} \\

Fundus
 & 9.62
 & \cellcolor[gray]{0.90}\textbf{35.20}
 & 9.83 & 9.57 & 9.57
 & 9.58 & 9.16 & 9.70 & 12.18
 & 19.38
 & \underline{34.71} \\

DeepGlobe
 & 5.97 & 23.16 & 5.63 & 10.66 & 8.96
 & 4.17 & 6.37 & 13.02 & 18.09
 & \cellcolor[gray]{0.90}\textbf{24.80}
 & \underline{24.36} \\

\midrule
\multicolumn{12}{@{}l}{\textit{\textbf{Part}}} \\

PASCAL
 & 34.66 & 39.77 & 36.20 & 36.56 & 39.72
 & 31.35 & 42.90 & 45.35 & 50.50
 & \underline{55.80}
 & \cellcolor[gray]{0.90}\textbf{57.31} \\

PACO
 & 14.10
 & \textcolor[gray]{0.55}{13.50}
 & 23.30 & 22.80 & 25.90
 & 22.50 & 34.70 & 33.73 & 38.70
 & \underline{41.90}
 & \cellcolor[gray]{0.90}\textbf{42.50} \\

PartImageNet
 & 23.54 & 33.67 & 27.65 & 26.97 & 28.76
 & 23.30 & 37.52 & 31.42 & 40.68
 & \underline{45.78}
 & \cellcolor[gray]{0.90}\textbf{49.88} \\

\midrule
\multicolumn{12}{@{}l}{\textit{\textbf{Personalized}}} \\

PerMIS
 & 15.93
 & \cellcolor[gray]{0.90}\textbf{71.53}
 & 41.20 & 31.86 & 49.52
 & 45.68 & 63.80 & 48.34 & 67.00
 & 58.75
 & \underline{69.03} \\

DAVIS
 & 36.17
 & \underline{61.52}
 & 51.84 & 46.59 & 52.58
 & 48.48 & 60.31 & 54.64 & 56.68
 & 56.60
 & \cellcolor[gray]{0.90}\textbf{62.55} \\

\midrule
\textbf{Mean}
 & 21.94 & 43.32 & 32.80 & 32.90 & 33.67
 & 22.71 & 38.05 & 40.71 & 46.33
 & \underline{50.55}
 & \cellcolor[gray]{0.90}\textbf{56.19} \\

\bottomrule
\end{tabular}%
}
\endgroup
\end{table*}

\subsection{Experimental Setup}
\label{sec:experimental_setup}

\paragraph{Benchmarks and metrics.}
We evaluate one-shot in-context segmentation with box, point, and mask prompts across semantic segmentation (COCO-$20^{i}$~\cite{lin2014coco,nguyen2019fwb}, LVIS-$92^{i}$~\cite{gupta2019lvis,liu2023matcher}, CAMO~\cite{le2019anabranch}, Chest X-Ray~\cite{candemir2014lung,jaeger2014chest}, and CVC-ColonDB~\cite{bernal2012colon}), part segmentation (PACO~\cite{ramanathan2023paco} and PASCAL-Part~\cite{chen2014pascalpart}), and personalized segmentation (DAVIS~\cite{perazzi2016davis} and PerMIS~\cite{samuel2024waldo}). Each episode contains one reference image and one query image. Dataset-level mIoU follows each benchmark's native protocol, and the reported mean weights datasets equally.

Following the multi-prompt evaluation settings~\cite{cuttano2026sansa,marinis2025label}, applicable methods receive the same reference--query pairs and prompts. Boxes tightly enclose the reference foreground, points comprise five fixed-spread positive clicks, and masks provide the full reference annotation. Episodes and prompts remain fixed across runs. Sampling and prompt-generation details are given in supplementary Sections A.1--A.3.

We additionally evaluate mask prompting on SUIM~\cite{islam2020suim}, iSAID~\cite{zamir2019isaid,yao2021scale}, MVTec AD~\cite{bergmann2019mvtec}, Surface, Trans10K-v2~\cite{xie2021transparent}, PolypGen~\cite{ali2023polypgen}, CVC-ClinicDB~\cite{bernal2015clinic}, ETIS-Larib~\cite{bernal2017endovis}, FIVES~\cite{jin2022fives}, DeepGlobe~\cite{demir2018deepglobe}, and PartImageNet, giving 20 datasets in total. Video evaluation is reported in supplementary Section D.5.


\paragraph{Baselines.}
The multi-prompt comparison includes trained methods SANSA~\cite{cuttano2026sansa}, Label Anything~\cite{marinis2025label}, DINOv~\cite{li2024visual}, and SEEM~\cite{zou2023seem}, alongside training-free FoRIS~\cite{hu2026foris} and INSID3~\cite{cuttano2026insid3}. Since the latter two require support masks, SAM2 converts their box and point prompts into masks. All three self-supervised methods use DINOv3-B/16 in this comparison, while FlexICS uses no auxiliary segmenter.

The extended mask-prompt benchmark additionally compares Painter~\cite{wang2023images}, SegGPT~\cite{wang2023seggpt}, SINE~\cite{liu2024simple}, DiffewS~\cite{zhu2024unleashing}, SegIC~\cite{meng2024segic}, PerSAM~\cite{zhang2024personalize}, Matcher~\cite{liu2023matcher}, and GF-SAM~\cite{zhang2024bridge}. Our GF-SAM reproduction uses public DINOv3-L/16 and SAM ViT-H checkpoints without INSID3 feature debiasing. Gray scores mark training-dataset overlap and are excluded from per-dataset rankings but retained in dataset means, which summarize the mixed evaluation regimes rather than a strictly disjoint generalization setting. Baseline and configuration details appear in supplementary Sections A.4 and B.1--B.5.

\subsection{Main Results}
\label{sec:main_results}


\paragraph{Multi-prompt segmentation.}
Table~\ref{tab:multiprompt-full9} shows that FlexICS achieves the highest nine-dataset mean with boxes, points, and masks, obtaining 48.85, 50.10, and 58.52 mIoU, respectively. These improve upon the strongest previous means by 4.17, 7.75, and 10.19 points, with the best eligible scores on 6/9, 6/9, and 8/9 datasets. Gains extend to Chest X-Ray with point prompts (+36.71 points over SANSA) and ColonDB with boxes (+18.91 points over FoRIS). With the same DINOv3-B backbone and complete support masks, FlexICS exceeds FoRIS and INSID3 by 10.19 and 18.10 points, respectively, showing that its improvement is not explained by encoder choice or sparse-support completion alone. Scribble results and point-count comparisons are provided in supplementary Sections D.1 and D.4.

\paragraph{Extended mask-prompt generalization.}

Table~\ref{tab:main_oneshot20} evaluates 20 mask-prompt datasets with DINOv3-L. FlexICS achieves 56.19 mean mIoU, outperforming FoRIS (50.55) and INSID3 (46.33). It surpasses FoRIS on 19/20 datasets and achieves the best eligible score on 14/20, including all three part datasets. Five-shot results are provided in supplementary Sections D.2--D.3.

\subsection{Inference Efficiency}
\label{sec:inference_efficiency}

Table~\ref{tab:runtime_multiprompt} shows the lowest latency and peak memory usage for FlexICS under both prompt types. Relative to INSID3 and FoRIS, FlexICS is approximately $10.9\times$ and $21.6\times$ faster for masks and $8.6\times$ and $16.7\times$ faster for boxes. It also requires no auxiliary segmenter for sparse prompts. In the separate component profile, concept transfer and threshold calibration together take only 2.39--2.49 ms per pair across the four prompt types, while feature extraction dominates the measured runtime. Full timing protocols, component measurements, and additional comparisons are provided in supplementary Sections E.1--E.4.

\subsection{Qualitative Results}
\label{sec:qualitative}

\begin{figure}[H]
    \centering
    \includegraphics[width=\columnwidth]{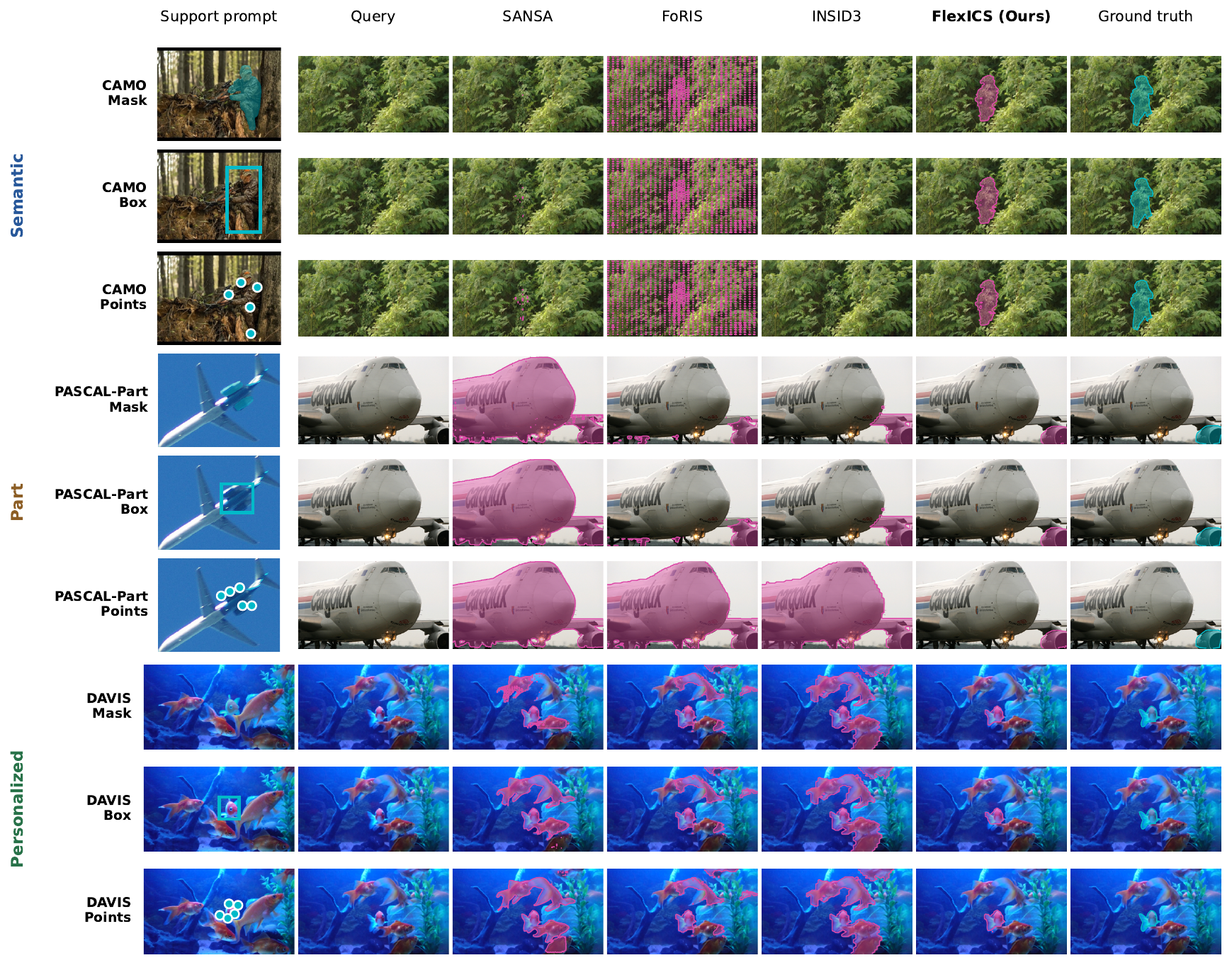}
    \caption{\textbf{Qualitative comparison across visual prompts.}
    Examples from semantic (CAMO), part (PASCAL-Part), and personalized (DAVIS) segmentation with mask, box, and point prompts. Pink and cyan indicate predicted and ground-truth masks, respectively.}
    \label{fig:qualitative_comparison}
\end{figure}

Figure~\ref{fig:qualitative_comparison} illustrates segmentation at different target granularities. In the selected CAMO examples, FlexICS identifies the camouflaged target where some baselines miss regions or include background. On PASCAL-Part, it better preserves the annotated aircraft engine rather than expanding to a larger aircraft region, while the DAVIS examples highlight visually similar distractors. Additional comparisons and examples of prompt ambiguity are provided in supplementary Sections F.1--F.2.


\begin{table}[!htbp]
\centering
\begingroup
\caption{\textbf{Inference efficiency with box and mask prompts.}
Measurements use 100 fixed PACO-Part support--query pairs at $1024\times1024$ on an NVIDIA RTX 5090 with batch size 1 and 10 warm-up runs.
Timing includes fresh support/query encoding, prompt processing, segmentation, and output resizing without feature caching, but excludes loading, input preprocessing, and data transfers.
LabelAnything uses FP16 and other methods use BF16.
D3-B denotes DINOv3-B/16 and SAM2 uses Hiera-L. Peak is maximum allocated GPU memory. Best and second-best results are \textbf{bold} and \underline{underlined}.}
\label{tab:runtime_multiprompt}
\small
\setlength{\tabcolsep}{4pt}

\resizebox{\columnwidth}{!}{%
\begin{tabular}{@{}llrrr@{}}
\toprule
\textbf{Method}
& \textbf{Encoder}
& \shortstack{Runtime\\(ms) $\downarrow$}
& \shortstack{Params\\(M) $\downarrow$}
& \shortstack{Peak\\(GB) $\downarrow$} \\
\midrule

\multicolumn{5}{@{}l}{\textit{\textbf{Box}}} \\

SANSA
& SAM2
& 55.63 & 250.63 & \underline{1.84} \\

LabelAnything
& ViT-B/16
& \underline{52.66} & \underline{117.11} & 3.07 \\

DINOv
& Swin-L
& 256.67 & 224.62 & 5.88 \\

SEEM
& Focal-L
& 122.33 & 341.18 & 2.29 \\

FoRIS~\cite{hu2026foris}
& D3-B + SAM2
& 707.66 & 310.10 & 2.35 \\

INSID3~\cite{cuttano2026insid3}
& D3-B + SAM2
& 362.01 & 310.10 & 2.35 \\

\rowcolor[gray]{0.94}
\textbf{FlexICS (Ours)}
& D3-B
& \textbf{42.28} & \textbf{85.67} & \textbf{0.73} \\

\midrule

\multicolumn{5}{@{}l}{\textit{\textbf{Mask}}} \\

SANSA
& SAM2
& 55.63 & 250.63 & 1.85 \\

LabelAnything
& ViT-B/16
& \underline{52.80} & \underline{117.11} & 3.07 \\

DINOv
& Swin-L
& 256.88 & 224.62 & 5.88 \\

SEEM
& Focal-L
& 121.86 & 341.18 & 2.29 \\

FoRIS~\cite{hu2026foris}
& D3-B
& 696.77 & \textbf{85.67} & 1.11 \\

INSID3~\cite{cuttano2026insid3}
& D3-B
& 351.26 & \textbf{85.67} & \underline{1.09} \\

\rowcolor[gray]{0.94}
\textbf{FlexICS (Ours)}
& D3-B
& \textbf{32.22} & \textbf{85.67} & \textbf{0.54} \\

\bottomrule
\end{tabular}%
}
\endgroup
\end{table}

\begin{table}[!htbp]
\centering
\caption{
\textbf{Component ablations with box prompts}
(mIoU in \%, $\uparrow$).
All variants use the same frozen DINOv3-B backbone and matched one-shot episodes on COCO-$20^{i}$ and PASCAL-Part.
Mean denotes the unweighted average over the two datasets.
Best scores are \textbf{bold with light-gray highlighting}, and second-best scores are \underline{underlined}.
}
\label{tab:component_ablation}
\begingroup
\small
\setlength{\tabcolsep}{4pt}
\renewcommand{\arraystretch}{1.08}

\resizebox{\columnwidth}{!}{%
\begin{tabular}{@{}lrrr@{}}
\toprule
\textbf{Variant}
& \textbf{COCO-$20^{i}$}
& \textbf{PASCAL-Part}
& \textbf{Mean} \\
\midrule

w/o Support discriminant
& 37.78 & 41.76 & 39.77 \\

w/o Query candidates
& 28.71 & 29.12 & 28.92 \\

w/o Joint covariance
& 41.59 & 41.07 & 41.33 \\

w/o Decision calibration
& \underline{43.39}
& \underline{44.58}
& \underline{43.99} \\

\textbf{FlexICS (Ours)}
& \cellcolor[gray]{0.90}\textbf{44.43}
& \cellcolor[gray]{0.90}\textbf{45.06}
& \cellcolor[gray]{0.90}\textbf{44.75} \\

\bottomrule
\end{tabular}%
}
\endgroup
\end{table}

\subsection{Component Ablation}
\label{sec:component_ablation}

We evaluate component removals with a fixed DINOv3-B backbone and matched one-shot episodes. Table~\ref{tab:component_ablation} reports box-prompt results on COCO-$20^{i}$ and PASCAL-Part, while supplementary Sections C.1--C.2 specify the replacement rules and extend the prompt-wise analysis.


Removing the support discriminator lowers mean mIoU from 44.75 to 39.77, supporting the role of discriminative support completion. Removing query candidates produces the largest decrease, to 28.92, while removing joint covariance and decision calibration reduces the mean to 41.33 and 43.99. These matched-backbone results support the complementary roles of support completion, query-conditioned evidence, and calibrated discrimination. Supplementary Sections C.3--C.7 organize the corresponding evidence, sensitivity analyses, and statistical details.
\section{Conclusion}


We present FlexICS, a training-free approach to in-context segmentation that supports diverse visual prompts using a single frozen DINOv3 backbone. By combining attention-guided evidence selection with direct discriminative inference, FlexICS transfers target concepts without segmentation-specific training or auxiliary models. Experiments demonstrate strong generalization across tasks and domains with substantially lower inference costs, showing that frozen self-supervised representations can support flexible segmentation through directly estimated decision boundaries. However, FlexICS may struggle with ambiguous prompts or foreground--background features that resist linear separation. It predicts one binary target mask at a time rather than jointly segmenting multiple concepts or instances.
 It also handles one target concept at a time, leaving multi-concept and instance-level segmentation for future work. Advances in self-supervised representations may further improve its robustness and flexibility.

{
    \small
    \bibliographystyle{ieeenat_fullname}
    \bibliography{main}

@String(CVPR= {IEEE Conf. Comput. Vis. Pattern Recog.})

@String(ICCV= {Int. Conf. Comput. Vis.})

@String(CVPRW= {IEEE Conf. Comput. Vis. Pattern Recog. Worksh.})

@String(CVPR  = {CVPR})

@String(ICCV  = {ICCV})

@String(CVPRW= {CVPRW})

@inproceedings{zhang2024personalize,
  title={Personalize segment anything model with one shot},
  author={Zhang, Renrui and Jiang, Zhengkai and Guo, Ziyu and Yan, Shilin and Pan, Junting and Dong, Hao and Qiao, Yu and Peng, Gao and Li, Hongsheng},
  booktitle={International Conference on Learning Representations},
  volume={2024},
  pages={18250--18279},
  year={2024}
}

@inproceedings{liu2023matcher,
 author = {Liu, Yang and Zhu, Muzhi and Li, Hengtao and Chen, Hao and Wang, Xinlong and Shen, Chunhua},
 booktitle = {International Conference on Learning Representations},
 editor = {B. Kim and Y. Yue and S. Chaudhuri and K. Fragkiadaki and M. Khan and Y. Sun},
 pages = {17904--17925},
 title = {Matcher: Segment Anything with One Shot Using All-Purpose Feature Matching},
 url = {https://proceedings.iclr.cc/paper_files/paper/2024/file/4df9a5e6bad9e64ebcea453e031142bb-Paper-Conference.pdf},
 volume = {2024},
 year = {2024}
}

@inproceedings{meng2024segic,
  title={Segic: Unleashing the emergent correspondence for in-context segmentation},
  author={Meng, Lingchen and Lan, Shiyi and Li, Hengduo and Alvarez, Jose M and Wu, Zuxuan and Jiang, Yu-Gang},
  booktitle={European Conference on Computer Vision},
  pages={203--220},
  year={2024},
  organization={Springer}
}

@article{liu2024simple,
  title={A simple image segmentation framework via in-context examples},
  author={Liu, Yang and Jing, Chenchen and Li, Hengtao and Zhu, Muzhi and Chen, Hao and Wang, Xinlong and Shen, Chunhua},
  journal={Advances in Neural Information Processing Systems},
  volume={37},
  pages={25095--25119},
  year={2024}
}

@article{zhang2024bridge,
  title={Bridge the points: Graph-based few-shot segment anything semantically},
  author={Zhang, Anqi and Gao, Guangyu and Jiao, Jianbo and Liu, Chi H and Wei, Yunchao},
  journal={Advances in neural information processing systems},
  volume={37},
  pages={33232--33261},
  year={2024}
}

@article{zhu2024unleashing,
  title={Unleashing the potential of the diffusion model in few-shot semantic segmentation},
  author={Zhu, Muzhi and Liu, Yang and Luo, Zekai and Jing, Chenchen and Chen, Hao and Xu, Guangkai and Wang, Xinlong and Shen, Chunhua},
  journal={Advances in Neural Information Processing Systems},
  volume={37},
  pages={42672--42695},
  year={2024}
}

@InProceedings{cuttano2026insid3,
    author    = {Cuttano, Claudia and Trivigno, Gabriele and Reich, Christoph and Cremers, Daniel and Masone, Carlo and Roth, Stefan},
    title     = {INSID3: Training-Free In-Context Segmentation with DINOv3},
    booktitle = {Proceedings of the IEEE/CVF Conference on Computer Vision and Pattern Recognition (CVPR)},
    month     = {June},
    year      = {2026},
    pages     = {21638-21648}
}

@inproceedings{kirillov2023segment,
  title={Segment anything},
  author={Kirillov, Alexander and Mintun, Eric and Ravi, Nikhila and Mao, Hanzi and Rolland, Chloe and Gustafson, Laura and Xiao, Tete and Whitehead, Spencer and Berg, Alexander C and Lo, Wan-Yen and others},
  booktitle={2023 IEEE/CVF international conference on computer vision (ICCV)},
  pages={3992--4003},
  year={2023},
  organization={IEEE}
}

@article{
    oquab2024dinov,
    title={{DINO}v2: Learning Robust Visual Features without Supervision},
    author={Maxime Oquab and Timoth{\'e}e Darcet and Th{\'e}o Moutakanni and Huy V. Vo and Marc Szafraniec and Vasil Khalidov and Pierre Fernandez and Daniel HAZIZA and Francisco Massa and Alaaeldin El-Nouby and Mido Assran and Nicolas Ballas and Wojciech Galuba and Russell Howes and Po-Yao Huang and Shang-Wen Li and Ishan Misra and Michael Rabbat and Vasu Sharma and Gabriel Synnaeve and Hu Xu and Herve Jegou and Julien Mairal and Patrick Labatut and Armand Joulin and Piotr Bojanowski},
    journal={Transactions on Machine Learning Research},
    issn={2835-8856},
    year={2024},
    url={https://openreview.net/forum?id=a68SUt6zFt},
    note={Featured Certification}
}

@article{oni2026dinov,
    title={{DINO}v3},
    author={Oriane Sim{\'e}oni and Huy V. Vo and Maximilian Seitzer and Federico Baldassarre and Maxime Oquab and Cijo Jose and Vasil Khalidov and Marc Szafraniec and Seung Eun Yi and Michael Ramamonjisoa and Francisco Massa and Daniel HAZIZA and Luca Wehrstedt and Jianyuan Wang and Timoth{\'e}e Darcet and Th{\'e}o Moutakanni and Leonel Sentana and Claire Roberts and Andrea Vedaldi and Jamie Tolan and John Brandt and Camille Couprie and Julien Mairal and Herve Jegou and Patrick Labatut and Piotr Bojanowski},
    journal={Transactions on Machine Learning Research},
    issn={2835-8856},
    year={2026},
    url={https://openreview.net/forum?id=2NlGyqNjns},
    note={Featured Certification}
}

@inproceedings{wang2023images,
  title={Images speak in images: A generalist painter for in-context visual learning},
  author={Wang, Xinlong and Wang, Wen and Cao, Yue and Shen, Chunhua and Huang, Tiejun},
  booktitle={2023 IEEE/CVF Conference on Computer Vision and Pattern Recognition (CVPR)},
  pages={6830--6839},
  year={2023},
  organization={IEEE}
}

@article{wang2023seggpt,
  title={Seggpt: Segmenting everything in context},
  author={Wang, Xinlong and Zhang, Xiaosong and Cao, Yue and Wang, Wen and Shen, Chunhua and Huang, Tiejun},
  journal={arXiv preprint arXiv:2304.03284},
  year={2023}
}

@article{cuttano2026sansa,
  title={Sansa: Unleashing the hidden semantics in sam2 for few-shot segmentation},
  author={Cuttano, Claudia and Trivigno, Gabriele and Averta, Giuseppe and Masone, Carlo},
  journal={Advances in Neural Information Processing Systems},
  volume={38},
  pages={118923--118957},
  year={2025}
}

@article{hu2026foris,
  title={FoRIS: Progressive Foreground Refinement for Training-Free In-Context Segmentation},
  author={Hu, Ming and Yin, Jianfu and Dou, Mingyu and Zhang, Miaomiao and Wang, Yao and Hu, Cong and Hu, Bingliang and Wang, Quan},
  journal={arXiv preprint arXiv:2609.03384},
  year={2026}
}

@inproceedings{carion2026sam,
  title={Sam 3: Segment anything with concepts},
  author={Carion, Nicolas and Gustafson, Laura and Hu, Yuan-Ting and Debnath, Shoubhik and Hu, Ronghang and Suris Coll-Vinent, Didac and Ryali, Chaitanya and Alwala, Kalyan Vasudev and Khedr, Haitham and Huang, Andrew and others},
  booktitle={International conference on learning representations},
  volume={2026},
  pages={138846--138923},
  year={2026}
}

@inproceedings{lin2014coco,
  title={Microsoft coco: Common objects in context},
  author={Lin, Tsung-Yi and Maire, Michael and Belongie, Serge and Hays, James and Perona, Pietro and Ramanan, Deva and Doll{\'a}r, Piotr and Zitnick, C Lawrence},
  booktitle={European conference on computer vision},
  pages={740--755},
  year={2014},
  organization={Springer}
}

@inproceedings{nguyen2019fwb,
  title={Feature weighting and boosting for few-shot segmentation},
  author={Nguyen, Khoi and Todorovic, Sinisa},
  booktitle={2019 IEEE/CVF international conference on computer vision (ICCV)},
  pages={622--631},
  year={2019},
  organization={IEEE}
}

@inproceedings{gupta2019lvis,
  title={Lvis: A dataset for large vocabulary instance segmentation},
  author={Gupta, Agrim and Dollar, Piotr and Girshick, Ross},
  booktitle={2019 IEEE/CVF Conference on Computer Vision and Pattern Recognition (CVPR)},
  pages={5351--5359},
  year={2019},
  organization={IEEE}
}

@inproceedings{islam2020suim,
  title={Semantic segmentation of underwater imagery: Dataset and benchmark},
  author={Islam, Md Jahidul and Edge, Chelsey and Xiao, Yuyang and Luo, Peigen and Mehtaz, Muntaqim and Morse, Christopher and Enan, Sadman Sakib and Sattar, Junaed},
  booktitle={2020 IEEE/RSJ international conference on intelligent robots and systems (IROS)},
  pages={1769--1776},
  year={2020},
  organization={IEEE}
}

@article{zamir2019isaid,
  title={isaid: A large-scale dataset for instance segmentation in aerial images},
  author={Zamir, Syed Waqas and Arora, Aditya and Gupta, Akshita and Khan, Salman and Sun, Guolei and Khan, Fahad Shahbaz and Zhu, Fan and Shao, Ling and Xia, Gui-Song and Bai, Xiang},
  journal={arXiv preprint arXiv:1905.12886},
  year={2019}
}

@article{yao2021scale,
  title={Scale-aware detailed matching for few-shot aerial image semantic segmentation},
  author={Yao, Xiwen and Cao, Qinglong and Feng, Xiaoxu and Cheng, Gong and Han, Junwei},
  journal={IEEE Transactions on Geoscience and Remote Sensing},
  volume={60},
  pages={1--11},
  year={2021},
  publisher={IEEE}
}

@article{candemir2014lung,
  title={Lung segmentation in chest radiographs using anatomical atlases with nonrigid registration},
  author={Candemir, Sema and Jaeger, Stefan and Palaniappan, Kannappan and Musco, Jonathan P and Singh, Rahul K and Xue, Zhiyun and Karargyris, Alexandros and Antani, Sameer and Thoma, George and McDonald, Clement J},
  journal={IEEE transactions on medical imaging},
  volume={33},
  number={2},
  pages={577--590},
  year={2013},
  publisher={IEEE}
}

@article{jaeger2014chest,
  title={Automatic tuberculosis screening using chest radiographs},
  author={Jaeger, Stefan and Karargyris, Alexandros and Candemir, Sema and Folio, Les and Siegelman, Jenifer and Callaghan, Fiona and Xue, Zhiyun and Palaniappan, Kannappan and Singh, Rahul K and Antani, Sameer and others},
  journal={IEEE transactions on medical imaging},
  volume={33},
  number={2},
  pages={233--245},
  year={2013},
  publisher={IEEE}
}

@article{le2019anabranch,
  title={Anabranch network for camouflaged object segmentation},
  author={Le, Trung-Nghia and Nguyen, Tam V and Nie, Zhongliang and Tran, Minh-Triet and Sugimoto, Akihiro},
  journal={Computer vision and image understanding},
  volume={184},
  pages={45--56},
  year={2019},
  publisher={Elsevier}
}

@inproceedings{bergmann2019mvtec,
  title={MVTec AD—A comprehensive real-world dataset for unsupervised anomaly detection},
  author={Bergmann, Paul and Fauser, Michael and Sattlegger, David and Steger, Carsten},
  booktitle={2019 IEEE/CVF Conference on Computer Vision and Pattern Recognition (CVPR)},
  pages={9584--9592},
  year={2019},
  organization={IEEE}
}

@article{bao2021triplet,
  title={Triplet-graph reasoning network for few-shot metal generic surface defect segmentation.},
  author={Bao, Yanqi and Song, Kechen and Liu, Jie and Wang, Yanyan and Yan, Yunhui and Yu, Han and Li, Xingjie},
  journal={IEEE Trans. Instrum. Meas.},
  volume={70},
  number={5},
  pages={1--11},
  year={2021}
}

@article{xie2021transparent,
  title={Segmenting transparent object in the wild with transformer},
  author={Xie, Enze and Wang, Wenjia and Wang, Wenhai and Sun, Peize and Xu, Hang and Liang, Ding and Luo, Ping},
  journal={arXiv preprint arXiv:2101.08461},
  year={2021}
}

@article{ali2023polypgen,
  title={A multi-centre polyp detection and segmentation dataset for generalisability assessment},
  author={Ali, Sharib and Jha, Debesh and Ghatwary, Noha and Realdon, Stefano and Cannizzaro, Renato and Salem, Osama E and Lamarque, Dominique and Daul, Christian and Riegler, Michael A and Anonsen, Kim V and others},
  journal={Scientific Data},
  volume={10},
  number={1},
  pages={75},
  year={2023},
  publisher={Nature Publishing Group UK, London}
}

@article{bernal2015clinic,
  title={WM-DOVA maps for accurate polyp highlighting in colonoscopy: Validation vs. saliency maps from physicians},
  author={Bernal, Jorge and S{\'a}nchez, F Javier and Fern{\'a}ndez-Esparrach, Gloria and Gil, Debora and Rodr{\'\i}guez, Cristina and Vilari{\~n}o, Fernando},
  journal={Computerized medical imaging and graphics},
  volume={43},
  pages={99--111},
  year={2015},
  publisher={Elsevier}
}

@article{bernal2012colon,
  title={Towards automatic polyp detection with a polyp appearance model},
  author={Bernal, Jorge and S{\'a}nchez, Javier and Vilarino, Fernando},
  journal={Pattern Recognition},
  volume={45},
  number={9},
  pages={3166--3182},
  year={2012},
  publisher={Elsevier}
}

@article{bernal2017endovis,
  title={Comparative validation of polyp detection methods in video colonoscopy: results from the MICCAI 2015 endoscopic vision challenge},
  author={Bernal, Jorge and Tajkbaksh, Nima and Sanchez, Francisco Javier and Matuszewski, Bogdan J and Chen, Hao and Yu, Lequan and Angermann, Quentin and Romain, Olivier and Rustad, Bj{\o}rn and Balasingham, Ilangko and others},
  journal={IEEE transactions on medical imaging},
  volume={36},
  number={6},
  pages={1231--1249},
  year={2017},
  publisher={IEEE}
}

@article{jin2022fives,
  title={Fives: A fundus image dataset for artificial intelligence based vessel segmentation},
  author={Jin, Kai and Huang, Xingru and Zhou, Jingxing and Li, Yunxiang and Yan, Yan and Sun, Yibao and Zhang, Qianni and Wang, Yaqi and Ye, Juan},
  journal={Scientific data},
  volume={9},
  number={1},
  pages={475},
  year={2022},
  publisher={Nature Publishing Group UK, London}
}

@inproceedings{demir2018deepglobe,
  title={Deepglobe 2018: A challenge to parse the earth through satellite images},
  author={Demir, Ilke and Koperski, Krzysztof and Lindenbaum, David and Pang, Guan and Huang, Jing and Basu, Saikat and Hughes, Forest and Tuia, Devis and Raskar, Ramesh},
  booktitle={2018 IEEE/CVF Conference on Computer Vision and Pattern Recognition Workshops (CVPRW)},
  pages={172--17209},
  year={2018},
  organization={IEEE}
}

@inproceedings{chen2014pascalpart,
  title={Detect what you can: Detecting and representing objects using holistic models and body parts},
  author={Chen, Xianjie and Mottaghi, Roozbeh and Liu, Xiaobai and Fidler, Sanja and Urtasun, Raquel and Yuille, Alan},
  booktitle={Proceedings of the IEEE conference on computer vision and pattern recognition},
  pages={1971--1978},
  year={2014}
}

@inproceedings{ramanathan2023paco,
  title={Paco: Parts and attributes of common objects},
  author={Ramanathan, Vignesh and Kalia, Anmol and Petrovic, Vladan and Wen, Yi and Zheng, Baixue and Guo, Baishan and Wang, Rui and Marquez, Aaron and Kovvuri, Rama and Kadian, Abhishek and others},
  booktitle={2023 IEEE/CVF Conference on Computer Vision and Pattern Recognition (CVPR)},
  pages={7141--7151},
  year={2023},
  organization={IEEE}
}

@inproceedings{he2022partimagenet,
  title={Partimagenet: A large, high-quality dataset of parts},
  author={He, Ju and Yang, Shuo and Yang, Shaokang and Kortylewski, Adam and Yuan, Xiaoding and Chen, Jie-Neng and Liu, Shuai and Yang, Cheng and Yu, Qihang and Yuille, Alan},
  booktitle={European Conference on Computer Vision},
  pages={128--145},
  year={2022},
  organization={Springer}
}

@article{samuel2024waldo,
  title={Where's waldo: Diffusion features for personalized segmentation and retrieval},
  author={Samuel, Dvir and Ben-Ari, Rami and Levy, Matan and Darshan, Nir and Chechik, Gal},
  journal={Advances in Neural Information Processing Systems},
  volume={37},
  pages={128160--128181},
  year={2024}
}

@inproceedings{perazzi2016davis,
  title={A benchmark dataset and evaluation methodology for video object segmentation},
  author={Perazzi, Federico and Pont-Tuset, Jordi and McWilliams, Brian and Van Gool, Luc and Gross, Markus and Sorkine-Hornung, Alexander},
  booktitle={Proceedings of the IEEE conference on computer vision and pattern recognition},
  pages={724--732},
  year={2016}
}

@article{ponttuset2017davis,
  title={The 2017 davis challenge on video object segmentation},
  author={Pont-Tuset, Jordi and Perazzi, Federico and Caelles, Sergi and Arbel{\'a}ez, Pablo and Sorkine-Hornung, Alex and Van Gool, Luc},
  journal={arXiv preprint arXiv:1704.00675},
  year={2017}
}

@article{qi2026dcsam,
  title={Dc-sam: In-context segment anything in images and videos via dual consistency},
  author={Qi, Mengshi and Zhu, Pengfei and Li, Xiangtai and Bi, Xiaoyang and Qi, Lu and Ma, Huadong and Yang, Ming-Hsuan},
  journal={IEEE Transactions on Pattern Analysis and Machine Intelligence},
  year={2025},
  publisher={IEEE}
}

@inproceedings{chiaroni2025promi,
  title={ProMi: An Efficient Prototype-Mixture Baseline for Few-Shot Segmentation with Bounding-Box Annotations},
  author={Chiaroni, Florent and Ayub, Ali and Ahmad, Ola},
  booktitle={2025 IEEE International Conference on Robotics and Automation (ICRA)},
  pages={1669--1676},
  year={2025},
  organization={IEEE}
}

@inproceedings{Cordts_2016_CVPR,
  title={The cityscapes dataset for semantic urban scene understanding},
  author={Cordts, Marius and Omran, Mohamed and Ramos, Sebastian and Rehfeld, Timo and Enzweiler, Markus and Benenson, Rodrigo and Franke, Uwe and Roth, Stefan and Schiele, Bernt},
  booktitle={Proceedings of the IEEE conference on computer vision and pattern recognition},
  pages={3213--3223},
  year={2016}
}

@article{ko2020novel,
  title={Novel method of semantic segmentation applicable to augmented reality},
  author={Ko, Tae-young and Lee, Seung-ho},
  journal={Sensors},
  volume={20},
  number={6},
  pages={1737},
  year={2020},
  publisher={MDPI}
}

@inproceedings{marinis2025label,
  title={Label anything: Multi-class few-shot semantic segmentation with visual prompts},
  author={Marinis, Pasquale De and Fanelli, Nicola and Scaringi, Raffaele and Colonna, Emanuele and Fiameni, Giuseppe and Vessio, Gennaro and Castellano, Giovanna},
  booktitle={ECAI 2025: 28th European Conference on Artificial Intelligence 25-30 October 2025, Bologna, Italy-Including 14th Conference on Prestigious Applications of Intelligent Systems (PAIS 2025) Proceedings},
  pages={4016--4023},
  year={2025},
  organization={SAGE Publications, 1 Oliver's Yard, 55 City Road, London, EC1Y 1SP}
}

@article{espinosa2025no,
  title={No time to train! training-free reference-based instance segmentation},
  author={Espinosa, Miguel and Yang, Chenhongyi and Ericsson, Linus and McDonagh, Steven and Crowley, Elliot J},
  journal={arXiv preprint arXiv:2507.02798},
  year={2025}
}

@inproceedings{li2024visual,
  title={Visual In-Context Prompting},
  author={Li, Feng and Jiang, Qing and Zhang, Hao and Ren, Tianhe and Liu, Shilong and Zou, Xueyan and Xu, Huaizhe and Li, Hongyang and Yang, Jianwei and Li, Chunyuan and Zhang, Lei and Gao, Jianfeng},
  booktitle={Proceedings of the IEEE/CVF Conference on Computer Vision and Pattern Recognition},
  pages={12861--12871},
  year={2024}
}

@inproceedings{zou2023seem,
  title={Segment Everything Everywhere All at Once},
  author={Zou, Xueyan and Yang, Jianwei and Zhang, Hao and Li, Feng and Li, Linjie and Wang, Jianfeng and Wang, Lijuan and Gao, Jianfeng and Lee, Yong Jae},
  booktitle={Advances in Neural Information Processing Systems},
  volume={36},
  year={2023}
}

@inproceedings{paramonov2024swiss,
  title={Swiss dino: Efficient and versatile vision framework for on-device personal object search},
  author={Paramonov, Kirill and Zhong, Jia-Xing and Michieli, Umberto and Moon, Jijoong and Ozay, Mete},
  booktitle={2024 IEEE/RSJ International Conference on Intelligent Robots and Systems (IROS)},
  pages={2564--2571},
  year={2024},
  organization={IEEE}
}

@inproceedings{caron2021emerging,
  title={Emerging Properties in Self-Supervised Vision Transformers},
  author={Caron, Mathilde and Touvron, Hugo and Misra, Ishan and J{\'e}gou, Herv{\'e} and Mairal, Julien and Bojanowski, Piotr and Joulin, Armand},
  booktitle={Proceedings of the IEEE/CVF International Conference on Computer Vision},
  pages={9650--9660},
  year={2021}
}

@inproceedings{zhou2022ibot,
  title={iBOT: Image BERT Pre-Training with Online Tokenizer},
  author={Zhou, Jinghao and Wei, Chen and Wang, Huiyu and Shen, Wei and Xie, Cihang and Yuille, Alan and Kong, Tao},
  booktitle={International Conference on Learning Representations},
  year={2022}
}

@inproceedings{bardes2022vicregl,
  title={VICRegL: Self-Supervised Learning of Local Visual Features},
  author={Bardes, Adrien and Ponce, Jean and LeCun, Yann},
  booktitle={Advances in Neural Information Processing Systems},
  volume={35},
  year={2022}
}

@article{amir2022deep,
	  author    = {Shir Amir and Yossi Gandelsman and Shai Bagon and Tali Dekel},
    title     = {Deep ViT Features as Dense Visual Descriptors}, 
	  journal   = {ECCVW What is Motion For?},
	  year      = {2022},
  }

@inproceedings{hamilton2022stego,
  title={Unsupervised Semantic Segmentation by Distilling Feature Correspondences},
  author={Hamilton, Mark and Zhang, Zhoutong and Hariharan, Bharath and Snavely, Noah and Freeman, William T.},
  booktitle={International Conference on Learning Representations},
  year={2022}
}

@inproceedings{ziegler2022leopart,
  title={Self-Supervised Learning of Object Parts for Semantic Segmentation},
  author={Ziegler, Adrian and Asano, Yuki M.},
  booktitle={Proceedings of the IEEE/CVF Conference on Computer Vision and Pattern Recognition},
  pages={14502--14511},
  year={2022}
}

@article{darcet2025capi,
  title={Cluster and Predict Latent Patches for Improved Masked Image Modeling},
  author={Darcet, Timoth{\'e}e and Baldassarre, Federico and Oquab, Maxime and Mairal, Julien and Bojanowski, Piotr},
  journal={Transactions on Machine Learning Research},
  year={2025}
}

@inproceedings{kaltampanidis2026direction,
  title={Which direction to choose? an analysis on the representation power of self-supervised vits in downstream tasks},
  author={Kaltampanidis, Yannis and Doumanoglou, Alexandros and Zarpalas, Dimitrios},
  booktitle={World Conference on Explainable Artificial Intelligence},
  pages={376--399},
  year={2025},
  organization={Springer}
}

@inproceedings{yu2020bdd100k,
  title={Bdd100k: A diverse driving dataset for heterogeneous multitask learning},
  author={Yu, Fisher and Chen, Haofeng and Wang, Xin and Xian, Wenqi and Chen, Yingying and Liu, Fangchen and Madhavan, Vashisht and Darrell, Trevor},
  booktitle={2020 IEEE/CVF conference on computer vision and pattern recognition (CVPR)},
  pages={2633--2642},
  year={2020},
  organization={IEEE}
}

@inproceedings{Neuhold_2017_ICCV,
  title={The mapillary vistas dataset for semantic understanding of street scenes},
  author={Neuhold, Gerhard and Ollmann, Tobias and Rota Bulo, Samuel and Kontschieder, Peter},
  booktitle={Proceedings of the IEEE international conference on computer vision},
  pages={4990--4999},
  year={2017}
}

@inproceedings{mccormac2017semanticfusion,
  title={Semanticfusion: Dense 3d semantic mapping with convolutional neural networks},
  author={McCormac, John and Handa, Ankur and Davison, Andrew and Leutenegger, Stefan},
  booktitle={2017 IEEE International Conference on Robotics and automation (ICRA)},
  pages={4628--4635},
  year={2017},
  organization={IEEE}
}

@inproceedings{rosinol2020kimera,
  title={Kimera: an open-source library for real-time metric-semantic localization and mapping},
  author={Rosinol, Antoni and Abate, Marcus and Chang, Yun and Carlone, Luca},
  booktitle={2020 IEEE international conference on robotics and automation (ICRA)},
  pages={1689--1696},
  year={2020},
  organization={IEEE}
}

@article{ma2024segment,
  title={Segment anything in medical images},
  author={Ma, Jun and He, Yuting and Li, Feifei and Han, Lin and You, Chenyu and Wang, Bo},
  journal={Nature communications},
  volume={15},
  number={1},
  pages={654},
  year={2024},
  publisher={Nature Publishing Group UK, London}
}

@article{isensee2021nnu,
  title={nnU-Net: a self-configuring method for deep learning-based biomedical image segmentation},
  author={Isensee, Fabian and Jaeger, Paul F and Kohl, Simon AA and Petersen, Jens and Maier-Hein, Klaus H},
  journal={Nature methods},
  volume={18},
  number={2},
  pages={203--211},
  year={2021},
  publisher={Nature Publishing Group US, New York}
}

@inproceedings{wang2021loveda,
    title={Love{DA}: A Remote Sensing Land-Cover Dataset for Domain Adaptive Semantic Segmentation},
    author={Junjue Wang and Zhuo Zheng and Ailong Ma and Xiaoyan Lu and Yanfei Zhong},
    booktitle={Thirty-fifth Conference on Neural Information Processing Systems Datasets and Benchmarks Track (Round 2)},
    year={2021},
    url={https://openreview.net/forum?id=bLBIbVaGDu}
}

@inproceedings{maggiori2017inria,
  title={Can semantic labeling methods generalize to any city? the inria aerial image labeling benchmark},
  author={Maggiori, Emmanuel and Tarabalka, Yuliya and Charpiat, Guillaume and Alliez, Pierre},
  booktitle={2017 IEEE International geoscience and remote sensing symposium (IGARSS)},
  pages={3226--3229},
  year={2017},
  organization={IEEE}
}

@article{sizintsev2021long,
  title={Long-range augmented reality with dynamic occlusion rendering},
  author={Sizintsev, Mikhail and Mithun, Niluthpol Chowdhury and Chiu, Han-Pang and Samarasekera, Supun and Kumar, Rakesh},
  journal={IEEE Transactions on Visualization and Computer Graphics},
  volume={27},
  number={11},
  pages={4236--4244},
  year={2021},
  publisher={IEEE}
}

@inproceedings{watson2023virtual,
  title={Virtual occlusions through implicit depth},
  author={Watson, Jamie and Sayed, Mohamed and Qureshi, Zawar and Brostow, Gabriel J and Vicente, Sara and Mac Aodha, Oisin and Firman, Michael},
  booktitle={2023 IEEE/CVF Conference on Computer Vision and Pattern Recognition (CVPR)},
  pages={9053--9064},
  year={2023},
  organization={IEEE}
}

@inproceedings{bolya2025perception,
  title={Perception Encoder: The Best Visual Embeddings Are Not at the Output of the Network},
  author={Daniel Bolya and Po-Yao Huang and Peize Sun and Jang Hyun Cho and Andrea Madotto and Chen Wei and Tengyu Ma and Jiale Zhi and Jathushan Rajasegaran and Hanoona Abdul Rasheed and Junke Wang and Marco Monteiro and Hu Xu and Shiyu Dong and Nikhila Ravi and Shang-Wen Li and Piotr Dollar and Christoph Feichtenhofer},
  booktitle={Advances in Neural Information Processing Systems},
  year={2025},
  url={https://openreview.net/forum?id=INqBOmwIpG}
}

@inproceedings{ravi2024sam2,
  title={SAM 2: Segment Anything in Images and Videos},
  author={Nikhila Ravi and Valentin Gabeur and Yuan-Ting Hu and Ronghang Hu and Chaitanya Ryali and Tengyu Ma and Haitham Khedr and Roman R{\"a}dle and Chloe Rolland and Laura Gustafson and Eric Mintun and Junting Pan and Kalyan Vasudev Alwala and Nicolas Carion and Chao-Yuan Wu and Ross Girshick and Piotr Doll{\'a}r and Christoph Feichtenhofer},
  booktitle={International Conference on Learning Representations},
  year={2025},
  url={https://arxiv.org/abs/2408.00714}
}
}
\clearpage
\setcounter{page}{1}
\maketitlesupplementary
\raggedbottom


\providecommand{\tblbest}[1]{\cellcolor[gray]{0.90}\textbf{#1}}
\providecommand{\tblsecond}[1]{\underline{#1}}
\providecommand{\tblgray}[1]{\textcolor[gray]{0.55}{#1}}

\setcounter{tocdepth}{2}
\tableofcontents

\vspace{0.5em}

\appendix
\setcounter{section}{0}
\setcounter{table}{0}
\setcounter{figure}{0}
\setcounter{equation}{0}
\renewcommand{\thetable}{\arabic{table}}
\renewcommand{\thefigure}{\arabic{figure}}
\renewcommand{\theequation}{\arabic{equation}}

This supplementary material provides the evaluation protocols, implementation details, and additional analyses for FlexICS. Section A describes the datasets and prompt generation. Section B details the statistical estimators. Section C examines components and sensitivity. Sections D and E report extended segmentation results and inference efficiency. Section F presents qualitative examples and the scope of inference. Section G investigates evidence transfer and discriminability in frozen feature spaces. Within each experimental setting, the best eligible result across methods is highlighted in bold and the second-best is underlined.

\section{Evaluation Data and Protocols}
\label{app:benchmark_protocol}

\subsection{Dataset Definitions and Evaluation Metrics}
\label{app:dataset_protocols}
Following Sec.~4.1 of the main paper, the multi-prompt benchmark includes nine datasets covering semantic, part, and personalized segmentation. The extended mask-prompt evaluation covers 20 datasets. Table~\ref{tab:supp_dataset_manifest} summarizes the evaluation coverage and episode counts. Five-shot evaluation uses the 19 datasets with sufficient reference images and excludes PerMIS, whose objects have only three annotated images.

\begin{table}[!tbp]
\centering\small

\renewcommand{\arraystretch}{1.08}
\setlength{\tabcolsep}{2pt}
\caption{\textbf{Evaluation datasets.} $\dagger$ marks datasets used in the multi-prompt benchmark. All datasets also appear in the extended mask-prompt evaluation.}
\label{tab:supp_dataset_manifest}
\begin{tabular*}{\columnwidth}{@{\extracolsep{\fill}}llr@{}}
\toprule
\textbf{Group} & \textbf{Dataset} & \textbf{Episodes} \\
\midrule
\textbf{Semantic} & \textbf{\mbox{COCO-$20^{i}$}}$^{\dagger}$~\cite{lin2014coco,nguyen2019fwb} & 4,000 \\
 & \textbf{\mbox{LVIS-$92^{i}$}}$^{\dagger}$~\cite{gupta2019lvis} & 23,000 \\
 & \textbf{CAMO}$^{\dagger}$~\cite{le2019anabranch} & 2,655 \\
 & \textbf{X-Ray}$^{\dagger}$~\cite{candemir2014lung,jaeger2014chest} & 600 \\
 & \textbf{ColonDB}$^{\dagger}$~\cite{bernal2012colon} & 1,140 \\
 & \textbf{SUIM}~\cite{islam2020suim} & 3,859 \\
 & \textbf{iSAID}~\cite{zamir2019isaid} & 10,063 \\
 & \textbf{MVTec}~\cite{bergmann2019mvtec} & 1,146 \\
 & \textbf{Surface}~\cite{bao2021triplet} & 1,683 \\
 & \textbf{Trans10K-v2}~\cite{xie2021transparent} & 5,363 \\
 & \textbf{PolypGen}~\cite{ali2023polypgen} & 4,554 \\
 & \textbf{ClinicDB}~\cite{bernal2015clinic} & 186 \\
 & \textbf{ETIS}~\cite{bernal2017endovis} & 588 \\
 & \textbf{Fundus}~\cite{jin2022fives} & 200 \\
 & \textbf{DeepGlobe}~\cite{demir2018deepglobe} & 200 \\
\midrule
\textbf{Part} & \textbf{PASCAL}$^{\dagger}$~\cite{chen2014pascalpart} & 8,459 \\
 & \textbf{PACO}$^{\dagger}$~\cite{ramanathan2023paco} & 10,000 \\
 & \textbf{PartImageNet}~\cite{he2022partimagenet} & 14,252 \\
\midrule
\textbf{Personalized} & \textbf{DAVIS}$^{\dagger}$~\cite{perazzi2016davis,ponttuset2017davis} & 3,862 \\
 & \textbf{PerMIS}$^{\dagger}$~\cite{samuel2024waldo} & 432 \\
\bottomrule
\end{tabular*}
\end{table}

We report mIoU following the native protocol of each benchmark. Within each fold, foreground intersections and unions are aggregated per class before computing IoU. Class IoUs are averaged within each fold and then across folds. The cross-dataset mean gives equal weight to each dataset. We use the same aggregation for FlexICS and its ablations.

The extended datasets probe transfer to medical imagery, aerial imagery, surface defects, and object parts. We use Fundus as the short name for FIVES~\cite{jin2022fives}, a fundus-image dataset with retinal vessel annotations. Our DeepGlobe~\cite{demir2018deepglobe} evaluation uses a custom binary road-segmentation task constructed from annotated images in the training pool. It should not be interpreted as a result on the official multiclass DeepGlobe benchmark. For PartImageNet, all instances sharing a target part label in an image are merged into a single binary region.

\subsection{Reference Selection and Episode Sampling}
\label{app:episode_sampling}
Each one-shot episode consists of an annotated support image and a query image. Methods in the multi-prompt comparison receive the same image pairs and annotations. The pairs are also held fixed in component interventions so that differences reflect the tested modification. Query labels are used only for evaluation, except in the explicitly identified oracle and probe diagnostics in Sec.~G.

Five-shot episodes provide five references for the same concept. On seven established datasets, we follow the corresponding benchmark reference-sampling protocol. For extended datasets, we select five references from the same class, part, or instance without reusing the query image. This setting tests whether evidence can be combined across different appearances of the same target concept.

\subsection{Prompt Generation and Placement}
\label{app:prompt_generation}
Boxes tightly enclose the foreground in the support image. The main point setting uses five spatially distributed positive clicks within the foreground. The one-point and three-point settings use nested subsets of these five points. Masks supply complete annotations, whereas scribbles provide positive strokes within the target. Unmarked pixels are not treated as observed background for point or scribble prompts.

Following the scribble-generation protocol of SANSA~\cite{cuttano2026sansa},
we generate positive strokes on a $640\times640$ canvas. We use curves with 10--30 control vertices and a brush width of 3--10 pixels, then restrict the strokes to the foreground. Every method receives the same scribble. When projected to the FlexICS patch grid, several stroke pixels falling in one patch constitute a single positive observation.

For point generation, we first sample up to 20 distinct foreground pixels as candidates. After selecting the first point, each subsequent click maximizes its minimum distance from the clicks already chosen. When fewer distinct pixels are available, we use all of them. This rule distributes evidence across the target without requiring every connected component to receive a click.

\subsection{Baseline Comparison Protocol}
\label{app:baseline_details}
The multi-prompt baselines are introduced in Sec.~4.1 of the main paper. FoRIS~\cite{hu2026foris} and INSID3~\cite{cuttano2026insid3} receive mask prompts through their native interfaces. For boxes, points, and scribbles, SAM2 Hiera-L~\cite{ravi2024sam2} converts the prompt into a support mask. In the scribble setting, all positive stroke pixels are passed as positive point prompts without subsampling. FlexICS uses the same DINOv3-B~\cite{oni2026dinov} backbone as FoRIS and INSID3, without an auxiliary segmenter. In the extended mask benchmark, our GF-SAM~\cite{zhang2024bridge} reproduction uses DINOv3-L and SAM ViT-H~\cite{kirillov2023segment}.

Gray entries mark overlap between a method's training data and the evaluated benchmark. These entries are excluded from per-dataset rankings but retained in cross-dataset means, as in the main paper. The overall means therefore summarize the same set of datasets, while conclusions about disjoint generalization should additionally consider the non-overlapping entries.

\section{Implementation and Statistical Details}
\label{app:implementation_details}

\subsection{Backbone and Feature Extraction}
\label{app:implementation_backbones}
FlexICS uses a frozen DINOv3~\cite{oni2026dinov} backbone and resizes both images to $1024\times1024$, giving a $64\times64$ patch grid. As in Sec.~3 of the main paper, $Z$ denotes residual features before the final LayerNorm, and $X$ denotes features after the final LayerNorm and $\ell_2$ normalization. We use $X$ for class statistics and $Z$ for local foreground--background contrasts. Both representations are extracted in a single backbone forward pass per image.

Support self-attention is taken from the last transformer block and averaged over attention heads. Softmax is applied over all tokens before extracting the patch-to-patch submatrix. The resulting submatrix is not renormalized. Thus, attention evidence and discriminative features originate from the same encoded support image.

All linear systems are solved directly without gradient updates.

\subsection{Prompt Alignment and Support-Label Completion}
\label{app:support_implementation}
Point and scribble coordinates are mapped to the support patch grid. Observed positive patches retain their foreground labels. For boxes, patches entirely outside the box are labeled background, while foreground weights for box-intersecting patches count only the area inside the box. When fewer than $k$ observed patches are available, we use
$k_{\mathrm{eff}}=\min(k,|\mathcal O|)$.
Thus, one-point prompts use the maximum attention score. Original prompt constraints are reimposed after support-label completion.

The two affinity groups are obtained by minimizing area-weighted within-group variance. Patches above the high-affinity group mean and below the low-affinity group mean form the two representative tails described in Sec.~3.1 of the main paper. Intermediate patches are excluded from initial fitting to limit the influence of ambiguous evidence.

The support discriminator uses the diagonal regularizer

\begin{equation}
(R_s)_{jj}=\frac{\eta_s}{2048}
\left(1+\frac{(C_s)_{jj}}{\max(\operatorname{tr}(C_s)/d,10^{-12})}\right).
\label{eq:supp_support_regularizer}
\end{equation}

The coefficient $\eta_s=16$ controls regularization. The parameter $\beta$ sets the decision threshold between the class prototypes, and the attention rank controls aggregation across observed locations. The shared configuration is summarized in Table~\ref{tab:supp_configs}.

Mask annotations are aligned to the patch grid before computing statistics. Mask prompts bypass label completion because support labels are already complete. If the support contains only one class, the method returns the corresponding constant prediction field rather than attempting to fit an undefined discriminative direction.

\subsection{Query Candidates and Joint Discriminator}
\label{app:joint_implementation}
We consider horizontal and vertical patch pairs at offsets of one and four. The query budget is $K=\lceil0.0025N\rceil$, corresponding to 11 edges for $N=4096$. Endpoints shared by multiple selected edges retain their multiplicity in the candidate bank. The query foreground prototype uses the coordinate-wise median, and the background prototype uses the mean, as in Sec.~3.2 of the main paper.

\paragraph{Statistical interpretation.}
The coefficient $1/8$ in $H$ can be motivated by the covariance of a two-context mixture. For class $c$, a mixture of equally weighted support and query distributions has covariance

\begin{equation}
\Sigma_{\mathrm{mix},c}
=\tfrac12\Sigma_{s,c}+\tfrac12\Sigma_{q,c}
+\tfrac14(\mu_{s,c}-\mu_{q,c})(\mu_{s,c}-\mu_{q,c})^\top.
\label{eq:supp_mixture_covariance}
\end{equation}

Averaging the foreground and background class terms introduces a factor of $1/8$ before each cross-image outer product. FlexICS estimates within-class dispersion from the support because query-candidate labels are uncertain. Since the query foreground prototype uses a median and candidates cover only part of the query, this identity motivates the estimator rather than making $H$ an exact empirical pooled covariance.

The direction $w=H^{-1}\delta$ also minimizes the objective

\begin{equation}
\begin{aligned}
\tfrac12w^\top(W_s+R)w-\delta^\top w
&+\tfrac1{16}\bigl[w^\top(p_s-p_q)\bigr]^2\\
&+\tfrac1{16}\bigl[w^\top(n_s-n_q)\bigr]^2.
\end{aligned}
\label{eq:supp_joint_objective}
\end{equation}

The linear term favors foreground--background separation. Support covariance downweights directions with high within-class variability. The two squared terms penalize disagreement between corresponding prototypes after projection. This view explains how FlexICS combines evidence from both images while limiting the effect of context-dependent prototype shifts.

Let $\bar v=\operatorname{tr}(W_s)/d$ and use a small $\epsilon$ for numerical stability. The transfer regularizer is

\begin{equation}
R_{jj}=\begin{cases}
\dfrac1{2048}\left(1+\dfrac{\max((W_s)_{jj},\epsilon\bar v)}{\bar v}\right),&\bar v>0,\\[4pt]
\dfrac1{1024},&\bar v\leq0.
\end{cases}
\label{eq:supp_transfer_regularizer}
\end{equation}

Boundary differences with zero norm are excluded from contrast estimation. If too few valid query edges are available, we form fallback evidence from the query patches with the highest and lowest cosine scores relative to the support prototypes. This branch keeps inference well-defined even when suitable local boundary contrasts cannot be identified.

\subsection{Bias Calibration and Presence Check}
\label{app:bias_implementation}
Section~3.2 of the main paper combines a support-optimal threshold with a prototype midpoint to form the anchor $c$. Here we clarify the margin surrogate and the exact solution of the bias objective without iterative optimization.

For a shifted score $z$, the query term satisfies

\begin{equation}
(|z|-g)^2=\min\{(z-g)^2,(z+g)^2\}.
\label{eq:supp_margin_interpretation}
\end{equation}

This term encourages scores to lie away from the decision boundary on either side of the contrast margin $g$. It does not assume that query scores follow a two-point distribution. The anchor term ties the threshold to support--query evidence.

Sort the query projections as $q_{(1)}\leq\cdots\leq q_{(N)}$. Within an interval where $j$ shifted scores are nonpositive, the stationary candidate for unit prior weight is

\begin{equation}
b_j=\frac{g(1-2j/N)-\bar q-c}{2}.
\label{eq:supp_bias_stationary}
\end{equation}

We evaluate candidates falling inside their valid intervals and select the one with the smallest objective value. This gives the exact solution of the one-dimensional problem without iterative pseudo-labeling or mask refinement.

The presence check uses the mean cosine similarity between predicted foreground features and the support foreground prototype with a fixed cutoff of 0.25. Accepted predictions are bilinearly upsampled to the original query resolution and thresholded at zero.

The bias objective uses unit prior weight. The anchor
weight follows the confidence-dependent formulation
\begin{equation}
\alpha=\frac12+a\left(\rho-\frac12\right),
\qquad
\rho=\frac{r}{r+(1-r)V},
\label{eq:supp_anchor_weight}
\end{equation}
where
$r=\exp(-d_c^2/8)$ and
$d_c^2=\|\overline X_s-\overline X_q\|_2^2/
(\operatorname{tr}(H)/d)$.
The statistic $V$ is the mean within-group variance
of query projections split at the prototype midpoint
and normalized by the contrast margin $g$.

We use confidence amplitude $a=0.5$ for box prompts
and $a=0$ for mask, point, and scribble prompts.
Consequently, non-box prompts use $\alpha=0.5$,
whereas box prompts have an episode-dependent anchor
weight. These prompt configurations are fixed across
datasets and encoders.

\subsection{Inference Hyperparameters}
\label{app:configuration_selection}
We select hyperparameters once on a development set separated
from the COCO support-image pool. Development images never
appear as support or query images in the reported \mbox{COCO-$20^{i}$}
benchmark episodes. The nominal attention rank is fixed
at $k=2$. Its effective value depends on the evidence
available from each prompt, with
$k_{\mathrm{eff}}=\min(k,|\mathcal O|)$.
Thus, a single observed patch uses the highest attention
score. The remaining inference parameters are fixed across
datasets and encoders, with the prompt-dependent bias
configuration detailed in Sec.~B.4.

\begin{table}[!htbp]
\centering\small

\renewcommand{\arraystretch}{1.08}
\setlength{\tabcolsep}{4pt}
\caption{\textbf{Main inference hyperparameters.} The listed parameters are shared across evaluations. The prompt-dependent bias configuration is described in Sec.~\ref{app:bias_implementation}.}
\label{tab:supp_configs}
\begin{tabular*}{\columnwidth}{@{\extracolsep{\fill}}lr@{}}
\toprule
\textbf{Parameter} & \textbf{Value} \\
\midrule
Nominal attention rank $k$ & 2 \\
Support threshold $\beta$ & 0.65 \\
Query edge budget $K$ & $\lceil 0.0025N\rceil$ \\
Cross-image penalty $\gamma$ & $1/8$ \\
\bottomrule
\end{tabular*}
\end{table}

Numerical safeguards and auxiliary coefficients are specified alongside the corresponding computations in Sec.~B. They are not independently optimized for each prompt. The sweeps in Secs.~C and G assess sensitivity around the fixed configuration rather than selecting a different setting for each benchmark.

\section{Component Analysis and Sensitivity}
\label{app:ablation_additional}

\subsection{Component Intervention Definitions}
\label{app:ablation_definitions}
Section~4.5 of the main paper removes individual components while keeping the backbone, images, and prompts fixed. Table~\ref{tab:supp_ablation_definitions} specifies each intervention and which downstream quantities are recomputed. In particular, removing query candidates also changes class contrast, cross-image penalties, and calibration. This intervention is therefore distinct from the standalone support-only LDA control in Sec.~G.1.

\begin{table*}[!t]
\centering\small

\renewcommand{\arraystretch}{1.08}
\caption{\textbf{Component intervention definitions.} Each row specifies the replacement and the dependent quantities that are recomputed. The backbone and prompts are unchanged.}
\label{tab:supp_ablation_definitions}
\begingroup\setlength{\tabcolsep}{2pt}
\begin{tabular*}{\linewidth}{@{\extracolsep{\fill}}>{\raggedright\arraybackslash}p{0.19\textwidth}>{\raggedright\arraybackslash}p{0.45\textwidth}>{\raggedright\arraybackslash}p{0.30\textwidth}@{}}
\toprule
\textbf{Variant} & \textbf{Replacement} & \textbf{Recomputed quantities} \\
\midrule
Without support discriminator & Threshold the attention affinity at the area-weighted two-group split and reverse the interpretation for observed background. Preserve observed labels and box constraints while omitting the representative-tail discriminator fit. & Completed support labels, support prototypes, covariance, boundary pairs, and all query predictions. \\
\midrule
Without query candidates & Replace query FG and BG prototypes by their respective support prototypes. Leave the query candidate bank empty so that prototype-disagreement penalties vanish. & Joint class contrast, cross-image penalties, midpoint, margin, and final bias. \\
\midrule
Without joint covariance & Replace the entire regularized geometry matrix with the identity, removing support scatter, cross-image penalties, and diagonal regularization. Retain class contrast and candidates. & Direction norm, margin, and recalibrated bias. \\
\midrule
Without calibration & Use the negative projected joint prototype midpoint as the intercept. Retain discriminative direction and candidates but skip the one-dimensional bias fit. & Direction and candidates are fixed. Predictions retain the same presence gate. \\
\bottomrule
\end{tabular*}\endgroup
\end{table*}

\subsection{Component Ablations Across Prompts}
\label{app:ablation_details}
Table~\ref{tab:component_ablation_additional} extends the component analysis to mask, point, and scribble prompts on \mbox{COCO-$20^{i}$}~\cite{lin2014coco,nguyen2019fwb}, \mbox{PASCAL-Part}~\cite{chen2014pascalpart}, and DAVIS~\cite{perazzi2016davis}. These datasets respectively represent semantic, part, and personalized segmentation. We analyze 4,000, 8,459, and 3,862 episodes, respectively. DAVIS reference and query frames are taken from the same video, so its frames should not be interpreted as independent observations. The support discriminator is inapplicable to mask prompts because support labels are complete.

\begin{table}[!htbp]
\centering\small

\renewcommand{\arraystretch}{1.08}
\setlength{\tabcolsep}{2pt}
\caption{\textbf{Component ablations across prompts.} Query mIoU (\%,~$\uparrow$) on three datasets using DINOv3-B~\cite{oni2026dinov}. Point prompts contain five positive clicks.}
\label{tab:component_ablation_additional}
\begin{tabular*}{\columnwidth}{@{\extracolsep{\fill}}llrrr@{}}
\toprule
\textbf{Prompt} & \textbf{Variant} & \textbf{\mbox{COCO-$20^{i}$}} & \textbf{\mbox{PASCAL-Part}} & \textbf{DAVIS} \\
\midrule
Box & FlexICS & \tblbest{44.43} & \tblbest{45.06} & \tblbest{55.01} \\
  & w/o support fit & 37.78 & 41.76 & 42.45 \\
  & w/o query & 28.71 & 29.12 & 51.01 \\
  & w/o joint cov. & 41.59 & 41.07 & 48.02 \\
  & w/o calibration & \tblsecond{43.39} & \tblsecond{44.58} & \tblsecond{53.04} \\
\midrule
Points & FlexICS & \tblbest{53.73} & \tblbest{43.06} & \tblsecond{50.47} \\
  & w/o support fit & 52.79 & 39.82 & \tblbest{51.12} \\
  & w/o query & 30.03 & 23.09 & 48.17 \\
  & w/o joint cov. & \tblsecond{53.21} & 40.91 & 46.38 \\
  & w/o calibration & 52.79 & \tblsecond{42.24} & 49.07 \\
\midrule
Mask & FlexICS & \tblbest{58.17} & \tblbest{56.62} & \tblbest{63.46} \\
  & w/o query & 31.55 & 36.55 & 58.55 \\
  & w/o joint cov. & 56.36 & 50.54 & 50.45 \\
  & w/o calibration & \tblsecond{58.08} & \tblsecond{55.00} & \tblsecond{60.93} \\
\midrule
Scribble & FlexICS & \tblbest{50.65} & \tblbest{45.67} & \tblbest{45.67} \\
  & w/o support fit & 49.12 & 41.66 & 44.13 \\
  & w/o query & 30.21 & 28.85 & 43.35 \\
  & w/o joint cov. & \tblsecond{49.42} & 42.26 & 42.78 \\
  & w/o calibration & 48.15 & \tblsecond{45.07} & \tblsecond{44.34} \\
\bottomrule
\end{tabular*}
\end{table}

As shown in Table~\ref{tab:component_ablation_additional}, removing query candidates on \mbox{COCO-$20^{i}$} and \mbox{PASCAL-Part} causes the largest loss for both box and mask prompts despite unchanged backbones and annotations. This indicates that the benefit is not attributable solely to a support discriminator. Query-conditioned evidence contributes substantially to transferring the prompted concept. On DAVIS, the effect is smaller for some prompts, consistent with context-dependent variation in the usefulness of transferred evidence.

\subsection{Discriminative Support-Label Completion}
\label{app:support_completion_ablation}
Table~\ref{tab:supp_support_completion} isolates representative selection from support-label completion by fixing the affinities, representative sets, and prompt constraints and varying only the completion rule. Support mIoU evaluates the resulting labels, whereas query mIoU measures their downstream effect on concept transfer.

The attention-only control thresholds affinities after the weighted two-group split. The prototype control uses the difference between the representative means without accounting for within-class covariance. The regularized discriminator uses both the class-mean difference and within-class variation. All three preserve observed labels and box constraints. The attention-only branch corresponds to removing the support discriminator in Table~\ref{tab:component_ablation_additional}, so query scores are consistent across the two tables. Reporting support accuracy separately reveals whether better label completion translates into better query segmentation. A more accurate support mask need not yield a higher query IoU because transferred statistics also depend on the query representation and context.

\begin{table*}[!t]
\centering\small

\renewcommand{\arraystretch}{1.08}
\setlength{\tabcolsep}{2pt}
\caption{\textbf{Role of support-label completion.} Support and query mIoU (\%,~$\uparrow$) with fixed initial affinities and representative sets. Only the completion rule changes. Support is evaluated at the original resolution. Best and second-best results are marked within each prompt group.}
\label{tab:supp_support_completion}
\begin{tabular*}{\textwidth}{@{\extracolsep{\fill}}llrrrrrr@{}}
\toprule
 & & \multicolumn{3}{c}{\textbf{Support mIoU}} & \multicolumn{3}{c}{\textbf{Query mIoU}} \\
\cmidrule(lr){3-5}\cmidrule(lr){6-8}
\textbf{Prompt} & \textbf{Completion} & \textbf{\mbox{COCO-$20^{i}$}} & \textbf{\mbox{PASCAL-Part}} & \textbf{DAVIS} & \textbf{\mbox{COCO-$20^{i}$}} & \textbf{\mbox{PASCAL-Part}} & \textbf{DAVIS} \\
\midrule
Five points & Attention & 49.18 & 42.52 & \tblbest{58.05} & \tblsecond{52.79} & 39.82 & \tblbest{51.12} \\
  & Prototype & \tblsecond{61.07} & \tblsecond{51.47} & 48.60 & 51.90 & \tblsecond{41.59} & 47.27 \\
  & Regularized & \tblbest{63.63} & \tblbest{53.68} & \tblsecond{54.32} & \tblbest{53.73} & \tblbest{43.06} & \tblsecond{50.47} \\
\midrule
Scribble & Attention & 53.75 & 48.02 & \tblbest{52.75} & \tblsecond{49.12} & 41.66 & \tblsecond{44.13} \\
  & Prototype & \tblsecond{61.64} & \tblsecond{56.69} & 45.07 & 48.68 & \tblsecond{43.71} & 43.85 \\
  & Regularized & \tblbest{63.47} & \tblbest{59.54} & \tblsecond{49.21} & \tblbest{50.65} & \tblbest{45.67} & \tblbest{45.67} \\
\midrule
Box & Attention & 49.44 & 59.04 & 45.15 & 37.78 & 41.76 & 42.45 \\
  & Prototype & \tblsecond{57.95} & \tblsecond{62.31} & \tblbest{60.82} & \tblsecond{42.55} & \tblsecond{44.13} & \tblsecond{53.33} \\
  & Regularized & \tblbest{58.99} & \tblbest{64.40} & \tblsecond{59.89} & \tblbest{44.43} & \tblbest{45.06} & \tblbest{55.01} \\
\bottomrule
\end{tabular*}
\end{table*}

\subsection{Attention Evidence and Prompt Sensitivity}
\label{app:prompt_sensitivity}
We study attention evidence before discriminative fitting to assess the effects of attention rank and prompt placement. Foreground and background purity measure the fraction of correctly labeled patches in each representative set. Coverage measures the proportion of the support area included among the representatives. Both are informative because a highly pure set may still cover only a small portion of the target.

For points, scribbles, and boxes, we compare the default rank of two with rank one. The placement control samples up to five random foreground clicks. We also expand or shrink boxes by 20\% about their centers to test annotation quality. Shrinking a box may exclude part of the target foreground.

Support IoU in Table~\ref{tab:supp_prompt_evidence} is measured on the patch grid, whereas the completion analysis in Sec.~C.3 uses the original image resolution. Changing attention rank has a smaller effect on query IoU than changing click placement or box accuracy. Random points can miss target parts, while truncated boxes may exclude foreground pixels. The comparison distinguishes sensitivity to annotation quality from sensitivity to the attention-rank hyperparameter.

\begin{table*}[!t]
\centering\small

\renewcommand{\arraystretch}{1.08}
\setlength{\tabcolsep}{2pt}
\caption{\textbf{Prompt sensitivity.} Query mIoU (\%) and the mean number of observed patches. Boxes provide background evidence outside the box, whereas points and scribbles provide foreground evidence.}
\label{tab:supp_prompt_sensitivity}
\begin{tabular*}{\textwidth}{@{\extracolsep{\fill}}llrrrrrr@{}}
\toprule
 & & \multicolumn{3}{c}{\textbf{mIoU query ($\uparrow$)}} & \multicolumn{3}{c}{\textbf{Observed patches}} \\
\cmidrule(lr){3-5}\cmidrule(lr){6-8}
\textbf{Prompt} & \textbf{Control} & \textbf{\mbox{COCO-$20^{i}$}} & \textbf{\mbox{PASCAL-Part}} & \textbf{DAVIS} & \textbf{\mbox{COCO-$20^{i}$}} & \textbf{\mbox{PASCAL-Part}} & \textbf{DAVIS} \\
\midrule
Points & rank 2 & \tblbest{53.73} & \tblbest{43.06} & \tblbest{50.47} & 5.00 & 5.00 & 4.93 \\
  & rank 1 & \tblsecond{52.81} & 41.49 & 49.14 & 5.00 & 5.00 & 4.93 \\
  & random placement & 52.25 & \tblsecond{41.82} & \tblsecond{50.27} & 4.96 & 4.96 & 4.81 \\
\midrule
Scribble & rank 2 & \tblbest{50.65} & \tblbest{45.67} & \tblbest{45.67} & 103.98 & 133.85 & 77.85 \\
  & rank 1 & \tblsecond{48.77} & \tblsecond{44.79} & \tblsecond{45.09} & 103.98 & 133.85 & 77.85 \\
\midrule
Box & rank 1 & \tblsecond{44.42} & \tblsecond{44.96} & \tblbest{55.13} & 3016.15 & 2452.37 & 3594.07 \\
  & rank 2 & \tblbest{44.43} & \tblbest{45.06} & \tblsecond{55.01} & 3016.15 & 2452.37 & 3594.07 \\
  & expand 20\% & 39.22 & 44.53 & 50.21 & 2741.34 & 2193.21 & 3399.91 \\
  & shrink 20\% & 31.25 & 32.81 & 46.69 & 3386.83 & 2874.72 & 3763.11 \\
\bottomrule
\end{tabular*}
\end{table*}

\begin{table*}[!t]
\centering\small

\renewcommand{\arraystretch}{1.08}
\setlength{\tabcolsep}{2pt}
\caption{\textbf{Representative coverage.} Mean percentage of the support area covered by the foreground and background representative sets, reported separately.}
\label{tab:supp_prompt_coverage}
\begin{tabular*}{\textwidth}{@{\extracolsep{\fill}}lrrrrrr@{}}
\toprule
 & \multicolumn{2}{c}{\textbf{\mbox{COCO-$20^{i}$}}} & \multicolumn{2}{c}{\textbf{\mbox{PASCAL-Part}}} & \multicolumn{2}{c}{\textbf{DAVIS}} \\
\cmidrule(lr){2-3}\cmidrule(lr){4-5}\cmidrule(lr){6-7}
\textbf{Prompt} & \textbf{FG} & \textbf{BG} & \textbf{FG} & \textbf{BG} & \textbf{FG} & \textbf{BG} \\
\midrule
Points & 2.79 & 67.36 & 4.64 & 58.41 & 2.14 & 68.68 \\
Scribble & 5.52 & 65.69 & 8.37 & 55.61 & 3.40 & 69.93 \\
Box & 12.54 & 75.32 & 16.31 & 67.16 & 5.40 & 87.65 \\
\bottomrule
\end{tabular*}
\end{table*}

\begin{table}[!htbp]
\centering\small

\renewcommand{\arraystretch}{1.08}
\setlength{\tabcolsep}{2pt}
\caption{\textbf{Support-evidence quality.} FG and BG purity are the percentages of correctly labeled patches in each representative set. Support IoU (\%) is computed on the patch grid, whereas query IoU (\%) is evaluated at the original image resolution.}
\label{tab:supp_prompt_evidence}
\begin{tabular*}{\columnwidth}{@{\extracolsep{\fill}}llrrrr@{}}
\toprule
\textbf{Dataset} & \textbf{Prompt} & \textbf{FG} & \textbf{BG} & \shortstack{\textbf{IoU}\\\textbf{support}} & \shortstack{\textbf{IoU}\\\textbf{query}} \\
\midrule
\textbf{\mbox{COCO-$20^{i}$}} & Points & \tblbest{90.49} & 97.97 & \tblbest{64.48} & \tblbest{53.73} \\
  & Scribble & \tblsecond{83.87} & \tblsecond{98.54} & \tblsecond{63.68} & \tblsecond{50.65} \\
  & Box & 66.58 & \tblbest{99.84} & 59.63 & 44.43 \\
\midrule
\textbf{\mbox{PASCAL-Part}} & Points & \tblbest{85.98} & 94.91 & 49.35 & 43.06 \\
  & Scribble & \tblsecond{81.30} & \tblsecond{96.39} & \tblsecond{53.09} & \tblbest{45.67} \\
  & Box & 74.89 & \tblbest{99.65} & \tblbest{56.27} & \tblsecond{45.06} \\
\midrule
\textbf{DAVIS} & Points & \tblbest{89.34} & \tblbest{100.00} & \tblsecond{55.95} & \tblsecond{50.47} \\
  & Scribble & \tblsecond{77.93} & \tblsecond{99.99} & 49.52 & 45.67 \\
  & Box & 74.16 & 99.95 & \tblbest{63.38} & \tblbest{55.01} \\
\bottomrule
\end{tabular*}
\end{table}

Table~\ref{tab:supp_prompt_evidence} indicates that the candidate representatives are not uniformly reliable across prompts. For example, the foreground purity of \mbox{COCO-$20^{i}$} box representatives is 66.58\%, compared with 90.49\% for points, whereas background purity remains high in both settings. Table~\ref{tab:supp_prompt_coverage} shows that representative sets cover different fractions of the support area. These observations explain why attention is used to select initial evidence rather than to label every patch directly. Table~\ref{tab:supp_prompt_sensitivity} additionally shows that moderately changing the attention rank has smaller effects than substantially truncating the box prompt.

\subsection{Support-Conditioned Boundary Evidence}
\label{app:boundary_evidence}
Section~3.2 of the main paper selects query evidence by projecting local feature differences onto the support contrast direction. The score depends both on directional agreement and on the magnitude of query differences. We therefore test whether the gains arise from concept-conditioned contrast rather than merely from strong image edges.

We compare our selector with unconditional edge-strength ranking, a contrast direction from a support example of another class, and a unary prototype selector. The edge-strength control ranks edges by feature-difference norm but still uses the original support direction to orient their endpoints. The mismatched-support control replaces that direction while retaining the query. The unary control selects patches with the highest and lowest differences in cosine similarity to the support prototypes. All controls retain the discriminator, calibration, and output resizing.

Table~\ref{tab:supp_boundary_evidence} evaluates whether
query evidence benefits from support-conditioned boundary
contrasts beyond simpler edge-based and prototype-based
selection. Compared with unary prototype evidence, the
proposed selector improves mIoU by 5.59 points on \mbox{COCO-$20^{i}$}
and 2.24 points on \mbox{PASCAL-Part}. These gains show that
local foreground--background contrasts provide useful
discriminative evidence beyond independent prototype
similarities.

The benefit is more pronounced against raw edge-strength
selection, with improvements of 15.50 and 13.14 points
on \mbox{COCO-$20^{i}$} and \mbox{PASCAL-Part}, respectively. Replacing the
correct support direction with a mismatched one further
reduces performance to 32.68 and 34.66 mIoU. Together,
these controls demonstrate the importance of selecting
query evidence using contrasts associated with the
prompted concept rather than generic image boundaries.
The raw edge-strength control retains support-based
endpoint orientation and therefore isolates the
edge-ranking mechanism.

\begin{figure*}[p]\centering
\includegraphics[width=\textwidth,height=0.78\textheight,keepaspectratio]{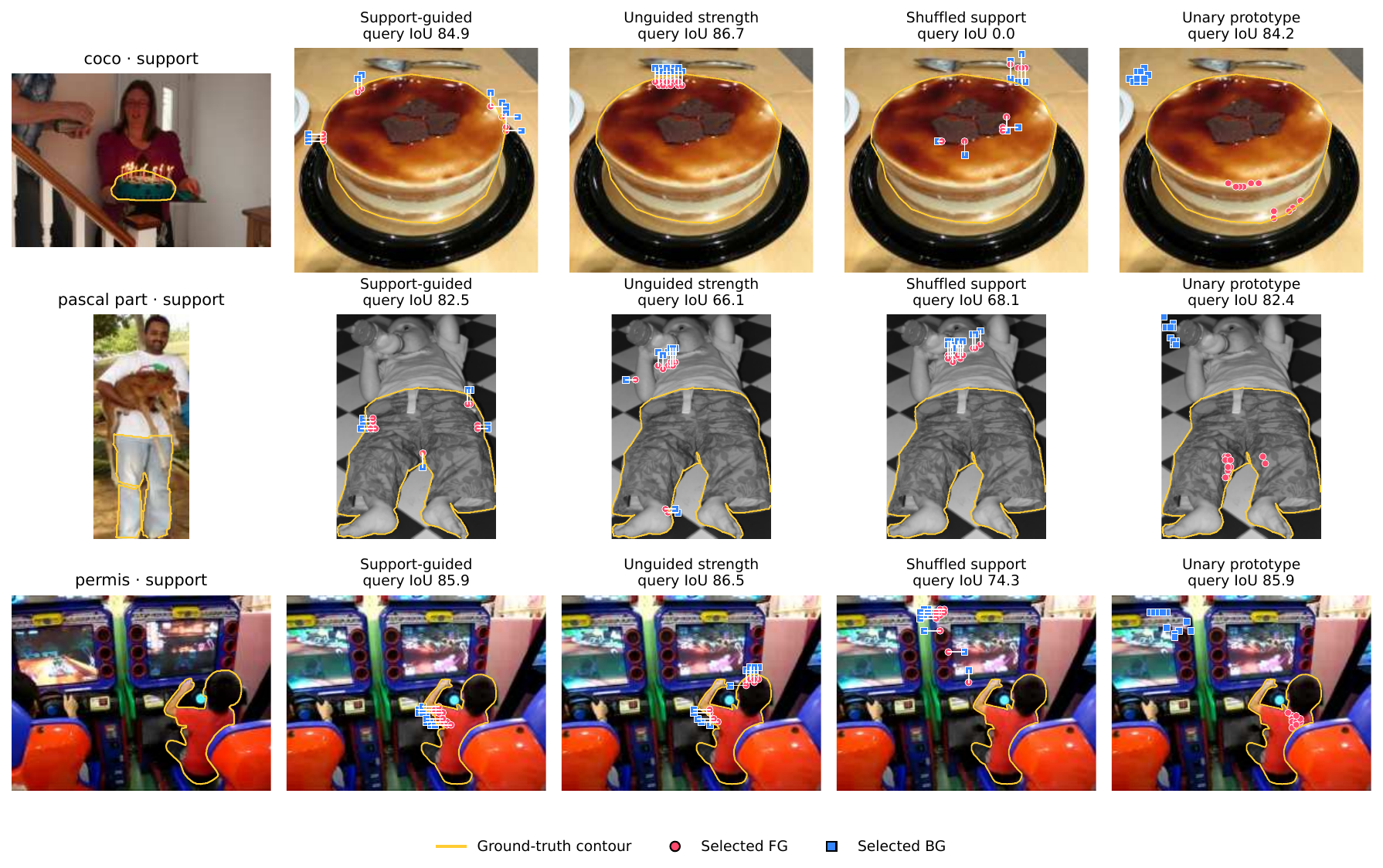}
\caption{\textbf{Successful boundary-evidence selection.} Examples on \mbox{COCO-$20^{i}$}~\cite{lin2014coco}, \mbox{PASCAL-Part}~\cite{chen2014pascalpart}, and PerMIS~\cite{samuel2024waldo}. Yellow contours show ground truth, red circles and blue squares indicate selected foreground and background endpoints, and white segments connect edge pairs. Unary candidates do not form spatial pairs.}\label{fig:boundary_success}
\end{figure*}

\begin{figure*}[p]\centering
\includegraphics[width=\textwidth,height=0.78\textheight,keepaspectratio]{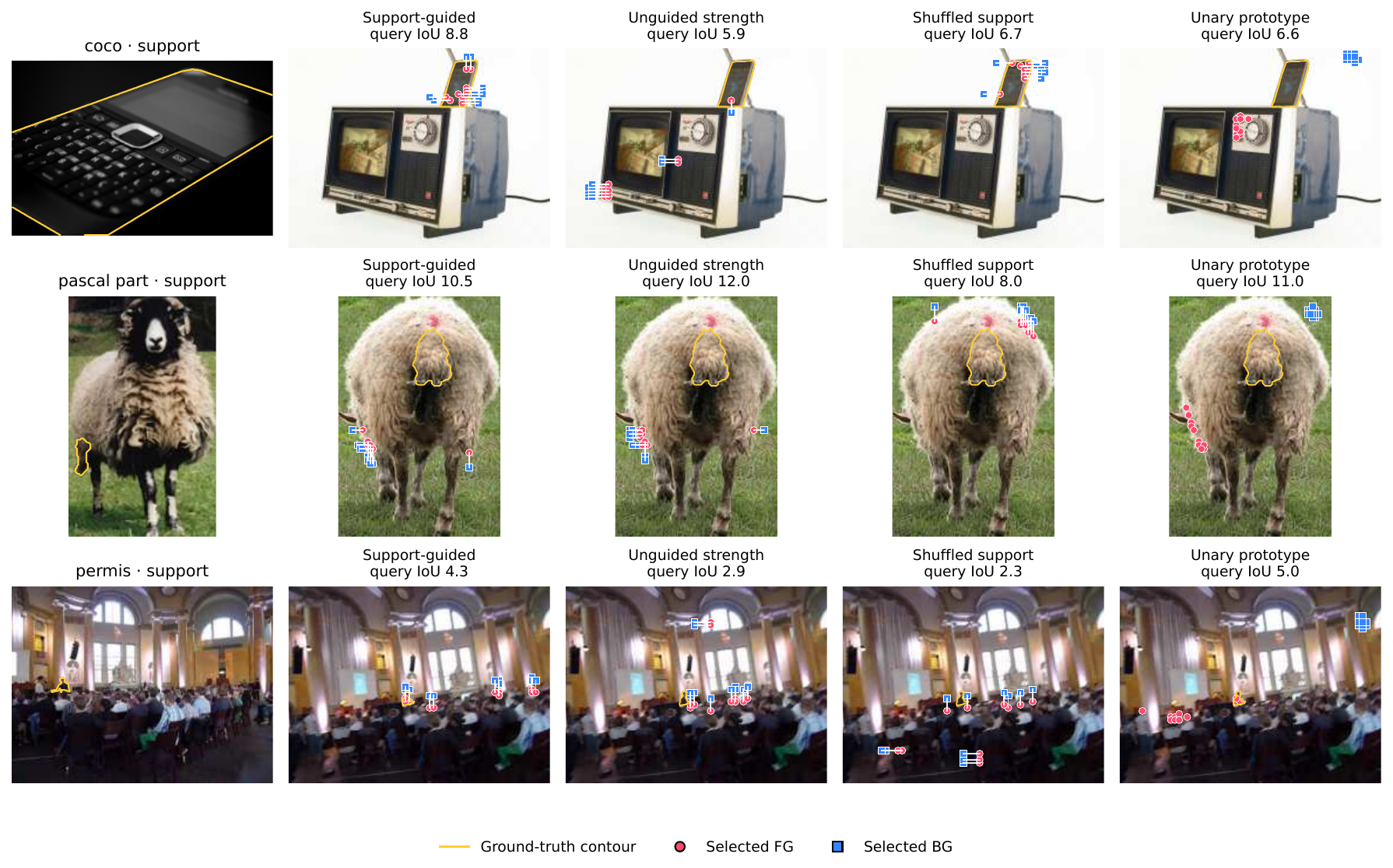}
\caption{\textbf{Failure cases for boundary-evidence selection.} Examples on \mbox{COCO-$20^{i}$}~\cite{lin2014coco}, \mbox{PASCAL-Part}~\cite{chen2014pascalpart}, and PerMIS~\cite{samuel2024waldo}. Symbols follow Fig.~\ref{fig:boundary_success}.}\label{fig:boundary_failure}
\end{figure*}

On DAVIS, unary selection achieves 64.09 mIoU compared
with 63.46 for boundary contrast, a difference of only
0.63 points. This indicates that the relative advantage
of local contrast depends on the target while preserving
competitive performance across all three task types.
Figures~\ref{fig:boundary_success}
and~\ref{fig:boundary_failure} illustrate representative
successes and failures.

Table~\ref{tab:supp_boundary_sensitivity} varies the candidate budget $K$ and spatial offsets while holding all other inference components fixed.

\begin{table}[!htbp]
\centering\small

\renewcommand{\arraystretch}{1.08}
\setlength{\tabcolsep}{1.5pt}
\caption{\textbf{Query-candidate budget and contrast offsets.} Query mIoU (\%,~$\uparrow$) with mask prompts when varying the candidate count or spatial offsets. All other components are fixed.}
\label{tab:supp_boundary_sensitivity}
\begin{tabular*}{\columnwidth}{@{\extracolsep{\fill}}lrrr@{}}
\toprule
\textbf{Setting} & \textbf{\mbox{COCO-$20^{i}$}} & \textbf{\mbox{PASCAL-Part}} & \textbf{DAVIS} \\
\midrule
Default $K=11$, offsets $1,4$ & \tblsecond{58.17} & \tblbest{56.62} & 63.46 \\
$K=6$ & 57.63 & 56.13 & \tblsecond{63.62} \\
$K=21$ & \tblbest{58.57} & 56.55 & 63.25 \\
\midrule
Offset only $1$ & 57.84 & 53.23 & \tblbest{64.06} \\
Offset only $4$ & 57.99 & \tblsecond{56.60} & 63.43 \\
\bottomrule
\end{tabular*}
\end{table}

In Table~\ref{tab:supp_boundary_sensitivity}, the within-dataset mIoU range across $K\in\{6,11,21\}$ remains below one point. This suggests that FlexICS does not require dataset-specific fine-tuning of the exact candidate count. In contrast, retaining only offset one noticeably reduces accuracy on \mbox{PASCAL-Part}. Combining two spatial ranges therefore helps retain informative contrasts at different target scales.

\begin{table*}[!t]
\centering\small

\renewcommand{\arraystretch}{1.08}
\setlength{\tabcolsep}{2pt}
\caption{\textbf{Query-evidence selection controls.} Endpoint precision and query mIoU (\%,~$\uparrow$). FG and BG denote foreground and background endpoints. Repeated endpoints retain their multiplicity when computing precision.}
\label{tab:supp_boundary_evidence}
\begin{tabular*}{\textwidth}{@{\extracolsep{\fill}}lrrrrrrrrr@{}}
\toprule
 & \multicolumn{3}{c}{\textbf{\mbox{COCO-$20^{i}$}}} & \multicolumn{3}{c}{\textbf{\mbox{PASCAL-Part}}} & \multicolumn{3}{c}{\textbf{DAVIS}} \\
\cmidrule(lr){2-4}\cmidrule(lr){5-7}\cmidrule(lr){8-10}
\textbf{Selector} & \textbf{FG} & \textbf{BG} & \textbf{IoU} & \textbf{FG} & \textbf{BG} & \textbf{IoU} & \textbf{FG} & \textbf{BG} & \textbf{IoU} \\
\midrule
Support-conditioned contrast & \tblbest{81.62} & \tblsecond{97.19} & \tblbest{58.17} & \tblbest{72.80} & \tblsecond{94.44} & \tblbest{56.62} & \tblsecond{80.59} & \tblsecond{99.98} & \tblsecond{63.46} \\
Raw edge strength & 46.28 & 96.49 & 42.67 & 29.16 & 93.32 & 43.48 & 46.47 & 99.97 & 52.67 \\
Mismatched support direction & 28.70 & 92.62 & 32.68 & 17.26 & 88.90 & 34.66 & 35.14 & 96.99 & 51.45 \\
Unary prototype scores & \tblsecond{75.74} & \tblbest{98.90} & \tblsecond{52.58} & \tblsecond{72.63} & \tblbest{98.85} & \tblsecond{54.38} & \tblbest{80.86} & \tblbest{100.00} & \tblbest{64.09} \\
\bottomrule
\end{tabular*}
\end{table*}

\subsection{Joint Geometry and Bias Calibration}
\label{app:geometry_calibration}
To isolate cross-image prototype disagreement, we remove the two corresponding outer products from $H$ while keeping support covariance, regularization, and query candidates. The direction and bias are recomputed. This differs from the joint-covariance ablation in the main paper, which replaces the entire geometry matrix with the identity.

The bias control retains the direction and candidate bank but replaces the calibrated bias with the negative projected prototype midpoint. Table~\ref{tab:supp_calibration_diagnostics} reports query mIoU alongside the fractions of empty and full-foreground predictions. Table~\ref{tab:supp_cross_image_geometry} shows that removing only cross-image penalties reduces IoU despite unchanged query candidates. The matrix $H$ therefore does more than rescale the discriminative direction. It also constrains disagreements between corresponding support and query prototypes. Table~\ref{tab:supp_calibration_diagnostics} shows
that bias calibration improves mask mIoU by 0.09,
1.62, and 2.53 points on \mbox{COCO-$20^{i}$}, \mbox{PASCAL-Part}, and
DAVIS, respectively. Its contribution therefore
depends on the relationship between support and
query score distributions rather than providing
a uniform improvement across datasets. The low
frequency of empty or all-foreground predictions
also indicates that the calibrated decision rule
rarely produces degenerate masks in these
positive-target episodes.

\begin{table}[!htbp]
\centering\small

\renewcommand{\arraystretch}{1.08}
\setlength{\tabcolsep}{2pt}
\caption{\textbf{Effect of cross-image penalties.} Query mIoU (\%) with identical query candidates. The control removes only the two cross-image outer products from $H$.}
\label{tab:supp_cross_image_geometry}
\begin{tabular*}{\columnwidth}{@{\extracolsep{\fill}}lrrr@{}}
\toprule
\textbf{Geometry} & \textbf{\mbox{COCO-$20^{i}$}} & \textbf{\mbox{PASCAL-Part}} & \textbf{DAVIS} \\
\midrule
Full & \tblbest{58.17} & \tblbest{56.62} & \tblbest{63.46} \\
Without cross-image terms & \tblsecond{54.81} & \tblsecond{43.35} & \tblsecond{60.18} \\
\bottomrule
\end{tabular*}
\end{table}

\begin{table}[!htbp]
\centering\small

\renewcommand{\arraystretch}{1.08}
\setlength{\tabcolsep}{2pt}
\caption{\textbf{Bias calibration.} Query mIoU (\%) and the percentages of empty or all-foreground predictions under the same positive-target episodes. The midpoint control retains the same discriminative direction and only replaces the bias.}
\label{tab:supp_calibration_diagnostics}
\begin{tabular*}{\columnwidth}{@{\extracolsep{\fill}}llrrr@{}}
\toprule
\textbf{Dataset} & \textbf{Bias} & \textbf{mIoU} & \textbf{Empty (\%)} & \shortstack{\textbf{All FG}\\(\%)} \\
\midrule
\textbf{\mbox{COCO-$20^{i}$}} & Calibrated & \tblbest{58.17} & 0.03 & 0.00 \\
  & Midpoint & \tblsecond{58.08} & 0.00 & 0.00 \\
\midrule
\textbf{\mbox{PASCAL-Part}} & Calibrated & \tblbest{56.62} & 0.08 & 0.05 \\
  & Midpoint & \tblsecond{55.00} & 0.05 & 0.05 \\
\midrule
\textbf{DAVIS} & Calibrated & \tblbest{63.46} & 0.00 & 0.00 \\
  & Midpoint & \tblsecond{60.93} & 0.00 & 0.00 \\
\bottomrule
\end{tabular*}
\end{table}

\subsection{Dense Representations Matter}
\label{app:backbone_sensitivity}

A central motivation for FlexICS is that dense
self-supervised representations can provide the semantic
discrimination and spatial structure required for direct
in-context segmentation. We examine the importance of
these representations by comparing FlexICS, FoRIS~\cite{hu2026foris}, and
INSID3~\cite{cuttano2026insid3} with different visual backbones. All results use
one-shot mask prompting on \mbox{COCO-$20^{i}$}~\cite{lin2014coco,nguyen2019fwb}, \mbox{PASCAL-Part}~\cite{chen2014pascalpart},
and DAVIS~\cite{perazzi2016davis}, representing semantic, part, and personalized
segmentation, respectively.

\begin{table}[t]
\centering\small

\renewcommand{\arraystretch}{1.08}

\setlength{\tabcolsep}{4pt}
\caption{\textbf{Backbone analysis.} Mean one-shot mask mIoU (\%,~$\uparrow$) across \mbox{COCO-$20^{i}$}, \mbox{PASCAL-Part}, and DAVIS for three training-free inference methods. The best result within each encoder is shown in bold.}
\label{tab:supp_representation_controls}
\begin{tabular*}{\columnwidth}
{@{\extracolsep{\fill}}lrrr@{}}
\toprule
\textbf{Encoder} & \textbf{FoRIS} & \textbf{INSID3} & \textbf{FlexICS} \\
\midrule
DINOv3-B~\cite{oni2026dinov} & 54.56 & 48.00 & \textbf{59.42} \\
DINOv2-L~\cite{oquab2024dinov} & 48.28 & 31.04 & \textbf{49.10} \\
PE~\cite{bolya2025perception}        & 23.94 & 19.13 & \textbf{28.52} \\
\bottomrule
\end{tabular*}
\end{table}

Table~\ref{tab:supp_representation_controls} shows a
consistent advantage for DINOv3 across all three
inference methods. Replacing DINOv3-B with DINOv2-L
reduces mean mIoU from 59.42 to 49.10 for FlexICS,
from 54.56 to 48.28 for FoRIS, and from 48.00 to
31.04 for INSID3. Performance decreases further
with Perception Encoder~\cite{bolya2025perception} features.

This consistent pattern across different inference
mechanisms highlights the importance of the
underlying visual representation. DINOv3 provides
dense features with strong semantic discrimination
and spatial structure, enabling effective
foreground--background reasoning directly in the
frozen feature space. FlexICS further achieves the
highest accuracy with each evaluated backbone,
supporting the effectiveness of its discriminative
inference mechanism.

\section{Extended Segmentation Results}
\label{app:additional_quantitative}

The extended one-shot mask benchmark in Table~2 of
the main paper evaluates segmentation across 20 datasets
spanning natural images, medical imaging, remote sensing,
surface defects, and object parts. FlexICS achieves
56.19 mean mIoU, compared with 50.55 for FoRIS~\cite{hu2026foris} and
46.33 for INSID3~\cite{cuttano2026insid3}, and outperforms FoRIS on 19 of
the 20 datasets.

These results demonstrate that the proposed inference
mechanism is not restricted to a single semantic domain
or segmentation granularity. Its performance across
diverse visual distributions is particularly relevant
for in-context segmentation, where reference concepts
and query images may differ substantially from the
categories and appearances encountered in conventional
training benchmarks.

\subsection{Scribble-Prompt Segmentation}
\label{app:scribble_results}
Scribbles add a fourth sparse annotation type to the box, point, and mask settings in the main paper. Every method receives the same support image, query image, and positive strokes. For FoRIS~\cite{hu2026foris} and INSID3~\cite{cuttano2026insid3}, SAM2~\cite{ravi2024sam2} converts the strokes into a support mask before concept transfer.

\begin{table*}[t]
\centering\small

\renewcommand{\arraystretch}{1.08}
\caption{\textbf{One-shot scribble segmentation.} mIoU (\%,~$\uparrow$) and the nine-dataset mean. Gray scores are excluded from per-dataset rankings due to training overlap. Best eligible results are highlighted in bold, and second-best results are underlined. FoRIS and INSID3 use SAM2 with all positive stroke pixels. M denotes millions of parameters.}
\label{tab:scribble_oneshot9}
\begingroup

\setlength{\tabcolsep}{1.15pt}

\begin{tabular*}{\linewidth}{@{\extracolsep{\fill}}l l@{\hspace{2pt}}r *{10}{r}@{}}
\toprule
\multicolumn{3}{c}{}
& \multicolumn{5}{c}{\textbf{Semantic}}
& \multicolumn{2}{c}{\textbf{Part}}
& \multicolumn{2}{c}{\textbf{Personalized}}
& \\
\cmidrule(lr){4-8}
\cmidrule(lr){9-10}
\cmidrule(lr){11-12}

\textbf{Method}
& \textbf{Encoder}
& \shortstack{\textbf{Params}\\(M)}
& \textbf{CAMO}
& \textbf{\mbox{COCO-$20^{i}$}}
& \textbf{ColonDB}
& \textbf{X-Ray}
& \textbf{\mbox{LVIS-$92^{i}$}}
& \textbf{PACO}
& \textbf{PASCAL}
& \textbf{DAVIS}
& \textbf{PerMIS}
& \textbf{Mean} \\
\midrule

\multicolumn{13}{@{}l}{\textbf{Task-specific training}} \\
SANSA~\cite{cuttano2026sansa} & SAM2 & 251 & \tblsecond{71.33} & \textcolor[gray]{0.55}{68.70} & 10.97 & \tblsecond{42.30} & \tblbest{25.53} & \tblsecond{20.02} & \tblsecond{35.77} & 45.35 & 40.43 & \tblsecond{40.04} \\
LabelAnything~\cite{marinis2025label} & ViT-B/16 & 117 & 53.50 & \textcolor[gray]{0.55}{35.78} & \tblsecond{11.55} & 31.59 & 14.58 & 15.71 & 31.77 & 29.95 & 15.06 & 26.61 \\
DINOv~\cite{li2024visual} & Swin-L & 225 & 47.37 & \textcolor[gray]{0.55}{71.89} & 9.67 & 35.72 & 23.69 & 18.15 & 35.42 & \tblsecond{46.57} & 22.63 & 34.57 \\
SEEM~\cite{zou2023seem} & Focal-L & 341 & 53.80 & \textcolor[gray]{0.55}{42.69} & 10.09 & 37.60 & \textcolor[gray]{0.55}{15.59} & 19.33 & 35.66 & \tblbest{54.34} & \tblsecond{47.09} & 35.13 \\
\midrule
\multicolumn{13}{@{}l}{\textbf{Training-free}} \\
FoRIS~\cite{hu2026foris} & \shortstack[l]{DINOv3-B\\+ SAM2} & 310 & 39.35 & \tblsecond{28.68} & 8.14 & 32.24 & 13.45 & 18.90 & 29.87 & 17.75 & 14.91 & 22.59 \\
INSID3~\cite{cuttano2026insid3} & \shortstack[l]{DINOv3-B\\+ SAM2} & 310 & 23.49 & 21.67 & 9.18 & 28.95 & 11.23 & 18.90 & 29.00 & 12.87 & 14.51 & 18.87 \\
FlexICS & DINOv3-B & 86 & \tblbest{71.44} & \tblbest{50.65} & \tblbest{18.04} & \tblbest{69.88} & \tblsecond{25.51} & \tblbest{30.56} & \tblbest{45.67} & 45.67 & \tblbest{49.27} & \tblbest{45.19} \\
\bottomrule
\end{tabular*}%

\endgroup
\end{table*}

Following SANSA's~\cite{cuttano2026sansa} scribble protocol, all methods receive
the same foreground strokes. For FoRIS~\cite{hu2026foris} and INSID3~\cite{cuttano2026insid3},
every positive ink pixel is passed to SAM2~\cite{ravi2024sam2} as a positive
point prompt without subsampling or selecting a
representative subset. Label Anything~\cite{marinis2025label} receives the
same positive points without a SAM2 adapter.

Table~\ref{tab:scribble_oneshot9} shows that FlexICS
achieves 45.19 mean mIoU across nine datasets,
outperforming SANSA by 5.14 points when computed
from the underlying dataset scores. Importantly,
SANSA is the strongest scribble baseline, so this
improvement does not depend on the performance of
the SAM2-based adaptations of FoRIS or INSID3.
The results demonstrate the effectiveness of directly
interpreting scribble evidence within a single
frozen backbone.

\subsection{Five-Shot Segmentation with Masks}
\label{app:five_shot}
Five-shot episodes contain five references for the same concept. Table~\ref{tab:main_fiveshot19} reports mIoU on 19 datasets. FlexICS reuses its corresponding one-shot inference configuration.

FlexICS completes support labels separately for each reference, then pools labeled patches to estimate class prototypes and covariance. Each reference contributes according to its patch count within each class. Boundary contrasts are computed within each support image and then aggregated into one shared direction. Query candidates, discriminator, and bias are estimated only once. Multiple references therefore enrich the evidence used by a single query estimator instead of generating five query masks for majority voting.

FoRIS~\cite{hu2026foris} and INSID3~\cite{cuttano2026insid3} use their native multi-reference interfaces. SANSA~\cite{cuttano2026sansa} processes multiple supports, and SEEM~\cite{zou2023seem} combines reference tokens before predicting the query mask. For baselines without an equivalent interface, Painter~\cite{wang2023images} averages RGB outputs, SegIC~\cite{meng2024segic} averages mask logits, and PerSAM~\cite{zhang2024personalize} averages foreground prototypes across references.

The five-shot comparison uses five annotated references
for each target concept and follows the corresponding
multi-reference evaluation protocol for each method.
Table~\ref{tab:main_fiveshot19} shows that FlexICS
achieves 63.60 mean mIoU across 19 datasets,
outperforming FoRIS~\cite{hu2026foris} by 8.80 points. The improvement
demonstrates that multiple reference examples can
provide complementary evidence for a single
query-adaptive discriminator without introducing
additional learned parameters or a separate inference
mechanism.

\begin{table*}[!t]
\centering\small

\renewcommand{\arraystretch}{1.08}
\begingroup
\caption{\textbf{Five-shot mask-prompt segmentation.} mIoU (\%,~$\uparrow$). FlexICS uses DINOv3-L~\cite{oni2026dinov}. The mean covers 19 datasets with sufficient references. Gray scores denote training overlap and are excluded from per-dataset rankings. Best eligible scores are bold and second-best scores are underlined. D2 and D3 denote DINOv2 and DINOv3, and Diff. denotes diffusion features.}
\label{tab:main_fiveshot19}

\setlength{\tabcolsep}{2pt}

\begin{tabular*}{\linewidth}{@{\extracolsep{\fill}}l*{5}{r}!{\hspace{1.0pt}\color[gray]{0.70}\vrule width 0.35pt\hspace{1.0pt}}*{4}{r}!{\hspace{1.0pt}\color[gray]{0.70}\vrule width 0.35pt\hspace{1.0pt}}*{3}{r}@{}}
\toprule
 & \multicolumn{5}{c!{\hspace{1.0pt}\color[gray]{0.70}\vrule width 0.35pt\hspace{1.0pt}}}{\textbf{Task-specific fine-tuning}}
 & \multicolumn{4}{c!{\hspace{1.0pt}\color[gray]{0.70}\vrule width 0.35pt\hspace{1.0pt}}}{\textbf{Mask-supervised pre-training}}
 & \multicolumn{3}{c}{\textbf{Self-supervised}} \\
\cmidrule(lr){2-6}
\cmidrule(lr){7-10}
\cmidrule(l){11-13}

\textbf{Dataset}
 & \shortstack{\textbf{Painter}\\[-1.4pt]{\cite{wang2023images}}}
 & \shortstack{\textbf{SegGPT}\\[-1.4pt]{\cite{wang2023seggpt}}}
 & \shortstack{\textbf{SINE}\\[-1.4pt]{\cite{liu2024simple}}}
 & \shortstack{\textbf{DiffewS}\\[-1.4pt]{\cite{zhu2024unleashing}}}
 & \shortstack{\textbf{SegIC}\\[-1.4pt]{\cite{meng2024segic}}}
 & \shortstack{\textbf{PerSAM}\\[-1.4pt]{\cite{zhang2024personalize}}}
 & \shortstack{\textbf{Matcher}\\[-1.4pt]{\cite{liu2023matcher}}}
 & \shortstack{\textbf{GF-SAM}\\[-1.4pt]{\cite{zhang2024bridge}}}
 & \shortstack{\textbf{GF-SAM}\\[-1.4pt]{\cite{zhang2024bridge}}}
 & \shortstack{\textbf{INSID3}\\[-1.4pt]{\cite{cuttano2026insid3}}}
 & \shortstack{\textbf{FoRIS}\\[-1.4pt]{\cite{hu2026foris}}}
 & \shortstack{\textbf{FlexICS}\\\textbf{(Ours)}} \\

\textbf{Encoder}
 &  ViT
 &  ViT
 &  DINOv2
 &  Diff.
 &  DINOv2
 &  SAM
 &  D2+SAM
 &  D2+SAM
 &  D3+SAM
 &  DINOv3
 &  DINOv3
 &  DINOv3 \\

\midrule
\multicolumn{13}{@{}l}{\textbf{Semantic segmentation}} \\

\textbf{\mbox{COCO-$20^{i}$}} & \tblgray{32.99} & \tblgray{67.90} & \tblgray{66.10} & \tblgray{72.20} & \tblgray{68.07} & 29.51 & 60.70 & 66.80 & 62.54 & 65.10 & \tblsecond{68.40} & \tblbest{69.36} \\

\textbf{\mbox{LVIS-$92^{i}$}} & 10.90 & 25.40 & 35.50 & 35.40 & \tblgray{46.08} & 15.90 & 40.00 & 44.20 & 43.39 & 47.20 & \tblsecond{51.00} & \tblbest{53.83} \\

\textbf{SUIM} & 25.48 & 33.70 & 54.80 & 49.80 & 59.35 & 33.88 & 50.60 & 58.10 & 58.23 & 61.70 & \tblsecond{66.90} & \tblbest{68.76} \\

\textbf{iSAID} & 25.41 & \tblgray{35.90} & 40.50 & 48.00 & 40.04 & 23.14 & 34.30 & 52.40 & 53.02 & 56.90 & \tblsecond{61.70} & \tblbest{64.50} \\

\textbf{X-Ray} & 33.50 & \tblsecond{89.10} & 40.60 & 45.10 & 32.22 & 32.76 & 71.20 & 52.90 & 61.28 & 80.10 & 88.00 & \tblbest{91.53} \\

\textbf{CAMO} & 61.10 & 67.65 & 76.00 & 63.50 & \tblbest{82.88} & 51.24 & 65.45 & 80.09 & 79.15 & 80.19 & 80.44 & \tblsecond{82.48} \\

\textbf{MVTec} & 13.64 & 56.77 & 42.99 & 38.80 & 46.76 & 23.84 & 37.73 & 42.13 & 45.35 & 47.20 & \tblsecond{63.95} & \tblbest{68.25} \\

\textbf{Surface} & 32.64 & 62.17 & 30.36 & 45.46 & 33.35 & 24.17 & 36.54 & 58.99 & 59.06 & 62.48 & \tblsecond{68.67} & \tblbest{73.54} \\

\textbf{Trans10K-v2} & 22.59 & 41.47 & 49.77 & 57.26 & 57.87 & 44.91 & 52.21 & \tblsecond{62.64} & 62.02 & 50.76 & 61.73 & \tblbest{68.00} \\

\textbf{PolypGen} & 11.16 & \tblsecond{50.94} & 13.32 & 14.34 & 13.09 & 11.61 & 16.52 & 27.66 & 29.31 & 46.55 & 41.10 & \tblbest{60.21} \\

\textbf{ClinicDB} & 11.75 & \tblsecond{45.27} & 14.08 & 19.19 & 15.12 & 11.58 & 16.22 & 20.92 & 22.78 & 38.06 & 41.38 & \tblbest{62.97} \\

\textbf{ColonDB} & 9.70 & \tblsecond{45.48} & 10.77 & 11.59 & 10.78 & 9.53 & 14.59 & 23.04 & 20.97 & 38.68 & 40.17 & \tblbest{57.96} \\

\textbf{ETIS} & 4.90 & \tblsecond{46.04} & 6.00 & 5.61 & 5.62 & 4.69 & 10.62 & 18.67 & 16.17 & 32.67 & 24.49 & \tblbest{58.55} \\

\textbf{Fundus} & 9.62 & \tblbest{45.26} & 9.83 & 9.64 & 10.21 & 9.58 & 9.22 & 8.64 & 9.68 & 12.18 & 21.98 & \tblsecond{39.73} \\

\textbf{DeepGlobe} & 5.77 & \tblsecond{30.16} & 6.38 & 10.81 & 18.88 & 3.70 & 6.20 & 14.58 & 15.45 & 20.98 & 28.47 & \tblbest{32.97} \\

\midrule
\multicolumn{13}{@{}l}{\textbf{Part segmentation}} \\

\textbf{PASCAL} & 33.85 & 42.80 & 36.40 & 39.70 & 44.91 & 34.79 & 45.80 & 51.20 & 50.35 & 57.10 & \tblsecond{63.30} & \tblbest{67.95} \\

\textbf{PACO} & 14.59 & \tblgray{14.10} & 25.40 & 26.10 & 35.37 & 23.41 & 33.60 & 41.90 & 38.55 & 46.80 & \tblsecond{52.20} & \tblbest{53.00} \\

\textbf{PartImageNet} & 23.94 & 38.95 & 28.30 & 27.52 & 34.23 & 25.74 & 40.05 & 39.19 & 32.66 & 43.80 & \tblsecond{54.77} & \tblbest{59.82} \\

\midrule
\multicolumn{13}{@{}l}{\textbf{Personalized segmentation}} \\

\textbf{DAVIS} & 36.14 & \tblbest{79.78} & 51.65 & 48.74 & 59.59 & 57.17 & 68.38 & 55.94 & 58.01 & 60.23 & 62.54 & \tblsecond{75.06} \\

\midrule
\rowcolor[gray]{0.945}
\textbf{Mean} & 22.09 & 48.36 & 33.62 & 35.20 & 37.60 & 24.80 & 37.36 & 43.16 & 43.05 & 49.93 & \tblsecond{54.80} & \tblbest{63.60} \\

\bottomrule
\end{tabular*}%

\endgroup
\end{table*}

\subsection{Five-Shot Multi-Prompt Segmentation}
\label{app:fiveshot_multiprompt}
The five-shot multi-prompt evaluation uses DINOv3-B~\cite{oni2026dinov}. Every support within an episode has the same annotation type, with five positive clicks per support in the point setting.

\begin{table*}[!t]
\centering\small

\renewcommand{\arraystretch}{1.08}
\begingroup
\caption{\textbf{Five-shot multi-prompt segmentation.} mIoU (\%,~$\uparrow$). FlexICS uses DINOv3-B and point prompts supply five positive clicks per support. The mean covers eight datasets. Gray scores are excluded from rankings. Best eligible and second-best scores are marked.}
\label{tab:fiveshot-multiprompt}

\setlength{\tabcolsep}{2pt}

\begin{tabular*}{\linewidth}{@{\extracolsep{\fill}}ll*{9}{r}@{}}
\toprule
 & &
 \multicolumn{5}{c}{\textbf{Semantic}} &
 \multicolumn{2}{c}{\textbf{Part}} &
 \multicolumn{1}{c}{\textbf{Personalized}} & \\
\cmidrule(lr){3-7}
\cmidrule(lr){8-9}
\cmidrule(lr){10-10}

\textbf{Prompt} & \textbf{Method}
 & \textbf{\mbox{COCO-$20^{i}$}}
 & \textbf{\mbox{LVIS-$92^{i}$}}
 & \textbf{X-Ray}
 & \textbf{CAMO}
 & \textbf{ColonDB}
 & \textbf{PASCAL}
 & \textbf{PACO}
 & \textbf{DAVIS}
 & \textbf{Mean} \\

\midrule
\textbf{Box} & \multicolumn{10}{l}{\textbf{Task-specific training}} \\

  & SANSA & \tblgray{73.17} & \tblsecond{31.58} & \tblsecond{55.11} & \tblsecond{73.46} & \tblsecond{12.45} & \tblsecond{37.58} & \tblsecond{22.42} & \tblsecond{54.22} & \tblsecond{45.00} \\

  & SEEM & \tblgray{17.82} & 10.36 & 35.07 & 13.19 & 9.58 & 31.78 & 18.22 & 30.45 & 20.81 \\

\cmidrule(lr){2-11}
 & \multicolumn{10}{l}{\textbf{Training-free}} \\

  & FlexICS & \tblbest{59.86} & \tblbest{36.26} & \tblbest{71.72} & \tblbest{76.40} & \tblbest{41.02} & \tblbest{57.47} & \tblbest{37.82} & \tblbest{60.61} & \tblbest{55.15} \\

\midrule

\textbf{Points} & \multicolumn{10}{l}{\textbf{Task-specific training}} \\

  & SANSA & \tblgray{73.28} & \tblsecond{31.42} & \tblsecond{45.91} & \tblsecond{72.89} & \tblsecond{11.13} & 37.21 & 21.85 & 51.97 & \tblsecond{43.21} \\

  & SEEM & \tblgray{57.98} & 25.73 & 36.71 & 55.27 & 9.88 & \tblsecond{37.34} & \tblsecond{22.99} & \tblbest{67.54} & 39.18 \\

\cmidrule(lr){2-11}
 & \multicolumn{10}{l}{\textbf{Training-free}} \\

  & FlexICS & \tblbest{63.76} & \tblbest{39.98} & \tblbest{86.39} & \tblbest{77.78} & \tblbest{27.72} & \tblbest{53.60} & \tblbest{41.02} & \tblsecond{52.52} & \tblbest{55.35} \\

\midrule

\textbf{Mask} & \multicolumn{10}{l}{\textbf{Task-specific training}} \\

  & SANSA & \tblgray{73.60} & \tblsecond{35.29} & \tblsecond{63.19} & \tblsecond{73.96} & \tblsecond{13.19} & \tblsecond{39.07} & \tblsecond{24.60} & 58.13 & \tblsecond{47.63} \\

  & SEEM & \tblgray{58.24} & 25.14 & 36.20 & 54.27 & 9.73 & 37.18 & 22.57 & \tblsecond{66.58} & 38.74 \\

\cmidrule(lr){2-11}
 & \multicolumn{10}{l}{\textbf{Training-free}} \\

  & FlexICS & \tblbest{68.44} & \tblbest{50.27} & \tblbest{90.15} & \tblbest{79.35} & \tblbest{41.06} & \tblbest{68.06} & \tblbest{50.83} & \tblbest{72.41} & \tblbest{65.07} \\

\bottomrule
\end{tabular*}%

\endgroup
\end{table*}

Table~\ref{tab:fiveshot-multiprompt} shows that FlexICS obtains mean mIoU of 55.15 with boxes, 55.35 with points, and 65.07 with masks in the five-shot setting. Extending from one to five supports preserves prompt interpretation and pools evidence before fitting a single query discriminator. This supports a shared multi-reference mechanism rather than prompt-specific fusion rules.

\subsection{Number of Positive Support Clicks}
\label{app:point_count}
The one-point and three-point settings use nested subsets of the five-point prompts from the main paper. Methods receive identical point sets within each episode. Table~\ref{tab:points13} shows that FlexICS improves from 37.68 mean mIoU with one click to 48.47 with three clicks. The five-click reference in Table~1 of the main paper is 50.10. Additional positive evidence helps specify the target concept while the generation rule and inference hyperparameters remain unchanged. One-point results are not used to compute the five-point improvement shown in Fig.~1.

\begin{table*}[!t]
\centering\small

\renewcommand{\arraystretch}{1.08}
\begingroup
\caption{\textbf{Effect of the number of support clicks.} mIoU (\%,~$\uparrow$) with one or three positive clicks selected as nested subsets of the main-paper five-click prompts. The mean includes nine datasets. Gray denotes training overlap. FoRIS converts points to support masks using SAM2~\cite{ravi2024sam2}.}
\label{tab:points13}

\setlength{\tabcolsep}{2pt}

\begin{tabular*}{\linewidth}{@{\extracolsep{\fill}}lrrrrrrrrrr@{}}
\toprule
& \multicolumn{5}{c}{\textbf{Semantic}}
  & \multicolumn{2}{c}{\textbf{Part}}
  & \multicolumn{2}{c}{\textbf{Personalized}}
  & \\
\cmidrule(lr){2-6}
\cmidrule(lr){7-8}
\cmidrule(lr){9-10}

\textbf{Method}
& \textbf{\mbox{COCO-$20^{i}$}}
& \textbf{\mbox{LVIS-$92^{i}$}}
& \textbf{X-Ray}
& \textbf{CAMO}
& \textbf{ColonDB}
& \textbf{PASCAL}
& \textbf{PACO}
& \textbf{PerMIS}
& \textbf{DAVIS}
& \textbf{Mean} \\
\midrule

\multicolumn{11}{@{}l}{\textbf{One point}} \\
\multicolumn{11}{l}{\textbf{Task-specific training}} \\
SANSA~\cite{cuttano2026sansa} & \textcolor[gray]{0.55}{67.23} & 24.37 & \tblsecond{43.88} & \tblbest{70.85} & 10.78 & 30.86 & 19.67 & 27.07 & \tblsecond{43.02} & \tblsecond{37.53} \\

\cmidrule(lr){1-11}
\multicolumn{11}{l}{\textbf{Training-free}} \\
FoRIS~\cite{hu2026foris} & \tblbest{45.16} & \tblsecond{26.22} & 41.85 & \tblsecond{60.32} & \tblsecond{13.61} & \tblsecond{31.35} & \tblsecond{23.55} & \tblbest{43.04} & \tblbest{48.72} & 37.09 \\

\textbf{FlexICS} & \tblsecond{42.44} & \tblbest{27.38} & \tblbest{57.60} & 55.26 & \tblbest{29.05} & \tblbest{31.65} & \tblbest{28.20} & \tblsecond{28.27} & 39.29 & \tblbest{37.68} \\

\midrule

\multicolumn{11}{@{}l}{\textbf{Three points}} \\
\multicolumn{11}{l}{\textbf{Task-specific training}} \\
SANSA~\cite{cuttano2026sansa} & \textcolor[gray]{0.55}{68.69} & 25.86 & \tblsecond{44.21} & \tblsecond{71.14} & 10.82 & 35.15 & 19.91 & 39.65 & \tblsecond{50.76} & 40.69 \\

\cmidrule(lr){1-11}
\multicolumn{11}{l}{\textbf{Training-free}} \\
FoRIS~\cite{hu2026foris} & \tblsecond{49.74} & \tblsecond{27.42} & 43.02 & 69.71 & \tblsecond{15.04} & \tblsecond{35.30} & \tblsecond{24.97} & \tblsecond{48.09} & \tblbest{53.38} & \tblsecond{40.74} \\

\textbf{FlexICS} & \tblbest{51.01} & \tblbest{29.31} & \tblbest{77.80} & \tblbest{72.08} & \tblbest{37.18} & \tblbest{39.87} & \tblbest{30.50} & \tblbest{48.78} & 49.66 & \tblbest{48.47} \\

\bottomrule
\end{tabular*}%

\endgroup
\end{table*}

\subsection{In-Context Video Segmentation}
\label{app:video_benchmark}
We extend concept transfer to video using IC-VOS~\cite{qi2026dcsam} with one annotated reference outside the video. The evaluation includes 56 object episodes from 53 videos and 889 scored frame--object items. FlexICS processes each query frame independently and never uses previously predicted masks as references.

Region similarity $\mathcal J$ is the foreground intersection-over-union between a predicted mask and its annotation. Contour accuracy $\mathcal F$ is the boundary F-measure computed from contour precision and recall under the boundary tolerance defined below. We report $\mathcal J\&\mathcal F=(\mathcal J+\mathcal F)/2$. The two metrics are averaged over evaluated frames within each episode and then equally across episodes.

\begin{table}[!htbp]
\centering\small

\renewcommand{\arraystretch}{1.08}
\begingroup
\caption{\textbf{In-context video segmentation.} Scores (\%, $\uparrow$) on IC-VOS~\cite{qi2026dcsam}, averaged across frames within each episode and then equally over 56 episodes from 53 videos. $\mathcal J$ is region IoU, $\mathcal F$ is the boundary F-measure, and $\mathcal J\&\mathcal F$ is their arithmetic mean. Each episode has one annotated external reference. FlexICS uses DINOv3-L without temporal state. FoRIS and INSID3 are evaluated before CRF refinement.}
\label{tab:video_ics}

\setlength{\tabcolsep}{2pt}

\begin{tabular*}{\linewidth}{@{\extracolsep{\fill}}lrrr@{}}
\toprule
\textbf{Method}
 & $\mathcal{J}\,\uparrow$
 & $\mathcal{F}\,\uparrow$
 & $\mathcal{J}\&\mathcal{F}\,\uparrow$ \\
\midrule
\multicolumn{4}{@{}l}{\textbf{Task-specific training}} \\
SegGPT~\cite{wang2023seggpt}
 & 47.01 & 51.80 & 49.41 \\
\midrule
\multicolumn{4}{@{}l}{\textbf{Training-free with segmentation priors}} \\
PerSAM~\cite{zhang2024personalize}
 & 18.76 & 29.23 & 23.99 \\
\midrule
\multicolumn{4}{@{}l}{\textbf{Training-free with self-supervised features}} \\
INSID3~\cite{cuttano2026insid3}
 & \underline{51.69} & \underline{60.75} & \underline{56.22} \\
FoRIS~\cite{hu2026foris}
 & 50.51 & 58.42 & 54.46 \\
FlexICS
 & \textbf{57.02} & \textbf{63.55} & \textbf{60.28} \\
\bottomrule
\end{tabular*}
\endgroup
\end{table}

Frames where the target is absent are included. When both annotation and prediction are empty, $\mathcal J$ and $\mathcal F$ are assigned one. Contour tolerance is $\lceil0.008\sqrt{H^2+W^2}\rceil$ pixels, and void pixels are excluded. FoRIS and INSID3 are evaluated before CRF refinement to distinguish their raw outputs from postprocessed predictions. Table~\ref{tab:video_ics} shows that FlexICS achieves 60.28 on $\mathcal J\&\mathcal F$ while processing frames independently, indicating that the same support-guided estimator can transfer concepts across frames without temporal state or segmentation-specific training.

\subsection{Query Images without the Reference Concept}
\label{app:absent_query}
Practical query images may not contain the concept specified by the support. We therefore evaluate whether methods correctly produce an empty mask.

\begin{table}[!htbp]
\centering\small

\renewcommand{\arraystretch}{1.08}

\setlength{\tabcolsep}{6pt}

\caption{\textbf{Queries without the reference concept.} Correct empty-mask prediction rate (\%, $\uparrow$) over the same 4,000 \mbox{COCO-$20^{i}$}~\cite{lin2014coco} support--query pairs spanning 80 classes. Best and second-best results are marked.}
\label{tab:absent_query}
\begin{tabular*}{\linewidth}{@{\extracolsep{\fill}}lr@{}}
\toprule
\textbf{Method} & \shortstack{\textbf{Correct empty masks $\uparrow$}\\(\%)} \\
\midrule
\multicolumn{2}{@{}l}{\textbf{Task-specific training}} \\
SegGPT~\cite{wang2023seggpt}  & \underline{77.39} \\
\midrule
\multicolumn{2}{@{}l}{\textbf{Training-free with segmentation priors}} \\
PerSAM~\cite{zhang2024personalize}  & 0.00 \\
\midrule
\multicolumn{2}{@{}l}{\textbf{Training-free with self-supervised features}} \\
INSID3~\cite{cuttano2026insid3}  & 67.12 \\
FoRIS~\cite{hu2026foris}   & 0.00 \\
FlexICS & \tblbest{80.03} \\
\bottomrule
\end{tabular*}
\end{table}

An important capability of in-context segmentation
is recognizing when the concept specified by the
reference is absent from the query. In such cases,
the correct output is an empty mask. Methods that
always produce nonempty predictions cannot handle
this setting by design.

Table~\ref{tab:absent_query} shows that FlexICS
correctly predicts empty masks for 80.03\% of
target-absent \mbox{COCO-$20^{i}$} pairs, compared with 77.39\%
for SegGPT and 67.12\% for INSID3. FoRIS and
PerSAM obtain zero because their inference procedures
do not produce empty outputs. This highlights
the value of the global presence check, which
enables FlexICS to reject absent concepts while
retaining its training-free, single-backbone design.

\subsection{SAM3 on Static Support--Query Pairs}
\label{app:sam3_comparison}
SAM3~\cite{carion2026sam} supports visual prompting but does not directly expose the same cross-image paired interface as ICS. We evaluate two adaptations on 4,000 \mbox{COCO-$20^{i}$}~\cite{lin2014coco} pairs. A propagation adapter treats the support and query as successive frames, while a concatenation adapter places the images side by side and prompts the support panel.

Table~\ref{tab:sam3_static} separates mask and box adaptations because they provide different kinds of support information.

\begin{table}[!htbp]
\centering\small

\renewcommand{\arraystretch}{1.08}
\begingroup
\caption{\textbf{Segmentation on static image pairs.} mIoU (\%,~$\uparrow$) on 4,000 \mbox{COCO-$20^{i}$} pairs, comparing FlexICS with SAM3~\cite{carion2026sam}. Propagation and concatenation are evaluated separately. Support boxes and support masks provide different prompt information. FlexICS uses DINOv3-L.}
\label{tab:sam3_static}

\setlength{\tabcolsep}{2pt}

\begin{tabular*}{\linewidth}{@{\extracolsep{\fill}}lr@{}}
\toprule
\textbf{Method} & \textbf{mIoU} \\
\midrule
\multicolumn{2}{@{}l}{\textbf{Mask prompts}} \\
SAM3 (two-frame propagation)
 & \tblsecond{25.72} \\
SAM3 (concatenation, support mask)
 & 15.14 \\
FlexICS
 & \tblbest{61.14} \\
\midrule
\multicolumn{2}{@{}l}{\textbf{Source-box control}} \\
SAM3 (concatenation, support box)
 & 52.51 \\
\bottomrule
\end{tabular*}%

\endgroup
\end{table}

For propagation, the annotated support is the first frame and only the query prediction is evaluated. For concatenation, both images are resized to $1008\times1008$ panels before horizontal assembly. Mask prompts cover only the support panel. In the source-box control, we supply a positive support box and merge returned instance masks. Query predictions are resized to the original image size before IoU computation. Table~\ref{tab:sam3_static} shows that mask-based
propagation achieves 25.72 mIoU, compared with
15.14 for mask-based concatenation. Providing a
source box to the concatenation adapter increases
its score to 52.51, although this setting uses
different prompt information. FlexICS reaches
61.14 mIoU under the mask-prompt evaluation.

\section{Inference Efficiency}
\label{app:efficiency_additional}

\subsection{Runtime Measurement Protocol}
\label{app:runtime_protocol}
All measurements supplementing Sec.~4.3 of the main paper use one RTX 5090 and the same 100 \mbox{PACO-Part}~\cite{ramanathan2023paco} support--query pairs across methods. Both images are resized to $1024\times1024$, with batch size one. We report mean latency after 10 warm-up iterations. Label Anything uses FP16, while the other methods use BF16 activations and FP32 weights.

Timing includes fresh encoding of support and query images, prompt processing, segmentation inference, and output resizing. Data loading, input preprocessing, and host-to-device transfers are excluded. Features are never cached across pairs. Methods run sequentially with CUDA synchronization around each measurement. Peak memory is the maximum allocated GPU memory, including the weights of all loaded models.

\subsection{Stage-Wise Runtime}
\label{app:runtime_components}
Table~\ref{tab:supp_runtime_components} separates the costs of the major FlexICS stages. Component timings and end-to-end latency are measured separately. Feature extraction accounts for most of the latency, while concept transfer and threshold calibration take approximately 2.4 ms per pair. The efficiency gain comes from avoiding expensive region construction and iterative refinement rather than omitting discriminative inference.

\begin{table}[!htbp]
\centering\small

\renewcommand{\arraystretch}{1.08}
\caption{\textbf{FlexICS component latency.} Runtime in milliseconds per pair using DINOv3-B, BF16, and an RTX 5090. Both images are $1024\times1024$. Component and end-to-end latencies are measured separately on 100 pairs after 10 warm-up iterations.}
\label{tab:supp_runtime_components}
\begingroup\setlength{\tabcolsep}{2pt}
\begin{tabular*}{\linewidth}{@{\extracolsep{\fill}}>{\raggedright\arraybackslash}p{0.42\columnwidth}rrrr@{}}
\toprule
\textbf{Component} & \textbf{Mask} & \textbf{Box} & \textbf{Points} & \textbf{Scribble} \\
\midrule
Encode support and query & 24.83 & 24.86 & 24.81 & 24.80 \\
Attention extraction & -- & 2.88 & 2.88 & 2.88 \\
Prompt interpretation & 0.33 & 5.52 & 4.63 & 5.73 \\
Concept transfer & 1.89 & 1.79 & 1.80 & 1.79 \\
Threshold calibration & 0.60 & 0.64 & 0.61 & 0.60 \\
Presence check & 0.18 & 0.17 & 0.18 & 0.17 \\
Output resizing and thresholding & 3.86 & 3.28 & 3.64 & 3.48 \\
Other inference operations & 0.21 & 0.26 & 0.26 & 0.25 \\
\midrule
\textbf{End-to-end} & \textbf{32.22} & \textbf{42.28} & \textbf{40.80} & \textbf{41.51} \\
\bottomrule
\end{tabular*}\endgroup
\end{table}

\subsection{Efficiency Across Prompt Types}
\label{app:runtime_multiprompt}
Tables~\ref{tab:supp_runtime_box_point} and~\ref{tab:supp_runtime_mask_scribble} extend the main-paper box and mask comparisons to point and scribble prompts. Scribble baseline latency includes the adapter using every positive stroke pixel.

\begin{table}[!htbp]
\centering\small

\renewcommand{\arraystretch}{1.08}
\setlength{\tabcolsep}{2.5pt}
\caption{\textbf{Box and point inference efficiency.} Runtime, parameter count, and peak GPU memory under the protocol in Sec.~\ref{app:runtime_protocol}. SAM2 Hiera-L~\cite{ravi2024sam2} is included in the parameter and memory counts for FoRIS and INSID3. Best and second-best results are marked.}
\label{tab:supp_runtime_box_point}
\begin{tabular*}{\linewidth}{@{\extracolsep{\fill}}lrrr@{}}
\toprule
\textbf{Method} & \shortstack{\textbf{Time $\downarrow$}\\(ms)} & \shortstack{\textbf{Params $\downarrow$}\\(M)} & \shortstack{\textbf{Memory $\downarrow$}\\(GB)} \\
\midrule
\multicolumn{4}{@{}l}{\textbf{Box}} \\
\multicolumn{4}{@{}l}{\textbf{Task-specific training}} \\
SANSA~\cite{cuttano2026sansa} & 55.63 & 250.63 & \tblsecond{1.84} \\
LabelAnything~\cite{marinis2025label} & \tblsecond{52.66} & \tblsecond{117.11} & 3.07 \\
DINOv~\cite{li2024visual} & 256.67 & 224.62 & 5.88 \\
SEEM~\cite{zou2023seem} & 122.33 & 341.18 & 2.29 \\
\cmidrule(lr){1-4}
\multicolumn{4}{@{}l}{\textbf{Training-free}} \\
FoRIS~\cite{hu2026foris} & 707.66 & 310.10 & 2.35 \\
INSID3~\cite{cuttano2026insid3} & 362.01 & 310.10 & 2.35 \\
\textbf{FlexICS} & \tblbest{42.28} & \tblbest{85.67} & \tblbest{0.73} \\
\midrule
\multicolumn{4}{@{}l}{\textbf{Five points}} \\
\multicolumn{4}{@{}l}{\textbf{Task-specific training}} \\
SANSA~\cite{cuttano2026sansa} & 55.42 & 250.63 & \tblsecond{1.84} \\
LabelAnything~\cite{marinis2025label} & \tblsecond{52.91} & \tblsecond{117.11} & 3.07 \\
DINOv~\cite{li2024visual} & 257.18 & 224.62 & 3.24 \\
SEEM~\cite{zou2023seem} & 121.24 & 341.18 & 2.29 \\
\cmidrule(lr){1-4}
\multicolumn{4}{@{}l}{\textbf{Training-free}} \\
FoRIS~\cite{hu2026foris} & 806.26 & 310.10 & 2.35 \\
INSID3~\cite{cuttano2026insid3} & 369.18 & 310.10 & 2.35 \\
\textbf{FlexICS} & \tblbest{40.80} & \tblbest{85.67} & \tblbest{0.63} \\
\bottomrule
\end{tabular*}
\end{table}

\begin{table}[!htbp]
\centering\small

\renewcommand{\arraystretch}{1.08}
\setlength{\tabcolsep}{2.5pt}
\caption{\textbf{Efficiency with masks and scribbles.} Runtime, parameter count, and peak GPU memory under the protocol in Sec.~\ref{app:runtime_protocol}. Scribble baselines use SAM2~\cite{ravi2024sam2} with all positive stroke pixels. Best and second-best results are marked.}
\label{tab:supp_runtime_mask_scribble}
\begin{tabular*}{\linewidth}{@{\extracolsep{\fill}}lrrr@{}}
\toprule
\textbf{Method} & \shortstack{\textbf{Time $\downarrow$}\\(ms)} & \shortstack{\textbf{Params $\downarrow$}\\(M)} & \shortstack{\textbf{Memory $\downarrow$}\\(GB)} \\
\midrule
\multicolumn{4}{@{}l}{\textbf{Mask}} \\
\multicolumn{4}{@{}l}{\textbf{Task-specific training}} \\
SANSA~\cite{cuttano2026sansa} & 55.63 & 250.63 & 1.85 \\
LabelAnything~\cite{marinis2025label} & \tblsecond{52.80} & \tblsecond{117.11} & 3.07 \\
DINOv~\cite{li2024visual} & 256.88 & 224.62 & 5.88 \\
SEEM~\cite{zou2023seem} & 121.86 & 341.18 & 2.29 \\
\cmidrule(lr){1-4}
\multicolumn{4}{@{}l}{\textbf{Training-free}} \\
FoRIS~\cite{hu2026foris} & 696.77 & \tblbest{85.67} & 1.11 \\
INSID3~\cite{cuttano2026insid3} & 351.26 & \tblbest{85.67} & \tblsecond{1.09} \\
\textbf{FlexICS} & \tblbest{32.22} & \tblbest{85.67} & \tblbest{0.54} \\
\midrule
\multicolumn{4}{@{}l}{\textbf{Scribble}} \\
\multicolumn{4}{@{}l}{\textbf{Task-specific training}} \\
SANSA~\cite{cuttano2026sansa} & \tblsecond{56.00} & 250.63 & \tblsecond{1.84} \\
LabelAnything~\cite{marinis2025label} & 87.76 & \tblsecond{117.11} & 12.27 \\
DINOv~\cite{li2024visual} & 256.80 & 224.62 & 5.88 \\
SEEM~\cite{zou2023seem} & 121.61 & 341.18 & 2.29 \\
\cmidrule(lr){1-4}
\multicolumn{4}{@{}l}{\textbf{Training-free}} \\
FoRIS~\cite{hu2026foris} & 992.38 & 310.10 & 2.48 \\
INSID3~\cite{cuttano2026insid3} & 381.57 & 310.10 & 2.46 \\
\textbf{FlexICS} & \tblbest{41.51} & \tblbest{85.67} & \tblbest{0.63} \\
\bottomrule
\end{tabular*}
\end{table}

For mask prompts, all three self-supervised training-free methods use the same DINOv3-B~\cite{oni2026dinov} backbone. For sparse prompts, FoRIS and INSID3 additionally invoke SAM2~\cite{ravi2024sam2} to obtain support masks, whereas FlexICS uses a single backbone.

\subsection{Efficiency with a Larger Encoder}
\label{app:runtime_mask}
Table~\ref{tab:supp_runtime_l} repeats the mask-prompt runtime comparison with DINOv3-L~\cite{oni2026dinov}. FlexICS, INSID3, and FoRIS use the same backbone size and measurement protocol.

\begin{table}[!htbp]
\centering\small

\renewcommand{\arraystretch}{1.08}
\setlength{\tabcolsep}{2.5pt}
\caption{\textbf{Mask-prompt inference efficiency.} Runtime, parameter count, and peak GPU memory on the same 100 \mbox{PACO-Part} pairs using an RTX 5090. FlexICS, FoRIS, and INSID3 use DINOv3-L. Both images are $1024\times1024$, with 10 warm-up iterations. Best and second-best results are marked.}
\label{tab:supp_runtime_l}
\begin{tabular*}{\linewidth}{@{\extracolsep{\fill}}lrrr@{}}
\toprule
\textbf{Method} & \shortstack{\textbf{Time $\downarrow$}\\(ms)} & \shortstack{\textbf{Params $\downarrow$}\\(M)} & \shortstack{\textbf{Memory $\downarrow$}\\(GB)} \\
\midrule
\multicolumn{4}{@{}l}{\textbf{Task-specific training}} \\
SegGPT~\cite{wang2023seggpt} & 690.05 & 370.72 & 23.47 \\
SINE~\cite{liu2024simple} & 108.25 & \tblsecond{323.15} & 4.61 \\
DiffewS~\cite{zhu2024unleashing} & 532.05 & 1289.98 & 11.51 \\
SegIC~\cite{meng2024segic} & \tblsecond{108.12} & 432.81 & 2.49 \\
\midrule
\multicolumn{4}{@{}l}{\textbf{Training-free with segmentation priors}} \\
PerSAM~\cite{zhang2024personalize} & 173.72 & 641.09 & 6.60 \\
GF-SAM~\cite{zhang2024bridge} & 279.16 & 945.46 & 7.85 \\
\midrule
\multicolumn{4}{@{}l}{\textbf{Training-free with self-supervised features}} \\
INSID3~\cite{cuttano2026insid3} & 393.07 & \tblbest{303.15} & \tblsecond{1.99} \\
FoRIS~\cite{hu2026foris} & 754.24 & \tblbest{303.15} & 2.01 \\
\textbf{FlexICS} & \tblbest{76.18} & \tblbest{303.15} & \tblbest{1.46} \\
\bottomrule
\end{tabular*}%

\end{table}

Table~\ref{tab:supp_runtime_l} shows that with DINOv3-L, FlexICS requires 76.18 ms compared with 393.07 ms for INSID3 and 754.24 ms for FoRIS. This demonstrates that the advantage of direct inference persists when the encoder is scaled up, rather than arising only from choosing the smaller DINOv3-B model.

\subsection{Resolution Scaling and Inference Cost}
\label{app:runtime_scaling}
To evaluate resolution scaling, we use the same 100 \mbox{PACO-Part}~\cite{ramanathan2023paco} pairs as in the main-paper runtime benchmark. FlexICS runs with DINOv3-B~\cite{oni2026dinov}, mask prompts, BF16, batch size one, and two CPU threads on the RTX 5090. Both support and query images are freshly encoded for every pair. We keep the inference procedure fixed and vary only input resolution and the corresponding patch grid. The table reports mean latency and peak allocated GPU memory after 10 warm-up iterations.

\begin{table}[!htbp]
\centering\small

\renewcommand{\arraystretch}{1.08}
\setlength{\tabcolsep}{3pt}
\caption{\textbf{Resolution scaling on \mbox{PACO-Part}.} Runtime and peak GPU memory on the same 100 pairs using the GPU and mask-prompt protocol of Table~3 in the main paper. Only the input resolution and corresponding patch grid vary.}
\label{tab:supp_runtime_scaling}
\begin{tabular*}{\columnwidth}{@{\extracolsep{\fill}}lrr@{}}
\toprule
\textbf{Input resolution} & \textbf{Runtime (ms)} & \textbf{Peak memory (GB)} \\
\midrule
$512\times512$ & 16.56 & 0.40 \\
$720\times720$ & 19.30 & 0.44 \\
$896\times896$ & 24.14 & 0.49 \\
$1024\times1024$ & 32.22 & 0.54 \\
$1440\times1440$ & 64.51 & 0.72 \\
$1600\times1600$ & 82.94 & 0.80 \\
$1760\times1760$ & 105.48 & 0.90 \\
\bottomrule
\end{tabular*}
\end{table}

Table~\ref{tab:supp_runtime_scaling} shows that computational cost increases with patch count rather than remaining constant as resolution grows. Nevertheless, at $1760\times1760$, mean latency is approximately 105 ms and peak GPU memory remains below 1 GB under the measured protocol. Thus, the single-backbone pipeline can process higher-resolution inputs without an auxiliary segmentation model. These measurements characterize runtime scaling and do not measure segmentation accuracy at different resolutions.

\section{Qualitative Examples and Scope}
\label{app:qualitative_analysis}

\subsection{Additional Qualitative Comparisons}
\label{app:qualitative_additional}
\begin{figure*}[p]
\centering
\includegraphics[width=\textwidth,height=0.78\textheight,keepaspectratio]{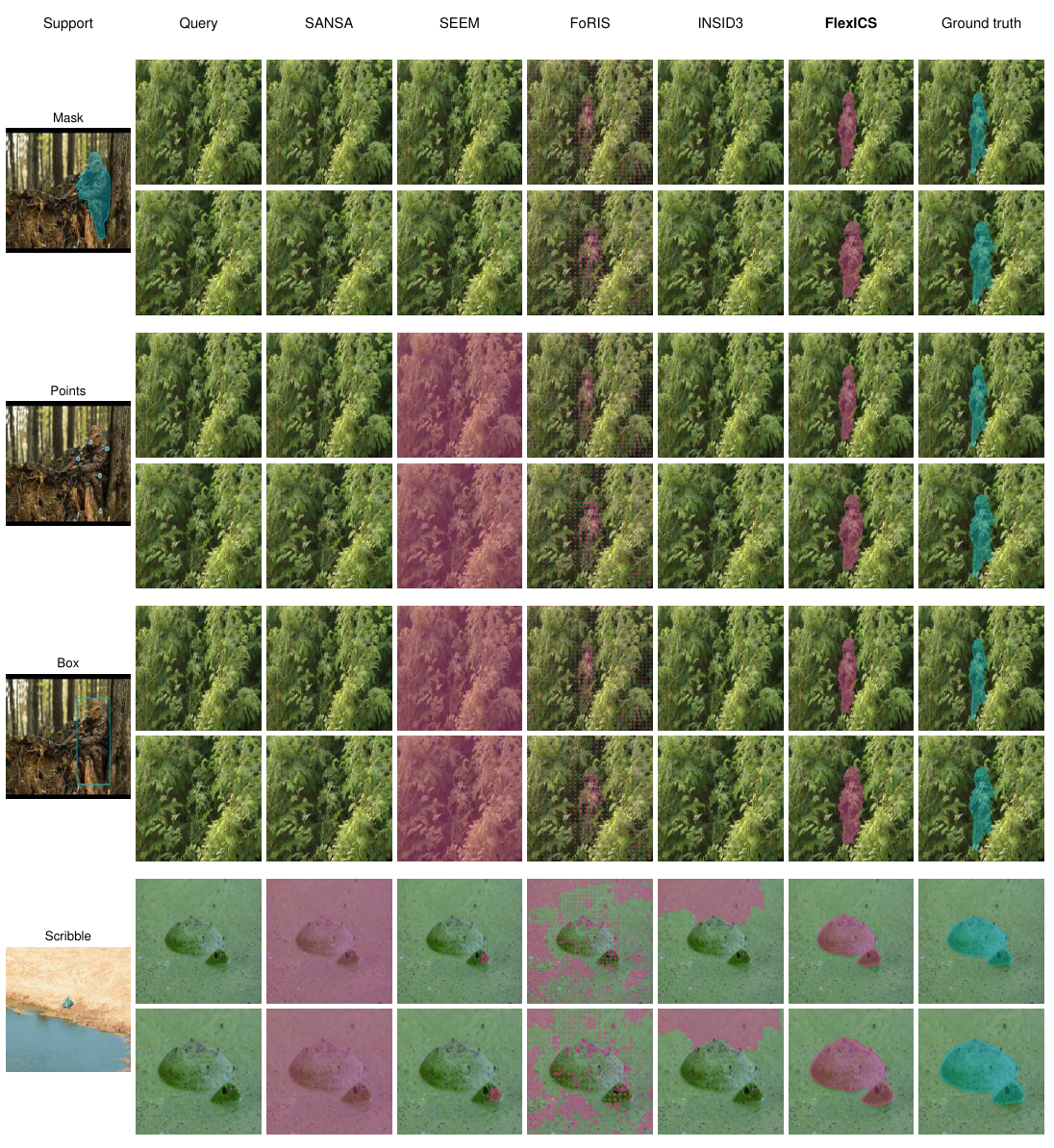}
\caption{\textbf{One-shot multi-prompt segmentation on CAMO~\cite{le2019anabranch}.} Rows use mask, five-point, box, and scribble prompts. Columns compare SANSA~\cite{cuttano2026sansa}, SEEM~\cite{zou2023seem}, FoRIS~\cite{hu2026foris}, INSID3~\cite{cuttano2026insid3}, and FlexICS on the same support--query pair within each row. Full images and detail crops show target extent. FoRIS and INSID3 use support masks generated by SAM2~\cite{ravi2024sam2} for sparse prompts. Support annotations and ground truth are cyan, while predictions are magenta.}
\label{fig:supp_multiprompt_camo_fs}
\end{figure*}

\begin{figure*}[p]
\centering
\includegraphics[width=\textwidth,height=0.78\textheight,keepaspectratio]{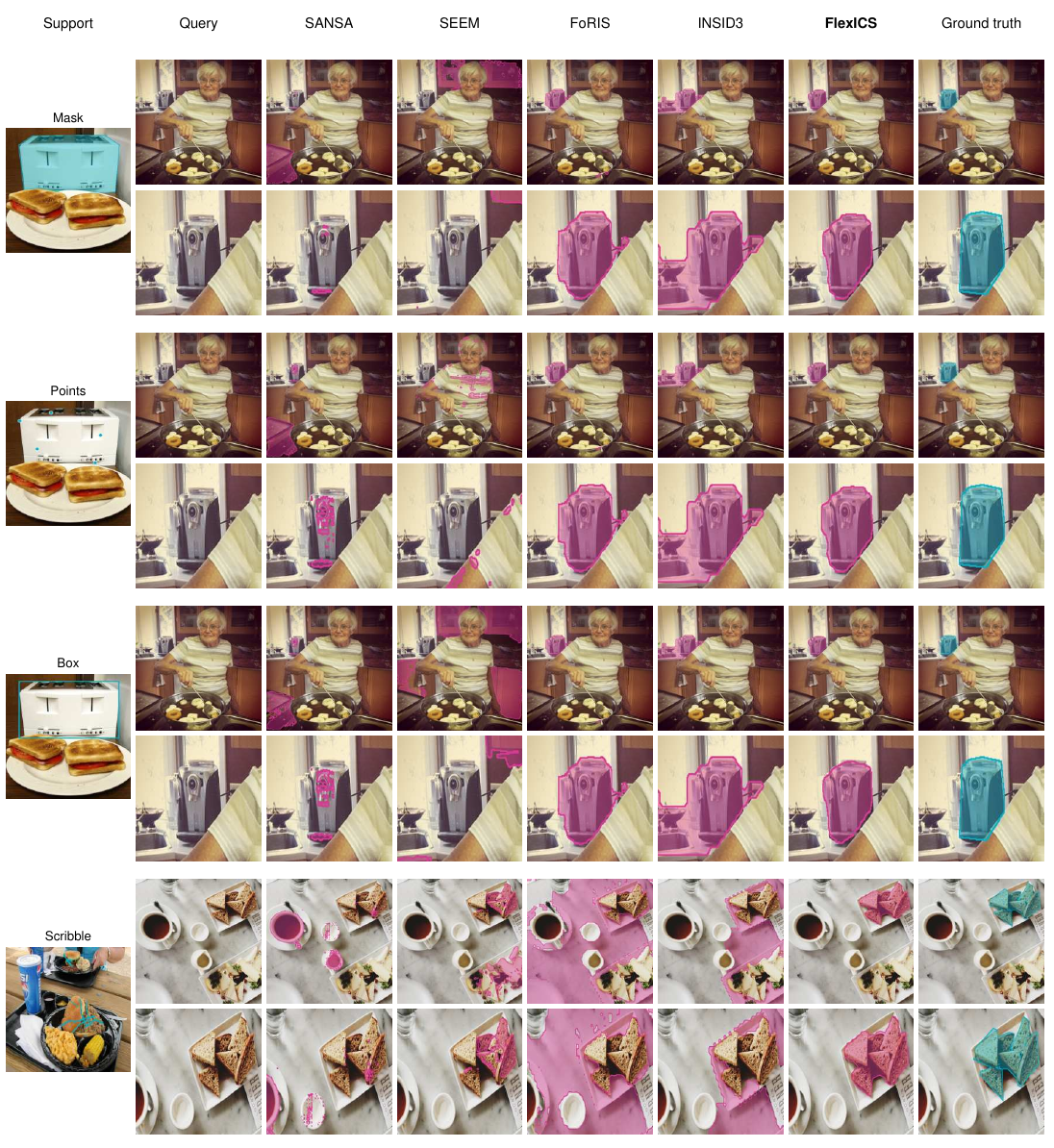}
\caption{\textbf{One-shot multi-prompt segmentation on \mbox{COCO-$20^{i}$}~\cite{lin2014coco}.} Rows use mask, five-point, box, and scribble prompts with shared support--query pairs across methods. Full images and detail crops show target extent. FoRIS~\cite{hu2026foris} and INSID3~\cite{cuttano2026insid3} use support masks generated by SAM2~\cite{ravi2024sam2} for sparse prompts. Support annotations and ground truth are cyan, while predictions are magenta.}
\label{fig:supp_multiprompt_coco}
\end{figure*}

\begin{figure*}[p]
\centering
\includegraphics[width=\textwidth,height=0.78\textheight,keepaspectratio]{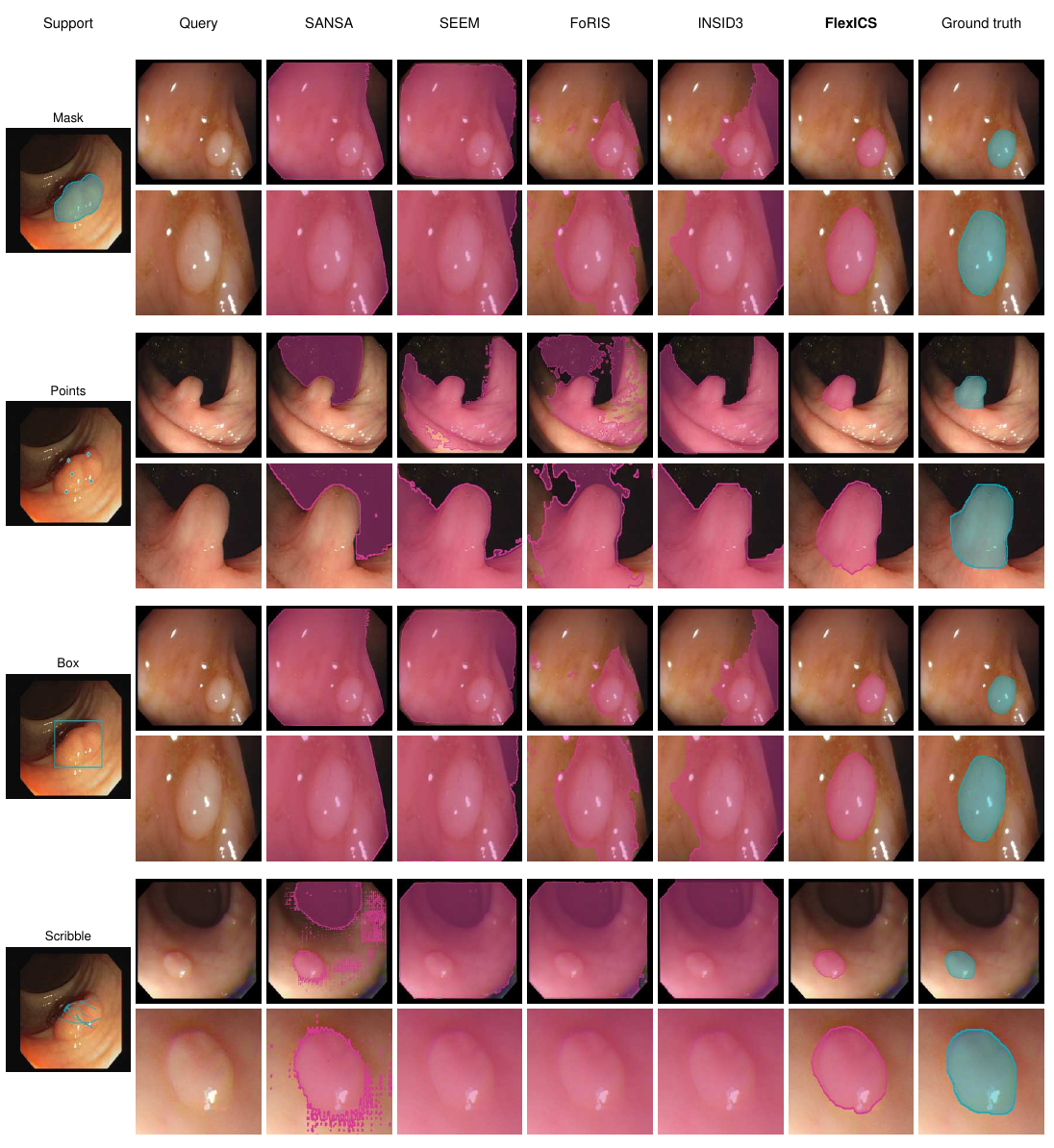}
\caption{\textbf{One-shot multi-prompt segmentation on ColonDB~\cite{bernal2012colon}.} Rows use mask, five-point, box, and scribble prompts. Full images and detail crops compare polyp localization and segmentation boundaries. FoRIS~\cite{hu2026foris} and INSID3~\cite{cuttano2026insid3} use support masks generated by SAM2~\cite{ravi2024sam2} for sparse prompts. Support annotations and ground truth are cyan, while predictions are magenta.}
\label{fig:supp_multiprompt_colondb}
\end{figure*}

\begin{figure*}[p]
\centering
\includegraphics[width=\textwidth,height=0.78\textheight,keepaspectratio]{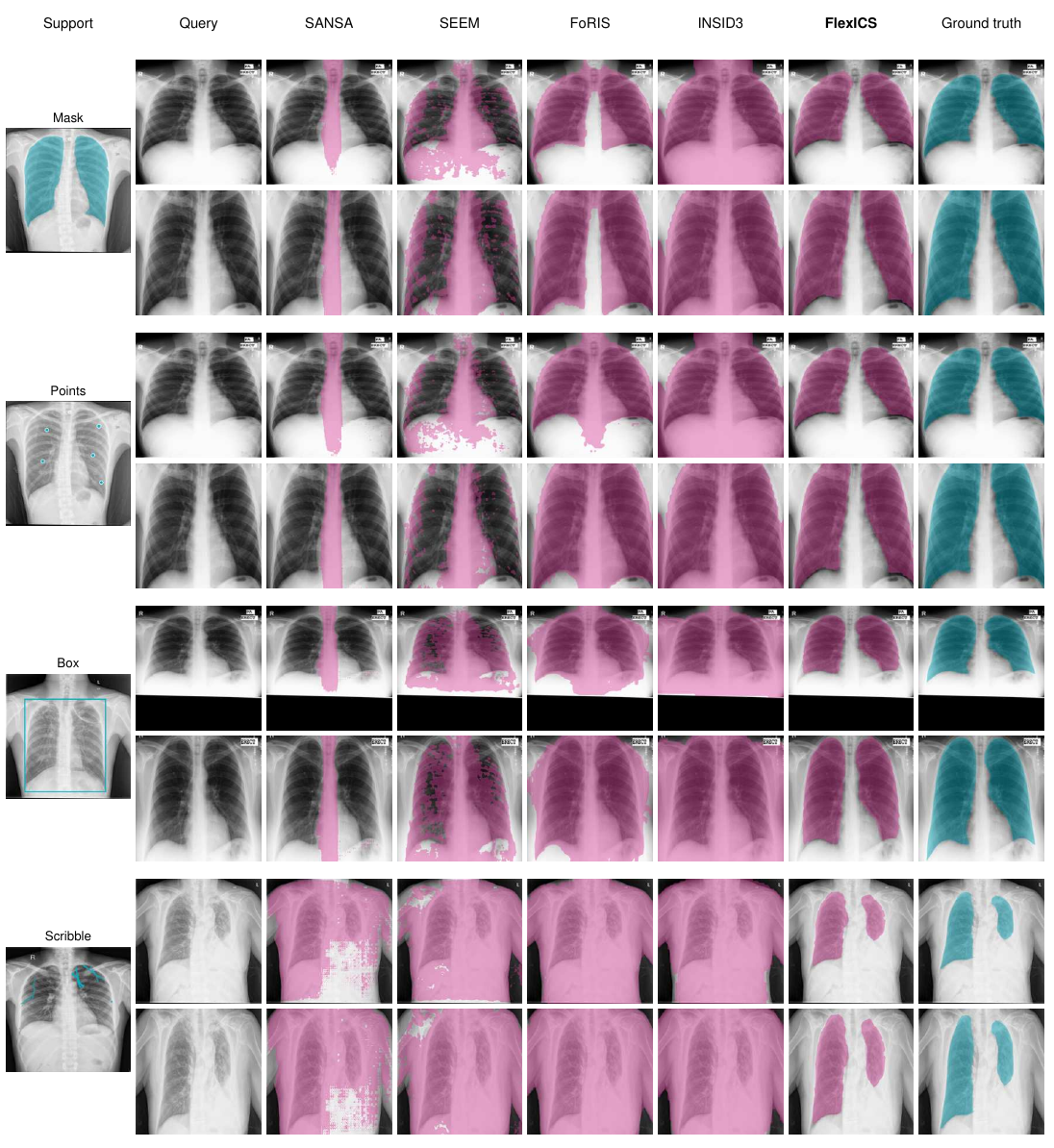}
\caption{\textbf{One-shot multi-prompt segmentation on X-Ray~\cite{candemir2014lung,jaeger2014chest}.} Rows use mask, five-point, box, and scribble prompts. Full images and detail crops compare lung coverage and boundaries. FoRIS~\cite{hu2026foris} and INSID3~\cite{cuttano2026insid3} use support masks generated by SAM2~\cite{ravi2024sam2} for sparse prompts. Support annotations and ground truth are cyan, while predictions are magenta.}
\label{fig:supp_multiprompt_lung}
\end{figure*}

\begin{figure*}[p]
\centering
\includegraphics[width=\textwidth,height=0.78\textheight,keepaspectratio]{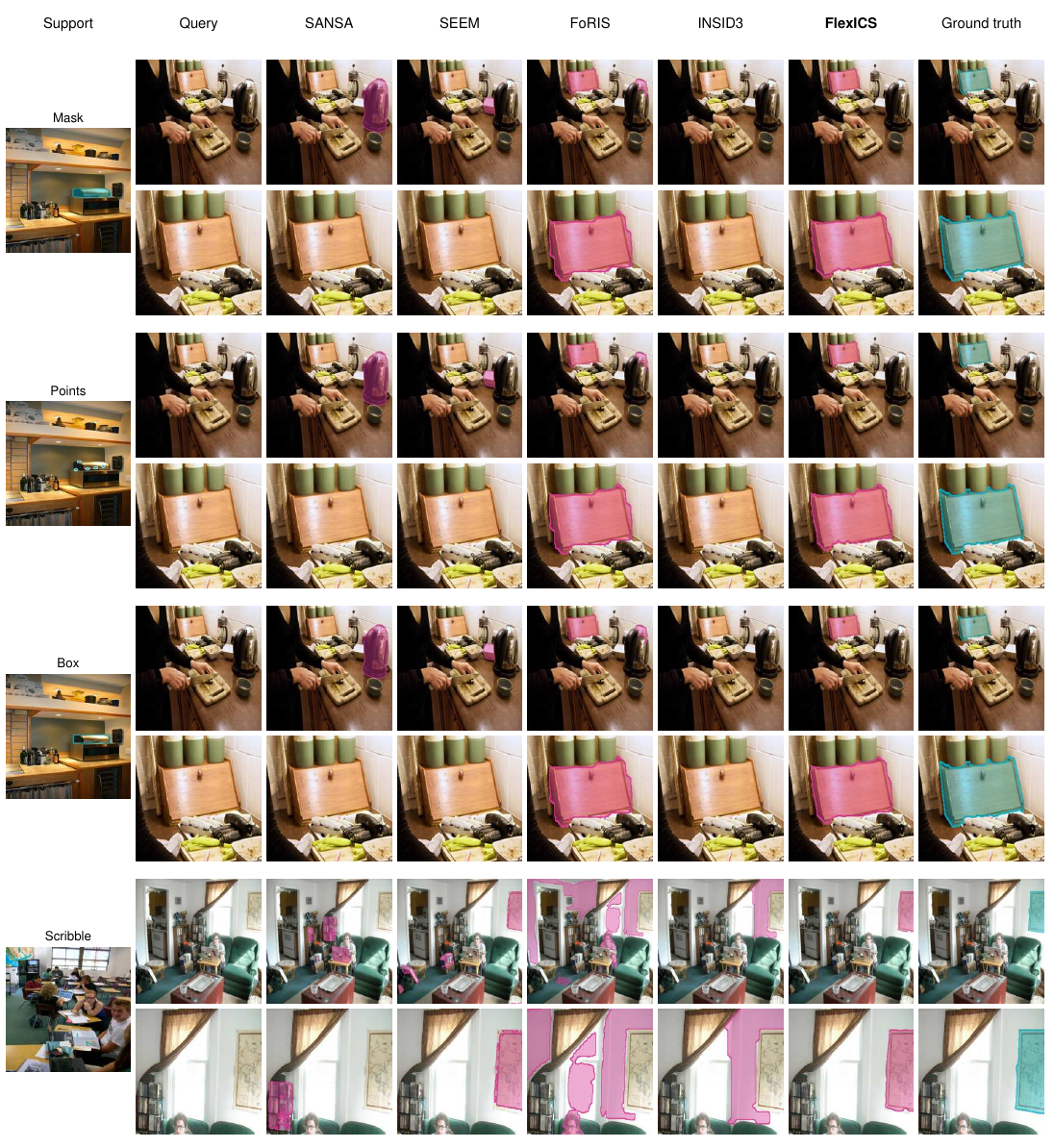}
\caption{\textbf{One-shot multi-prompt segmentation on \mbox{LVIS-$92^{i}$}~\cite{gupta2019lvis}.} Rows use mask, five-point, box, and scribble prompts. All methods within a row receive the same support--query pair and annotation. FoRIS~\cite{hu2026foris} and INSID3~\cite{cuttano2026insid3} use support masks generated by SAM2~\cite{ravi2024sam2} for sparse prompts. Support annotations and ground truth are cyan, while predictions are magenta.}
\label{fig:supp_multiprompt_lvis}
\end{figure*}

\begin{figure*}[p]
\centering
\includegraphics[width=\textwidth,height=0.78\textheight,keepaspectratio]{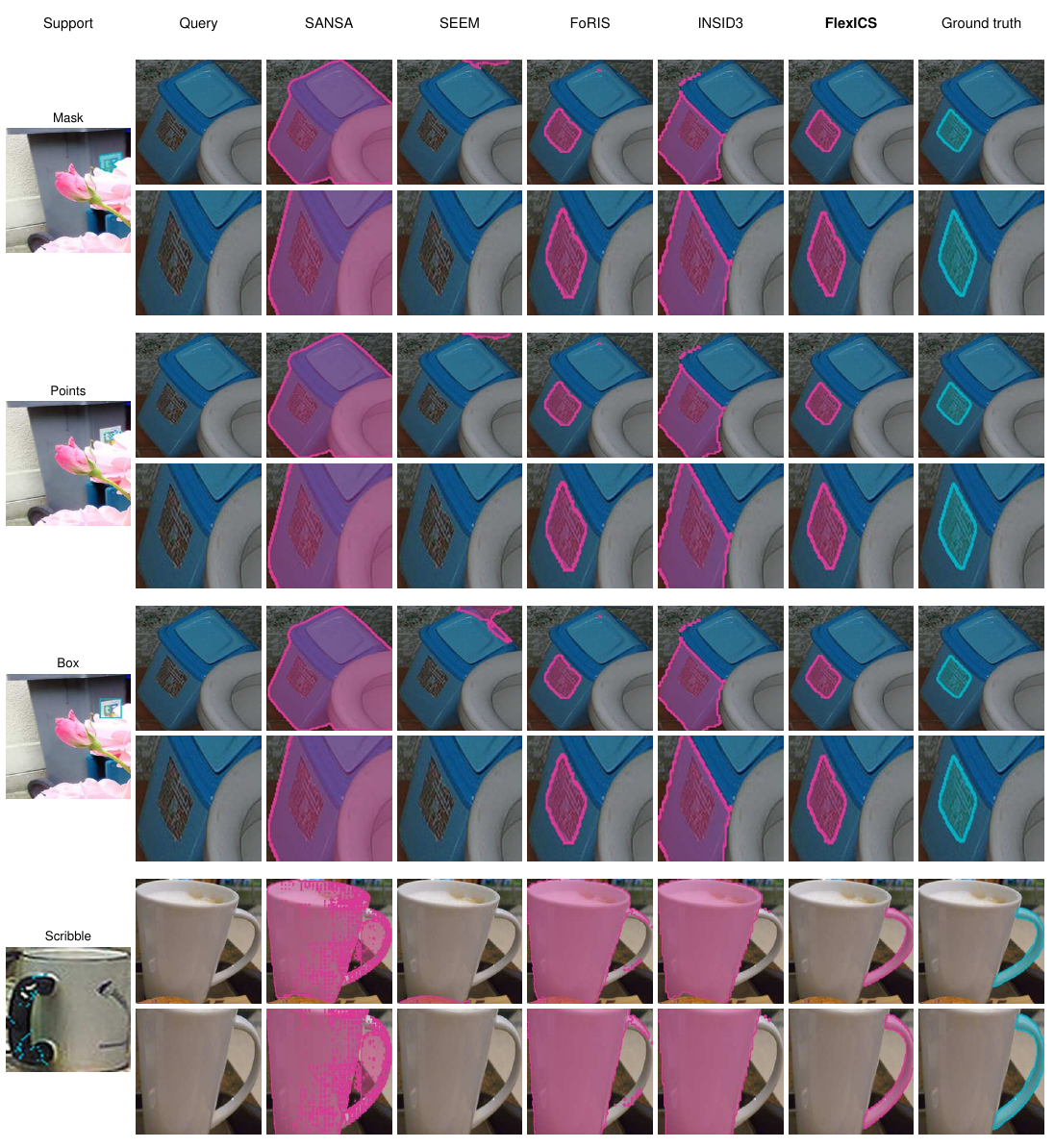}
\caption{\textbf{One-shot multi-prompt segmentation on \mbox{PACO-Part}~\cite{ramanathan2023paco}.} Rows use mask, five-point, box, and scribble prompts. Full images and detail crops compare the localization and extent of annotated parts. FoRIS~\cite{hu2026foris} and INSID3~\cite{cuttano2026insid3} use support masks generated by SAM2~\cite{ravi2024sam2} for sparse prompts. Support annotations and ground truth are cyan, while predictions are magenta.}
\label{fig:supp_multiprompt_paco_part}
\end{figure*}

\begin{figure*}[p]
\centering
\includegraphics[width=\textwidth,height=0.78\textheight,keepaspectratio]{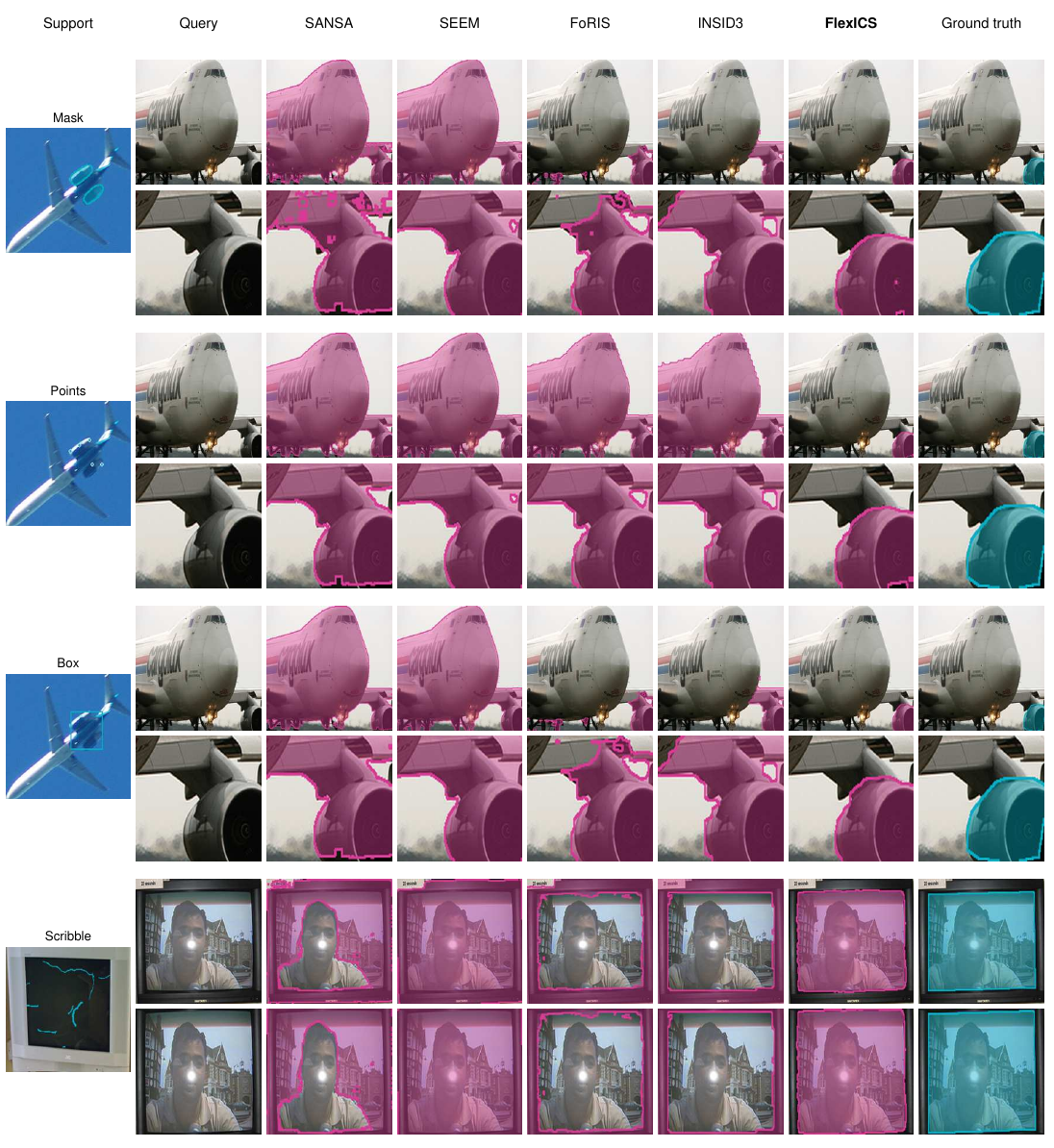}
\caption{\textbf{One-shot multi-prompt segmentation on \mbox{PASCAL-Part}~\cite{chen2014pascalpart}.} Rows use mask, five-point, box, and scribble prompts. Full images and detail crops compare the referenced object part. FoRIS~\cite{hu2026foris} and INSID3~\cite{cuttano2026insid3} use support masks generated by SAM2~\cite{ravi2024sam2} for sparse prompts. Support annotations and ground truth are cyan, while predictions are magenta.}
\label{fig:supp_multiprompt_pascal_part}
\end{figure*}

\begin{figure*}[p]
\centering
\includegraphics[width=\textwidth,height=0.78\textheight,keepaspectratio]{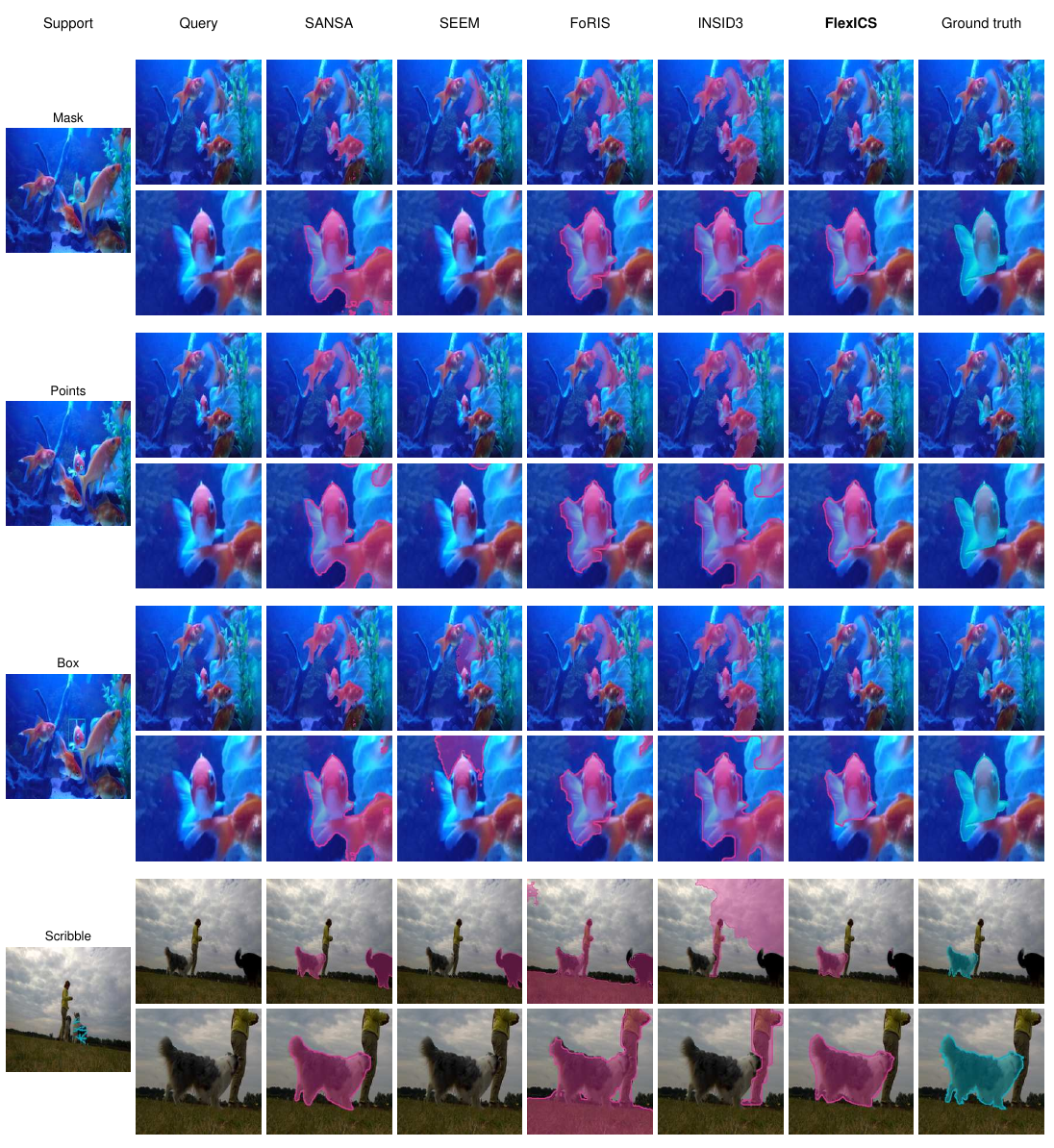}
\caption{\textbf{One-shot multi-prompt segmentation on DAVIS~\cite{perazzi2016davis}.} Rows use mask, five-point, box, and scribble prompts with a shared support--query pair for the methods in each row. FoRIS~\cite{hu2026foris} and INSID3~\cite{cuttano2026insid3} use support masks generated by SAM2~\cite{ravi2024sam2} for sparse prompts. Support annotations and ground truth are cyan, while predictions are magenta.}
\label{fig:supp_multiprompt_davis}
\end{figure*}

\begin{figure*}[p]
\centering
\includegraphics[width=\textwidth,height=0.78\textheight,keepaspectratio]{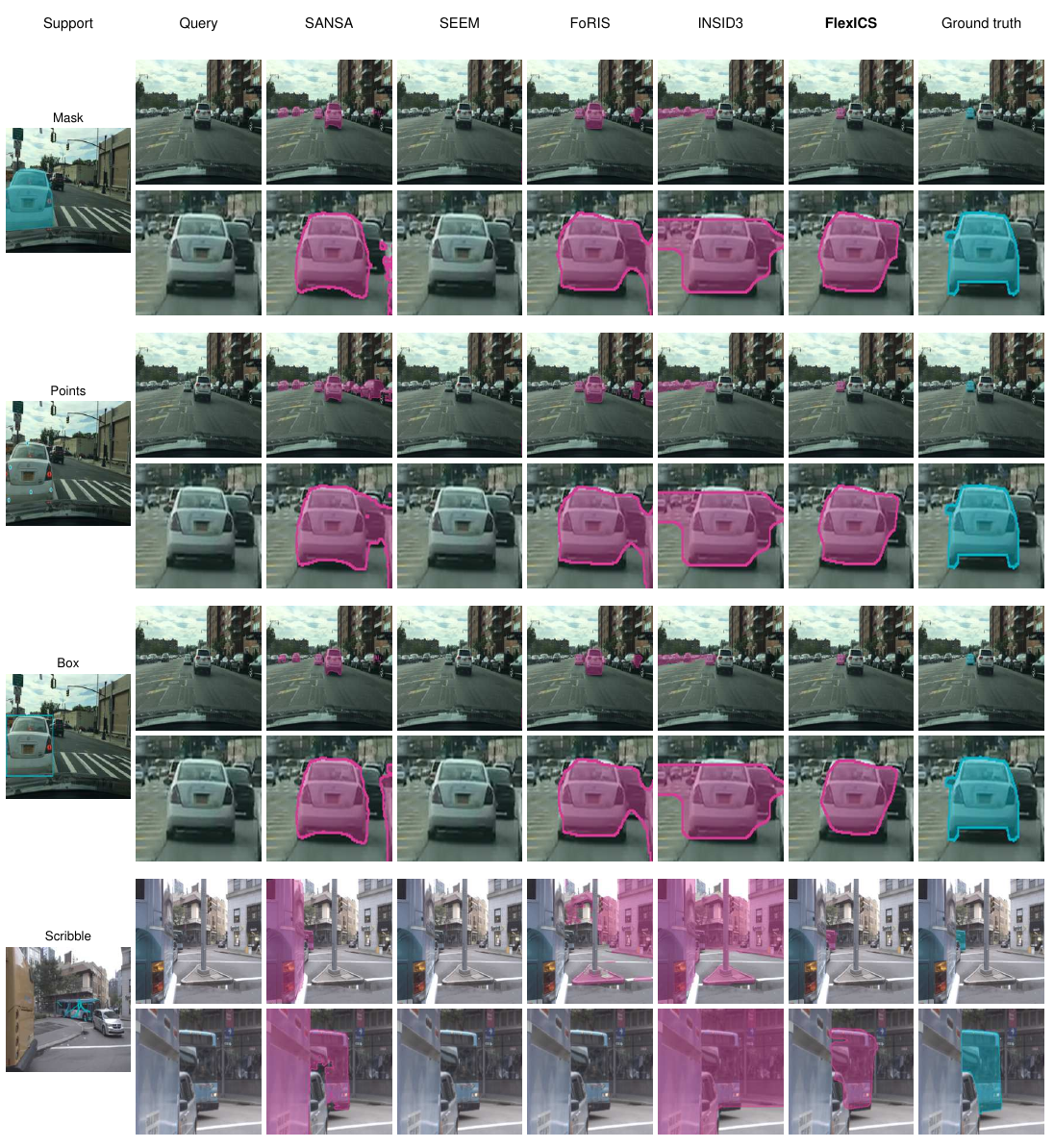}
\caption{\textbf{One-shot multi-prompt segmentation on PerMIS~\cite{samuel2024waldo}.} Rows use mask, five-point, box, and scribble prompts. All compared methods receive the same reference annotation and query image within each row. FoRIS~\cite{hu2026foris} and INSID3~\cite{cuttano2026insid3} use support masks generated by SAM2~\cite{ravi2024sam2} for sparse prompts. Support annotations and ground truth are cyan, while predictions are magenta.}
\label{fig:supp_multiprompt_permis}
\end{figure*}

\begin{figure*}[p]
\centering
\includegraphics[width=\textwidth,height=0.78\textheight,keepaspectratio]{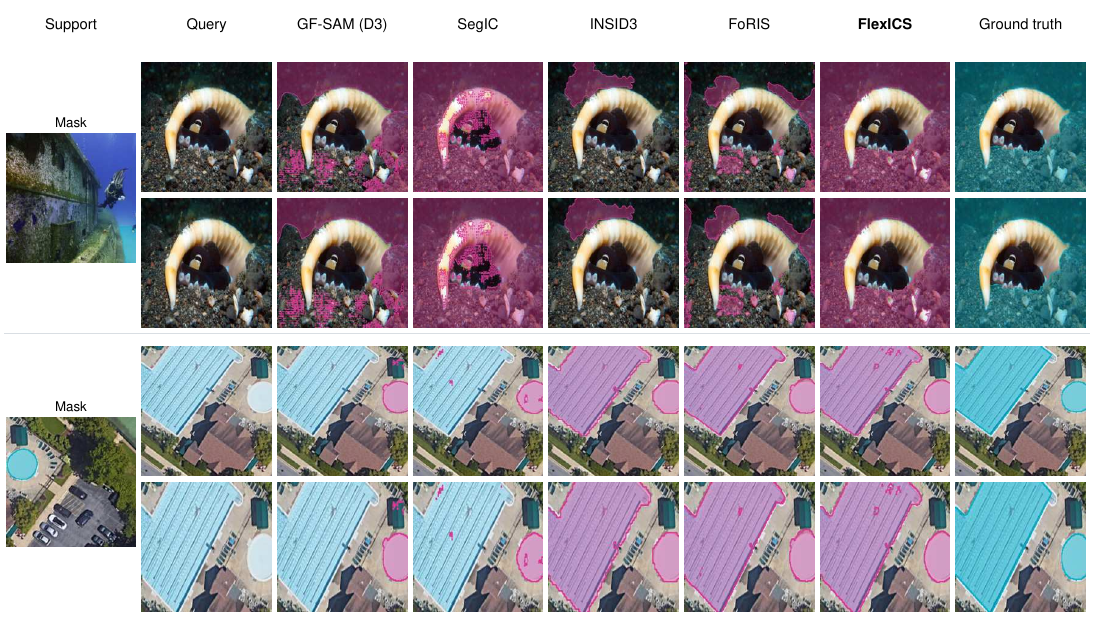}
\caption{\textbf{Mask-prompt segmentation on SUIM~\cite{islam2020suim} and iSAID~\cite{zamir2019isaid}.} The top and bottom rows show underwater and aerial examples. Columns compare GF-SAM~\cite{zhang2024bridge}, SegIC~\cite{meng2024segic}, INSID3~\cite{cuttano2026insid3}, FoRIS~\cite{hu2026foris}, and FlexICS. Support annotations and ground truth are cyan, while predictions are magenta.}
\label{fig:supp_extended_underwater_aerial}
\end{figure*}

\begin{figure*}[p]
\centering
\includegraphics[width=\textwidth,height=0.78\textheight,keepaspectratio]{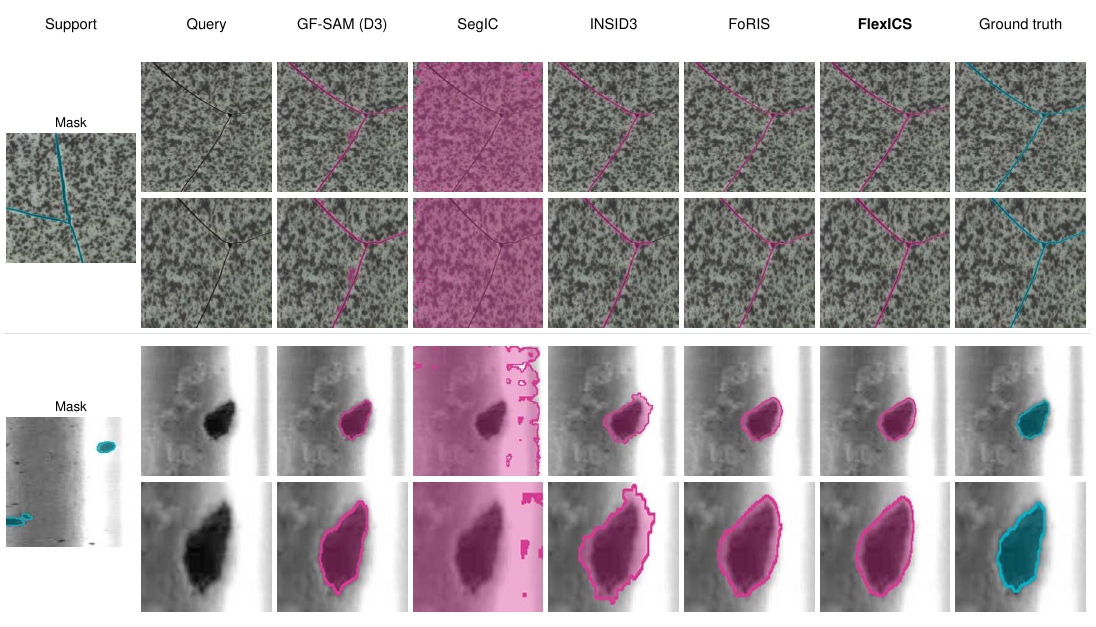}
\caption{\textbf{Mask-prompt segmentation on MVTec~\cite{bergmann2019mvtec} and Surface~\cite{bao2021triplet}.} The top and bottom rows show defect-segmentation examples with full images and detail crops. Support annotations and ground truth are cyan, while predictions are magenta.}
\label{fig:supp_extended_defects}
\end{figure*}

\begin{figure*}[p]
\centering
\includegraphics[width=\textwidth,height=0.78\textheight,keepaspectratio]{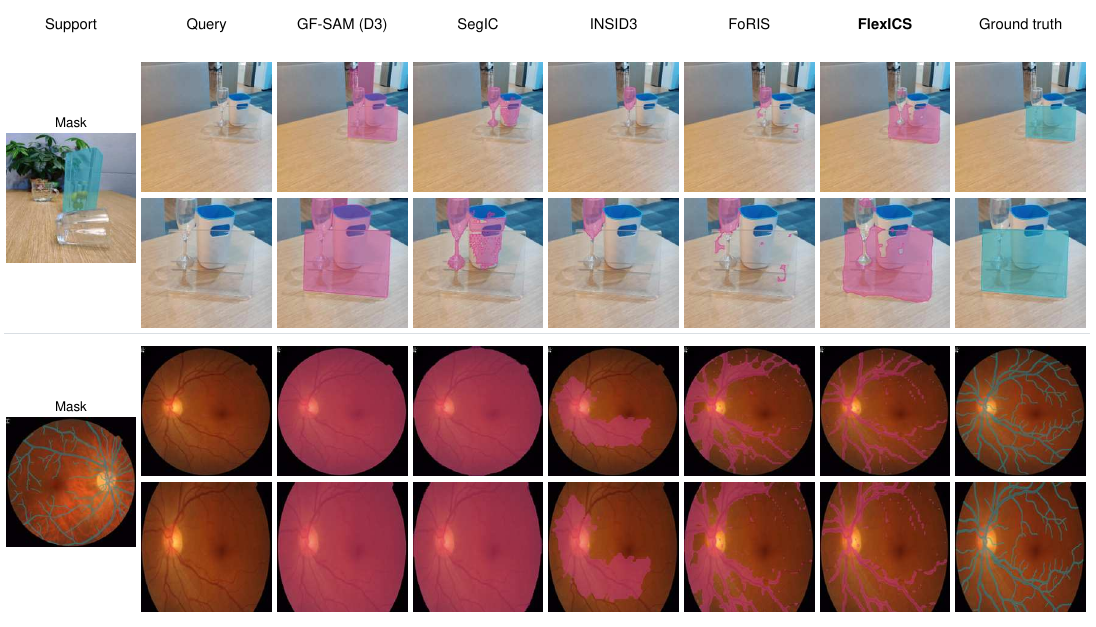}
\caption{\textbf{Mask-prompt segmentation on Trans10K-v2~\cite{xie2021transparent} and Fundus~\cite{jin2022fives}.} The top and bottom rows show transparent objects and retinal structures with full images and detail crops. Support annotations and ground truth are cyan, while predictions are magenta.}
\label{fig:supp_extended_transparent_retina}
\end{figure*}

\begin{figure*}[p]
\centering
\includegraphics[width=\textwidth,height=0.78\textheight,keepaspectratio]{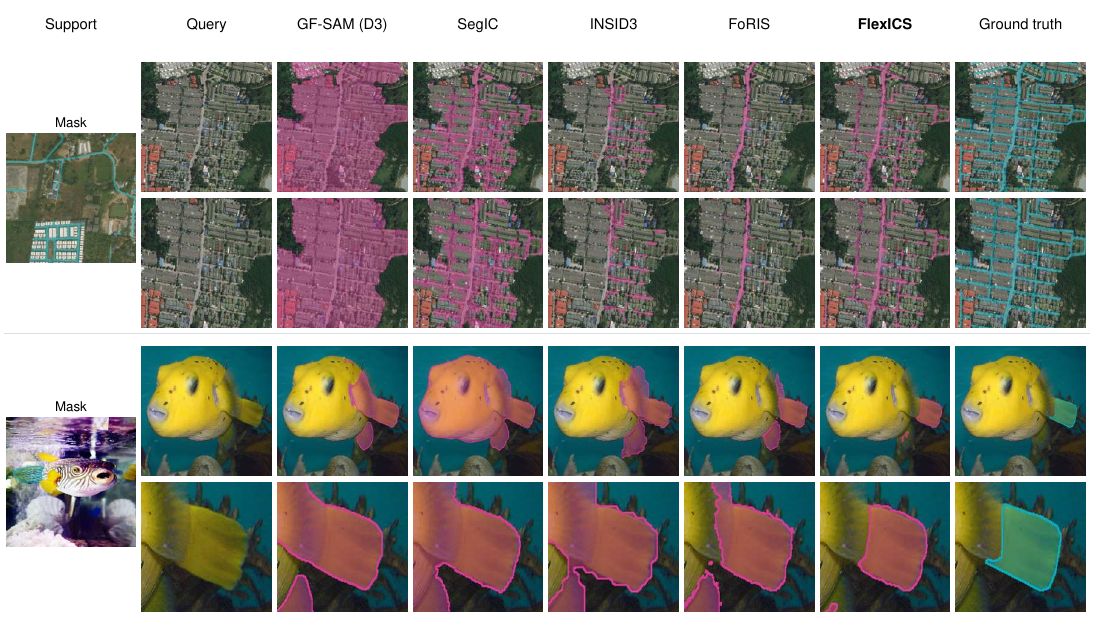}
\caption{\textbf{Mask-prompt segmentation on DeepGlobe~\cite{demir2018deepglobe} and PartImageNet~\cite{he2022partimagenet}.} The top and bottom rows show road and object-part examples with full images and detail crops. Support annotations and ground truth are cyan, while predictions are magenta.}
\label{fig:supp_extended_roads_parts}
\end{figure*}

Figures~\ref{fig:supp_multiprompt_camo_fs}--\ref{fig:supp_multiprompt_permis} compare the four support-prompt types on the nine datasets in the multi-prompt benchmark. Each row uses the same support annotation and query image across methods, allowing the reader to inspect target extent, boundary quality, and object-part granularity. FoRIS~\cite{hu2026foris} and INSID3~\cite{cuttano2026insid3} receive SAM2-generated support masks for sparse prompts. Figures~\ref{fig:supp_extended_underwater_aerial}--\ref{fig:supp_extended_roads_parts} complement the extended mask results with examples from underwater, aerial, defect, transparent-object, retinal-vessel, road, and part segmentation.

\subsection{Failure Cases and Prompt Ambiguity}
\label{app:failure_cases}

\begin{figure*}[p]
\centering
\includegraphics[width=\textwidth,height=0.78\textheight,keepaspectratio]{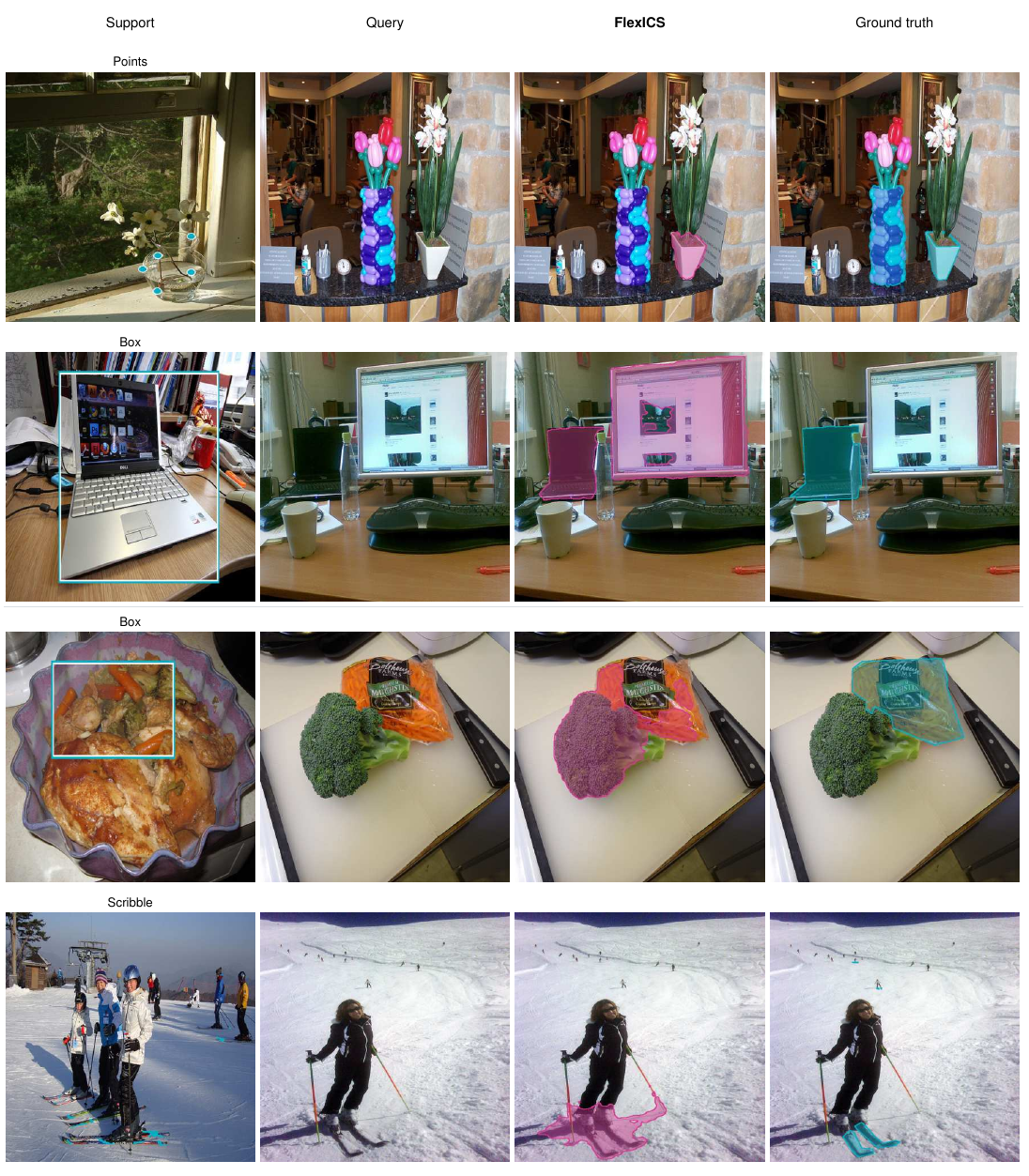}

\caption{\textbf{Failure cases and prompt ambiguity.} Selected examples on \mbox{COCO-$20^{i}$}~\cite{lin2014coco}, \mbox{PASCAL-Part}~\cite{chen2014pascalpart}, and PerMIS~\cite{samuel2024waldo}, showing support prompts, query images, FlexICS predictions, and ground truth. Support annotations and ground truth are cyan, while predictions are magenta.}

\label{fig:supp_failures}
\end{figure*}

Sparse observations can leave target extent or part identity ambiguous. Figure~\ref{fig:supp_failures} shows support prompts, query images, FlexICS predictions, and ground-truth masks for selected failures on \mbox{COCO-$20^{i}$}~\cite{lin2014coco}, \mbox{PASCAL-Part}~\cite{chen2014pascalpart}, and PerMIS~\cite{samuel2024waldo}. These examples illustrate the resulting segmentation errors but do not isolate which inference stage is responsible. They are not used to infer failure frequency across the full benchmark.

\subsection{Scope of the Method}
\label{app:scope_extensions}
FlexICS specifies one target concept through a support annotation and predicts one binary mask on the query. In part segmentation, the support label defines the target part, and multiple instances with the same part label are merged into one region. Query frames in the video benchmark are processed independently using the same external annotated reference. The results in Tables~\ref{tab:component_ablation_additional}, \ref{tab:S27_oracles}, and \ref{tab:video_ics} characterize this single-target formulation under different visual contexts. They do not establish joint multi-concept or instance-level segmentation, nor do they provide temporal-consistency guarantees. Ambiguous prompts, similar distractors, and very small structures remain relevant limitations of inference on a patch grid.

\section{Further Analysis of Discriminative Inference}
\label{app:new_mechanism_analysis}
The main paper combines support-label completion, query evidence, and a calibrated discriminator. The following experiments distinguish these mechanisms from the linear decodability already present in frozen embeddings. They also examine when query evidence is less useful and whether remaining errors arise from evidence transfer or representational limitations. Tables~\ref{tab:S25_direct}--\ref{tab:S28_gamma} use DINOv3-B on the same \mbox{COCO-$20^{i}$}~\cite{lin2014coco}, \mbox{PASCAL-Part}~\cite{chen2014pascalpart}, and DAVIS~\cite{perazzi2016davis} episodes as the component analysis. These datasets respectively represent semantic, part, and personalized segmentation, providing complementary tests of the mechanism at different concept granularities.

\subsection{Direct Linear Inference Controls}
\label{app:direct_linear_controls}
To separate query evidence from support completion, all methods receive the same completed support labels. The cosine control compares similarities to two normalized class prototypes. Support-only LDA solves $(W_s+R)w=p_s-n_s$. Both controls threshold the query projection at the midpoint of the support class projections. The no-query FlexICS branch is an intervention on the full estimator and retains its corresponding downstream operations.

\begin{table}[H]
\centering\small

\renewcommand{\arraystretch}{1.08}
\setlength{\tabcolsep}{2pt}
\caption{\textbf{Direct linear inference controls.} Query mIoU (\%,~$\uparrow$) with identical completed support labels. The no-query FlexICS branch retains its corresponding downstream operations.}
\label{tab:S25_direct}
\begin{tabular*}{\columnwidth}{@{\extracolsep{\fill}}llrrr@{}}
\toprule
\textbf{Prompt} & \textbf{Method} & \textbf{\mbox{COCO-$20^{i}$}} & \textbf{\mbox{PASCAL-Part}} & \textbf{DAVIS} \\
\midrule
Mask & Cosine & 40.61 & 42.44 & 47.58 \\
  & LDA support & \tblsecond{43.78} & \tblsecond{44.83} & \tblsecond{62.38} \\
  & FlexICS w/o q. & 31.55 & 36.55 & 58.55 \\
  & FlexICS & \tblbest{58.17} & \tblbest{56.62} & \tblbest{63.46} \\
\midrule
Box & Cosine & 31.43 & \tblsecond{34.63} & 42.93 \\
  & LDA support & \tblsecond{34.05} & 33.20 & \tblsecond{52.80} \\
  & FlexICS w/o q. & 28.71 & 29.12 & 51.01 \\
  & FlexICS & \tblbest{44.43} & \tblbest{45.06} & \tblbest{55.01} \\
\midrule
Five points & Cosine & 37.80 & \tblsecond{31.84} & 43.16 \\
  & LDA support & \tblsecond{40.44} & 29.47 & \tblsecond{49.05} \\
  & FlexICS w/o q. & 30.03 & 23.09 & 48.17 \\
  & FlexICS & \tblbest{53.73} & \tblbest{43.06} & \tblbest{50.47} \\
\bottomrule
\end{tabular*}
\end{table}

Table~\ref{tab:S25_direct} distinguishes two complementary
comparisons. The no-query intervention removes
query-derived foreground-background candidates while
retaining the remaining FlexICS inference pipeline.
Setting $p_q=p_s$ and $n_q=n_s$ yields
$\delta=p_s-n_s$ and $H=W_s+R$, giving the same
discriminative direction as support-only LDA under
the shared regularizer. However, the intervention
retains query-score-based bias calibration, whereas
standalone support-only LDA uses the midpoint of
the support class projections.

Therefore, comparing FlexICS with the no-query
intervention measures the effect of removing candidate
evidence within the original pipeline. Comparing it
with support-only LDA instead evaluates the benefit
over an independent support-only inference rule.
On \mbox{COCO-$20^{i}$} with mask prompts, these comparisons yield
improvements of 26.62 and 14.39 mIoU points,
respectively. The latter provides a complementary
baseline for assessing query-conditioned inference
beyond the backbone's inherent linear decodability.

\subsection{Query-Evidence Transfer}
\label{app:query_negative_transfer}

We pair every full-model episode with its no-query counterpart and compute $\Delta_i=\mathrm{IoU}_i(\mathrm{Full})-\mathrm{IoU}_i(\mathrm{NoQuery})$. Table~\ref{tab:S26_transfer} reports native aggregated mIoU, mean episode-wise differences, and the fraction of episodes with $\Delta_i>0$. All three datasets follow the same comparison rule. Native mIoU aggregates foreground intersections and unions according to the benchmark protocol, whereas the episode average gives each pair equal weight. The two weighting schemes need not yield identical gains. Query evidence improves most episodes on \mbox{COCO-$20^{i}$} and \mbox{PASCAL-Part}. Gains on DAVIS are smaller but remain positive on average, showing why transfer effectiveness should be examined by task rather than assumed to be uniform across queries.

\begin{table}[H]
\centering\small

\renewcommand{\arraystretch}{1.08}
\setlength{\tabcolsep}{2pt}
\caption{\textbf{Effect of query evidence.} Native mIoU and paired episode-level statistics on three datasets. Improvements are in percentage points. The win rate is the percentage of episodes in which the full model achieves higher IoU than the no-query variant.}
\label{tab:S26_transfer}
\begin{tabular*}{\columnwidth}{@{\extracolsep{\fill}}lrrrrr@{}}
\toprule
\textbf{Prompt} & \textbf{Full} & \shortstack{\textbf{No}\\\textbf{query}} & \shortstack{\textbf{$\Delta$}\\\textbf{native}} & \shortstack{\textbf{$\Delta$}\\\textbf{episode}} & \shortstack{\textbf{Wins}\\(\%)} \\
\midrule
\multicolumn{6}{@{}l}{\textbf{\mbox{COCO-$20^{i}$}}} \\
Mask & \textbf{58.17} & \underline{31.55} & +26.62 & +28.45 & 81.65 \\
Box & \textbf{44.43} & \underline{28.71} & +15.72 & +22.78 & 76.12 \\
Five points & \textbf{53.73} & \underline{30.03} & +23.70 & +26.17 & 78.83 \\
Scribble & \textbf{50.65} & \underline{30.21} & +20.44 & +23.18 & 75.67 \\
\midrule
\multicolumn{6}{@{}l}{\textbf{\mbox{PASCAL-Part}}} \\
Mask & \textbf{56.62} & \underline{36.55} & +20.07 & +22.20 & 78.33 \\
Box & \textbf{45.06} & \underline{29.12} & +15.94 & +19.66 & 75.55 \\
Five points & \textbf{43.06} & \underline{23.09} & +19.97 & +21.07 & 76.99 \\
Scribble & \textbf{45.67} & \underline{28.85} & +16.82 & +17.21 & 71.72 \\
\midrule
\multicolumn{6}{@{}l}{\textbf{DAVIS}} \\
Mask & \textbf{63.46} & \underline{58.55} & +4.91 & +5.82 & 59.79 \\
Box & \textbf{55.01} & \underline{51.01} & +4.00 & +4.64 & 70.71 \\
Five points & \textbf{50.47} & \underline{48.17} & +2.30 & +2.21 & 60.51 \\
Scribble & \textbf{45.67} & \underline{43.35} & +2.32 & +2.54 & 70.46 \\
\bottomrule
\end{tabular*}
\end{table}

\subsection{Oracle Controls and Linear Probes}
\label{app:oracle_decomposition}

The oracle-support control replaces completed support labels with support ground truth to isolate errors in label completion. The oracle-query control selects up to 11 edges crossing the true query foreground--background boundary from the same offset pool and assigns their endpoints using query ground truth. Only the specified evidence source is replaced in each control. With mask prompts, support labels are already ground truth, so oracle support coincides with the full model. For points and boxes, oracle support uses the same labels and calibration configuration as the mask-prompt model. We omit rows that would therefore repeat the full-mask results.

Table~\ref{tab:S27_oracles}(a) shows that oracle query evidence improves all three prompt types on \mbox{COCO-$20^{i}$} and \mbox{PASCAL-Part}. Thus, query-candidate selection remains a source of error even when support labels are available. These oracle results are not mathematical upper bounds because correctly labeled candidates may still fail to represent both query classes adequately. No oracle information is used in the standard benchmark results.
\begin{table}[H]
\centering\small

\renewcommand{\arraystretch}{1.08}
\setlength{\tabcolsep}{2pt}
\caption{\textbf{Oracle evidence and linear decodability.} Panel (a) reports query mIoU (\%) for full inference and oracle-query selection using query ground truth. Oracle-support configurations identical to full-mask inference are omitted. Panel (b) reports dataset-level held-out probe IoU (\%) with benchmark-native aggregation and the numbers of eligible episodes. Probe and FlexICS scores are compared only on identical held-out patches.}
\label{tab:S27_oracles}
\textbf{(a) Oracle evidence decomposition}\par\smallskip
\begin{tabular*}{\linewidth}{@{\extracolsep{\fill}}lrrr@{}}
\toprule
\textbf{Control} & \textbf{\mbox{COCO-$20^{i}$}} & \textbf{\mbox{PASCAL-Part}} & \textbf{DAVIS} \\
\midrule
\multicolumn{4}{@{}l}{\textbf{Mask}} \\
FlexICS & 58.17 & 56.62 & 63.46 \\
Oracle query & 63.77 & 62.53 & 68.53 \\
\midrule
\multicolumn{4}{@{}l}{\textbf{Box}} \\
FlexICS & 44.43 & 45.06 & 55.01 \\
Oracle query & 55.51 & 54.53 & 59.27 \\
\midrule
\multicolumn{4}{@{}l}{\textbf{Five points}} \\
FlexICS & 53.73 & 43.06 & 50.47 \\
Oracle query & 61.10 & 51.49 & 53.12 \\
\bottomrule
\end{tabular*}
\par\medskip
\textbf{(b) Linear probes}\par\smallskip
\begin{tabular*}{\linewidth}{@{\extracolsep{\fill}}lrrrr@{}}
\toprule
\textbf{Dataset} & \textbf{N} & \shortstack{\textbf{Eligible}} & \textbf{Probe} & \textbf{FlexICS} \\
\midrule
\multicolumn{5}{@{}l}{\textbf{DINOv3-B}} \\
\textbf{\mbox{COCO-$20^{i}$}} & 4000 & 3798
& \tblbest{90.21} & \tblsecond{59.45} \\

\textbf{\mbox{PASCAL-Part}} & 8459 & 8135
& \tblbest{88.63} & \tblsecond{54.38} \\
\textbf{DAVIS} & 3862 & 3495 & \textbf{82.88} & \underline{65.56} \\
\midrule
\multicolumn{5}{@{}l}{\textbf{DINOv3-L}} \\
\textbf{\mbox{COCO-$20^{i}$}} & 4000 & 3798 & \textbf{91.10} & \underline{62.30} \\
\textbf{DeepGlobe} & 200 & 185 & \textbf{56.85} & \underline{26.60} \\
\textbf{Fundus} & 200 & 200 & \textbf{59.45} & \underline{36.57} \\
\textbf{\mbox{PASCAL-Part}} & 8459 & 8135 & \textbf{89.52} & \underline{56.98} \\
\textbf{DAVIS} & 3862 & 3495 & \textbf{84.57} & \underline{68.26} \\
\bottomrule
\end{tabular*}
\end{table}

To examine linear decodability, we additionally fit a supervised ridge probe using query ground-truth labels. Spatial blocks of $4\times4$ patches are split into approximately 80\% training and 20\% holdout. Training weights are class-balanced, and the ridge coefficient is 0.01 times the dimension-normalized Gram trace. Episodes missing either class in training or holdout are marked ineligible. Probe and FlexICS IoUs are compared directly only when evaluated on the same held-out patches. The dataset-level holdout summaries in Table~\ref{tab:S27_oracles}(b) use benchmark-native aggregation, while Table~\ref{tab:S29_mixing} gives episode means conditional on mixed-patch quartiles. The latter should not be combined by episode count to reconstruct a class/fold-weighted dataset mean. The gap between the supervised probe and training-free inference indicates that the frozen embeddings retain discriminative information not fully extracted by the present transfer procedure. It does not prove universal linear separability or make a query-ground-truth probe a deployable inference method.

\subsection{Discriminator-Coefficient Sensitivity}
\label{app:discriminant_sensitivity}

The coefficient $1/8$ in $H$ controls the cross-image prototype-disagreement penalty. We vary it over $\gamma\in\{0,1/16,1/8,1/4,1/2\}$ while retaining candidates, contrast, and support covariance. Direction and calibration are recomputed. For boxes and points, we also vary $\beta\in\{0.50,0.65,0.80,0.90\}$ to evaluate the effect of the support decision boundary.

Table~\ref{tab:S28_gamma} shows that positive $\gamma$ generally improves over removing the cross-image penalties, while performance across $\gamma\in[1/16,1/2]$ remains relatively stable around the default. Across the evaluated settings, the default $1/8$ is no more than 0.75 mIoU points below the best tested value. The principal benefit therefore lies in modeling cross-image disagreement rather than precisely tuning its coefficient. Table~\ref{tab:S28_beta} shows that the best value of $\beta$ can vary by dataset and prompt, particularly on DAVIS. Claims of parameter robustness are consequently limited to the examined ranges.

\begin{table}[H]
\centering\small
\renewcommand{\arraystretch}{1.08}
\setlength{\tabcolsep}{2pt}

\caption{\textbf{Cross-image coefficient sensitivity.} Query mIoU (\%,~$\uparrow$) for different values of $\gamma$. The dagger marks the default $\gamma=1/8$. Other components remain fixed. Best and second-best values are marked within each dataset and prompt.}
\label{tab:S28_gamma}

\begin{tabular*}{\columnwidth}{@{\extracolsep{\fill}}lrrrrr@{}}
\toprule
\textbf{Prompt} & $\boldsymbol{0}$ & $\boldsymbol{1/16}$ & $\boldsymbol{1/8}^{\dagger}$ & $\boldsymbol{1/4}$ & $\boldsymbol{1/2}$ \\
\midrule

\multicolumn{6}{@{}l}{\textbf{\mbox{COCO-$20^{i}$}}} \\
Mask & 54.81 & \tblbest{58.78} & \tblsecond{58.17} & 57.86 & 57.57 \\
Box & 40.12 & \tblbest{44.51} & \tblsecond{44.43} & 44.30 & 44.21 \\
Five points & 51.26 & \tblbest{53.90} & \tblsecond{53.73} & 53.49 & 53.34 \\

\midrule
\multicolumn{6}{@{}l}{\textbf{\mbox{PASCAL-Part}}} \\
Mask & 43.35 & 56.38 & \tblbest{56.62} & \tblsecond{56.54} & 56.51 \\
Box & 36.39 & 44.89 & \tblsecond{45.06} & \tblbest{45.07} & 44.91 \\
Five points & 38.03 & \tblbest{43.81} & \tblsecond{43.06} & 42.43 & 41.92 \\

\midrule
\multicolumn{6}{@{}l}{\textbf{DAVIS}} \\
Mask & 60.18 & 63.43 & \tblsecond{63.46} & \tblsecond{63.46} & \tblbest{63.47} \\
Box & 53.06 & \tblbest{55.10} & \tblsecond{55.01} & 54.95 & 54.92 \\
Five points & 50.17 & \tblbest{50.54} & \tblsecond{50.47} & 50.42 & 50.38 \\

\bottomrule
\end{tabular*}
\end{table}
Table~\ref{tab:supp_alpha_sensitivity} examines the contribution of the bias anchor weight independently of the other inference components. The preferred weight varies across datasets and prompt types, indicating that neither the prototype midpoint nor the support-derived threshold is uniformly optimal. The fixed-$\alpha$ controls complement the confidence-dependent box configuration described in Sec.~B.4.

\begin{table}[H]
\centering\small
\renewcommand{\arraystretch}{1.08}
\setlength{\tabcolsep}{2pt}

\caption{\textbf{Support threshold sensitivity.} Support and query mIoU (\%,~$\uparrow$) for different values of $\beta$. Other components remain fixed. Best and second-best values are marked within each dataset, prompt, and metric.}
\label{tab:S28_beta}

\begin{tabular*}{\columnwidth}{@{\extracolsep{\fill}}lrrrr@{}}
\toprule
& \multicolumn{2}{c}{\textbf{Box}} & \multicolumn{2}{c}{\textbf{Five points}} \\
\cmidrule(lr){2-3}
\cmidrule(lr){4-5}

$\boldsymbol{\beta}$ & \textbf{Support} & \textbf{Query} & \textbf{Support} & \textbf{Query} \\
\midrule

\multicolumn{5}{@{}l}{\textbf{\mbox{COCO-$20^{i}$}}} \\
0.50 & 55.63 & 43.51 & \tblsecond{60.87} & 51.21 \\
0.65 & \tblbest{58.99} & \tblbest{44.43} & \tblbest{63.63} & \tblsecond{53.73} \\
0.80 & \tblsecond{57.94} & 44.33 & 60.43 & \tblbest{54.18} \\
0.90 & 57.45 & \tblsecond{44.40} & 51.92 & 51.06 \\

\midrule
\multicolumn{5}{@{}l}{\textbf{\mbox{PASCAL-Part}}} \\
0.50 & 63.41 & 44.74 & \tblsecond{52.71} & \tblsecond{42.86} \\
0.65 & \tblbest{64.40} & \tblsecond{45.06} & \tblbest{53.68} & \tblbest{43.06} \\
0.80 & \tblsecond{64.36} & \tblbest{45.51} & 50.93 & 41.30 \\
0.90 & 58.85 & 42.39 & 44.26 & 39.01 \\

\midrule
\multicolumn{5}{@{}l}{\textbf{DAVIS}} \\
0.50 & 53.56 & 47.33 & 45.29 & 44.68 \\
0.65 & \tblbest{59.89} & \tblsecond{55.01} & 54.32 & 50.47 \\
0.80 & 58.21 & 52.00 & \tblbest{58.39} & \tblsecond{54.35} \\
0.90 & \tblsecond{59.85} & \tblbest{55.95} & \tblsecond{56.58} & \tblbest{55.19} \\

\bottomrule
\end{tabular*}
\end{table}

\begin{table}[H]
\centering\small
\renewcommand{\arraystretch}{1.08}
\setlength{\tabcolsep}{2pt}

\caption{\textbf{Bias anchor weight sensitivity.} Query mIoU (\%,~$\uparrow$) for fixed values of $\alpha$, with all other inference components held fixed. The best result within each dataset and prompt is bold, determined using unrounded scores.}
\label{tab:supp_alpha_sensitivity}

\begin{tabular*}{\columnwidth}{@{\extracolsep{\fill}}lrrrr@{}}
\toprule
$\boldsymbol{\alpha}$ & \textbf{Mask} & \textbf{Box} & \textbf{Five points} & \textbf{Scribble} \\
\midrule

\multicolumn{5}{@{}l}{\textbf{\mbox{COCO-$20^{i}$}}} \\
0    & \textbf{59.45} & \textbf{44.44} & 53.76 & 49.64 \\
0.25 & 59.33 & 44.43 & \textbf{54.17} & 50.21 \\
0.5  & 58.17 & 43.88 & 53.73 & \textbf{50.65} \\
0.75 & 56.32 & 43.13 & 52.56 & 50.44 \\
1    & 53.12 & 41.73 & 51.12 & 49.61 \\

\midrule
\multicolumn{5}{@{}l}{\textbf{\mbox{PASCAL-Part}}} \\
0    & 55.93 & 44.93 & \textbf{43.65} & 45.62 \\
0.25 & 56.62 & \textbf{45.06} & 43.44 & 45.64 \\
0.5  & \textbf{56.62} & 45.02 & 43.06 & \textbf{45.67} \\
0.75 & 56.05 & 44.52 & 42.51 & 45.53 \\
1    & 55.17 & 43.73 & 41.70 & 45.21 \\

\midrule
\multicolumn{5}{@{}l}{\textbf{DAVIS}} \\
0    & 61.81 & 53.40 & 49.30 & 44.54 \\
0.25 & 63.18 & 54.25 & 50.03 & 45.18 \\
0.5  & \textbf{63.46} & \textbf{54.55} & 50.47 & 45.67 \\
0.75 & 62.88 & 54.29 & \textbf{50.66} & 46.07 \\
1    & 61.70 & 53.68 & 50.32 & \textbf{46.26} \\

\bottomrule
\end{tabular*}
\end{table}

\subsection{Thin Structures and Patch Resolution}
\label{app:thin_structure_analysis}
To examine a limitation of patch-based representations, we analyze DINOv3-L~\cite{oni2026dinov} with mask prompts on Fundus~\cite{jin2022fives} and the custom binary DeepGlobe~\cite{demir2018deepglobe} task, using \mbox{COCO-$20^{i}$}~\cite{lin2014coco} and \mbox{PASCAL-Part}~\cite{chen2014pascalpart} as controls. The mixed-patch ratio is the fraction of patches containing both foreground and background. We group episodes by this ratio and compare segmentation IoU with a supervised linear probe on held-out patches. This tests whether foreground--background mixing within patches necessarily predicts segmentation failure.

\begin{table}[H]
\centering\small

\renewcommand{\arraystretch}{1.08}
\setlength{\tabcolsep}{2pt}
\caption{\textbf{Foreground--background patch mixing.} IoU (\%,~$\uparrow$) averaged across episodes within mixed-patch quartiles using DINOv3-L with mask prompts at $1024\times1024$. Quartiles Q1--Q4 group episodes by the percentage of patches containing both foreground and background. $N$ counts all episodes and probe $N$ counts episodes eligible for the held-out probe. The holdout IoUs use identical evaluated patches. These episode means use different weighting from the dataset-level class/fold summaries in Table~\ref{tab:S27_oracles}.}
\label{tab:S29_mixing}
\begin{tabular*}{\columnwidth}{@{\extracolsep{\fill}}lrrrrrr@{}}
\toprule
 & & & & \multicolumn{2}{c}{\textbf{Holdout IoU $\uparrow$}} & \\
\cmidrule(lr){5-6}
\textbf{Group} & \textbf{$N$} & \shortstack{\textbf{Mix}\\(\%)} & \shortstack{\textbf{Image}\\\textbf{IoU $\uparrow$}} & \textbf{FlexICS} & \textbf{Probe} & \shortstack{\textbf{Probe}\\\textbf{$N$}} \\
\midrule
\multicolumn{7}{@{}l}{\textbf{\mbox{COCO-$20^{i}$}}} \\
Q1 & 1000 & 1.00 & 44.50 & \underline{48.23} & \textbf{83.75} & 839 \\
Q2 & 1000 & 1.88 & 55.40 & \underline{56.13} & \textbf{86.75} & 963 \\
Q3 & 1000 & 3.28 & 64.89 & \underline{65.27} & \textbf{90.97} & 997 \\
Q4 & 1000 & 6.71 & 65.30 & \underline{65.56} & \textbf{92.17} & 999 \\
\midrule
\multicolumn{7}{@{}l}{\textbf{DeepGlobe}} \\
Q1 & 50 & 2.65 & 11.47 & \underline{11.35} & \textbf{60.56} & 40 \\
Q2 & 50 & 5.44 & 20.82 & \underline{20.97} & \textbf{58.19} & 47 \\
Q3 & 50 & 10.70 & 23.15 & \underline{25.53} & \textbf{54.58} & 48 \\
Q4 & 50 & 22.93 & 33.72 & \underline{37.63} & \textbf{57.11} & 50 \\
\midrule
\multicolumn{7}{@{}l}{\textbf{Fundus}} \\
Q1 & 50 & 14.88 & 30.96 & \underline{27.48} & \textbf{48.24} & 50 \\
Q2 & 50 & 25.49 & 39.20 & \underline{42.03} & \textbf{58.77} & 50 \\
Q3 & 50 & 29.77 & 38.50 & \underline{39.37} & \textbf{62.63} & 50 \\
Q4 & 50 & 34.34 & 35.64 & \underline{34.70} & \textbf{62.75} & 50 \\
\midrule
\multicolumn{7}{@{}l}{\textbf{\mbox{PASCAL-Part}}} \\
Q1 & 2115 & 1.20 & 37.26 & \underline{36.19} & \textbf{84.43} & 1806 \\
Q2 & 2115 & 2.43 & 50.38 & \underline{51.53} & \textbf{89.47} & 2101 \\
Q3 & 2115 & 3.84 & 62.46 & \underline{61.70} & \textbf{91.46} & 2115 \\
Q4 & 2114 & 5.87 & 65.38 & \underline{64.11} & \textbf{93.45} & 2113 \\
\bottomrule
\end{tabular*}
\end{table}

Table~\ref{tab:S29_mixing} shows no monotonically negative relationship between mixed-patch fraction and IoU across the four datasets, as target area and geometry also vary across groups. This analysis diagnoses resolution-related limitations rather than establishing that patch mixing alone degrades accuracy; resolution-dependent runtime is measured separately on fixed \mbox{PACO-Part} pairs in Sec.~E.5.

\clearpage

\clearpage
\flushbottom


%

\end{document}